\documentclass[11pt,letterpaper]{article}
\usepackage[margin=1in,headheight=14pt]{geometry}
\usepackage{amsmath,amssymb,amsthm,mathtools,booktabs,array,graphicx}
\usepackage{tikz}
\usepackage{url}
\definecolor{ink}{HTML}{183650}
\definecolor{ocean}{HTML}{006D78}
\definecolor{rust}{HTML}{B64D22}
\usepackage[unicode,colorlinks=true,linkcolor=ink,citecolor=ocean,urlcolor=ocean,bookmarksdepth=1,pdftitle={The Exponent of Sequential Calibration Against Adaptive and Oblivious Adversaries},pdfauthor={Zhen Zou}]{hyperref}
\newtheorem{theorem}{Theorem}
\newtheorem{lemma}[theorem]{Lemma}
\newtheorem{claim}{Claim}[section]
\allowdisplaybreaks[2]
\title{\bfseries The Exponent of Sequential Calibration\\ Against Adaptive and Oblivious Adversaries}
\author{
  Zhen Zou\thanks{See Section~\ref{sec:discussion} for AI-assistance disclosure.}\\
  \texttt{zouzhen@mail.ustc.edu.cn}
}
\date{}
\begin{document}
\maketitle
\begin{abstract}
Adaptive and oblivious adversaries give the same minimax exponent for exact binary calibration. It is
$E=\max_{a\ge0}(1+b(a))/(2+a)$, where $b(a)$ is the growth exponent of sign preservation with reuse on $n$ cells with $\lfloor n^a\rfloor$ requests. At the same horizon $T$, the ratio of the two values is $O((1+\log T)^8)$. We prove $0.5711468219<E\le3000/4703$ and give a polynomial-bit forecaster with exponent $500/779$. Between consecutive logarithmic scales $(\log n)^k$ and $(\log n)^{k+1}$, the fraction of signs preserved tends to $2^{-k}$. Adaptation strictly increases the value at $T=3,\ldots,8$. The Lean 4 formalization of the core equivalence and the rational certificate checkers accompany the paper at \url{https://github.com/aSleepyTree/sequential-calibration-exponent}.
\end{abstract}
\section{Introduction and main results}\label{sec:introduction}
Suppose that on some days a forecaster announces a probability of rain of exactly $0.7$. At the end of the season, we compare the number of rainy days in this group with $0.7$ times the size of the group. In exact calibration we add the absolute discrepancies over all distinct forecasts. To correct a discrepancy at $0.7$ the forecaster must return to $0.7$ itself. A forecast of $0.701$ starts a different account.

Can an adversary exploit the public record of these discrepancies? An adaptive adversary can decide which accounts to expose after seeing past forecasts. An oblivious adversary must choose the entire outcome string before the first forecast. We prove that the adaptive adversary is strictly stronger at each horizon from three to eight. Yet a single distribution on strings can force, within a polylogarithmic factor, the minimax error against adaptive play at the \emph{same} horizon. In particular, adaptation leaves the exponent unchanged.

This resolves the exponent question in Chen~\cite[Section 6]{chen} and answers the question of Qiao and Valiant~\cite[Section 4]{qiao} at two scales. Whether the ratio stays bounded by a constant is open. So is their more specific conjecture that randomization can replace both adaptive choices in their construction.

\subsection{The calibration exponent}
Both players move simultaneously at each date, with independent private randomness. Write $V_o(T)$ and $V_a(T)$ for the minimax expected cumulative absolute calibration error against oblivious and adaptive opponents, respectively. We allow arbitrary real reports in $[0,1]$. Section~\ref{sec:preliminaries} gives the formal model.

Our characterization uses \emph{sign preservation with reuse} (SPR). A pointer requests an empty cell on an ordered board. A labeler may erase minuses to its left and pluses to its right before writing a new sign. The pointer can stop at any time. Let $S(n,m)$ be the number of surviving signs the pointer can force with $n$ cells and at most $m$ requests. Define
\[
 D(T)=1+\lfloor\log_2 T\rfloor,\quad
 b(a)=\lim_{n\to\infty}\log_n S(n,\lfloor n^a\rfloor),\quad
 E=\max_{a\ge0}\frac{1+b(a)}{2+a}.
\]

\begin{theorem}[Same-horizon equivalence]\label{thm:equivalence}
The limits and maximum exist. For every integer $T\ge1$, writing $D=D(T)$,
\[
 2^{-44}T^E D^{-6}\le V_o(T)\le V_a(T)\le 2^{24}T^E D^{3-2E}.
\]
One oblivious law forces the lower bound even if known to the forecaster. One finite-grid policy attains the upper bound in expectation and with probability at least $1-T^{-2}$. In particular
\[
 \lim_{T\to\infty}\log_T V_o(T)=\lim_{T\to\infty}\log_T V_a(T)=E,\qquad
 1\le V_a(T)/V_o(T)\le 2^{68}D^{9-2E}=O(D^8).
\]
Independently of the budget splitting argument, $V_a(T)\le C D^3\sqrt{V_o(T^2)}$ for an absolute $C$. Finite rational linear programs enclose $E$ in intervals of width $O(\log\log t/\log t)$ as their budget $t$ grows.
\end{theorem}

\paragraph{Why the same functional appears on both sides.}
On a random word of cells, attach two masses to each prefix, one for each strict direction of the entire remaining suffix. Summing the smaller masses gives a quantity that multiplies under independent substitution. This operation loses no information needed for a lower bound even if the printed word has many possible parses. A batch of order $n^2$ bits per letter turns one unit of this count into order $n$ discrepancy, up to a logarithm. This explains both the numerator and denominator of the variational formula.

The reverse direction has a different obstruction. A single persistent residual may have been updated many times. Paying for its noise on each update would lose a power. We give a choice between signing and descending to a finer scale. For a placement updating an account on its final excursion, the suffix guarantee holds within the corresponding modulo-$4$ residue class at that level and at its parent. A parent descent is charged once per cell and direction, and up to four child accounts can share the charge. This factor is tight. In the dual flow problem this is one shared capacity for a whole run. Combining it with the occurrence cost on the other side produces a geometric mean. Reflection and substitution bound exactly this mean at exponent $E$. Two clocks on the run heads convert weak suffixes, which permit ties, into strict suffixes. Finally we split at an intermediate alphabet size chosen separately for each prefix. Across child age bands, one direction of suffix protection is mutually exclusive. Summing that side before applying Cauchy--Schwarz gives the quadratic depth cost in the split bound.

\subsection{Quantitative and structural results}
\begin{theorem}[Certified bounds]\label{thm:interval}
For both calibration games the common exponent satisfies
\[
 0.5711468219<E\le\frac{3000}{4703}\approx0.637891,\qquad
 0.7092740191<b(1)\le\frac{221}{250}=0.884.
\]
For all integers $n,m\ge1$,
$S(n,m)\le2n^{47/1750}m^{6/7}-1$.
On the entire half-line,
\[
 b_L(a)\le b(a)\le b_U(a)=\min\{b_{\rm via}(a),47/1750+6a/7\},
\]
where $b_L$ is the lower chord envelope and $b_{\rm via}$ is the minimum of the nine viability lines and the two trivial bounds in Appendix~\ref{sec:envelope}. The line $99/5000+7a/8$ improves strictly on the retained-child line for $a<247/625$. Universal viability independently yields $b(1)\le3119/3500$ and $E\le2000/3127$. Its best envelope $B_V$ satisfies $B_V(1)\ge0.8907$ and $\sup_a(1+B_V(a))/(2+a)\ge0.6395$.
\end{theorem}

The $0.6395$ obstruction applies to concave budgets that certify a fresh child at each change of half. The strategy behind Theorem~\ref{thm:explicit} keeps one child across a price change and rescales its time. This escapes the obstruction and yields the ceiling $3000/4703$ on both minimax exponents via Theorem~\ref{thm:equivalence}. The efficient forecasting conversion has a different rate.

\begin{theorem}[Polynomial-bit forecasting and weighted SPR]\label{thm:explicit}
For each $T\ge1$ there is an explicit forecaster on a predetermined grid of $O(T)$ dyadic reports using polynomially many bit operations in $T$ and at most $2\lceil\log_2(2T)\rceil$ private bits per date. For an absolute $K_U$, set
\[
 R_T=K_U T^{500/779}\log^{279/779}(2T).
\]
Against every adaptive opponent, $\mathbb E C_T\le R_T$ and $\Pr(C_T>R_T)\le T^{-3}$.

For $\alpha\ge0$ and $0<\beta<1$, the ordinary SPR product bound $O(n^\alpha m^\beta)$, its weighted fractional counterpart, the interval-table inequality and the tagged-list moment inequality are equivalent (Lemma~\ref{lem:four}). For the multiscale estimates of Appendix~\ref{sec:schedule}, the optimal power for a homogeneous profile $\phi$ is $2/(4-d_*)$, where $d_*=2\max_{0\le a\le1}\phi(1,a)/(1+a)$.
\end{theorem}

The exponent $500/779=2/(4-d)$ in Theorem~\ref{thm:explicit} is the rate in Chen~\cite[Corollary~4]{chen} applied to our new retained-child bound $S(n,m)\le 2n^{47/1750}m^{6/7}-1$, with $d=47/1750+6/7=221/250$. Our explicit polynomial-bit forecaster against adaptive opponents replays the retained-child labeler on four stacks per scale, one per residue class modulo~$4$, and uses private two-point bisection. Lemma~\ref{lem:optimum} characterizes the optimal exponent for the schedule estimates with a homogeneous profile.

Here $500/779\approx0.641848524$. The private-coin implementation in Section~\ref{sec:excursions} removes the outer minimax step of Theorem~\ref{thm:equivalence}, but computing its deterministic tables may be expensive. The separate viability construction also gives only an existence result because it tests membership in an infinite intersection.

\begin{theorem}[Sparse staircase and deficit]\label{thm:sparse}
For fixed integer $k\ge0$, along any sequence with $n\to\infty$ and $(\log n)^k=o(m)$, $m=o((\log n)^{k+1})$, we have $S(n,m)/m\to2^{-k}$. As $a\downarrow0$, put $L=\log(1/a)$ and
\[
 W(a)=\frac{b(a)-a+a\log 2/L}{a(\log 2)(\log L)/L^2}.
\]
Then $a-b(a)\sim a\log 2/L$ and $1\le\liminf W(a)\le\limsup W(a)\le4$.
\end{theorem}

\begin{theorem}[Strict finite advantage]\label{thm:finite}
For every $T=3,\ldots,8$, $V_o(T)$ equals the rational number in Appendix~\ref{sec:finite} and $V_a(T)>V_o(T)$. In particular $V_o(3)=17/18$ and $V_o(4)=3665/3144$.
\end{theorem}

\paragraph{Constants and scale.}
The bounds describe asymptotic growth. Even in Theorem~\ref{thm:equivalence}, the factors $2^{-44}$ and $2^{24}$ give a ratio bound of $2^{68}D^{9-2E}$. The polynomial-bit guarantee has a very large constant $K_U$. The first horizon at which the construction leaves its constant-$1/2$ fallback is $281\cdot2^{271}\approx1.07\cdot10^{84}$ (Section~\ref{sec:discussion}). These bounds give little guidance for choosing a forecaster at practical horizons.

\subsection{Earlier bounds and the role of reuse}
Foster and Vohra~\cite{foster} distinguished different information available to Nature. Hart's minimax proof~\cite[Theorem 2 and Proposition 3]{hart} gives the classical $T^{2/3}$ rate for the absolute score. Qiao and Valiant~\cite{qiao} introduced sign preservation without reuse. Dagan et al.~\cite[Theorems 4.2 and 6.1]{dagan} (STOC 2025, SICOMP 2026) introduced reuse and obtained reductions in both directions. Their adaptive lower formula is the functional maximized here. Their oblivious sufficient condition requires fixed length and distinct indices. Our oblivious construction permits repeated letters and random lengths.

Dai and Fishelson~\cite[Section 2.1]{dai} require the forecaster to choose a finite $P\subset[0,1]$ before play and to play $p_t\in P$ simultaneously with Nature using the public history. Zhang~\cite{zhang} gave an efficient randomized forecaster beating $T^{2/3}$ with $O(T^{7/2}\log^2 T)$ runtime using the saving parameter of Dagan et al. The recursive sign strategy of Dai and Fishelson and the observed-residual methods of Zheng~\cite{zheng} and Chen~\cite{chen} inform our implementation. We use the integer budget $\lfloor n^a\rfloor$ of Chen~\cite[Theorem 2]{chen} when comparing with the unrounded display in Dagan et al.~\cite[Theorem 4.2]{dagan}. For $u\ge1$, $\lceil u\rceil\le2\lfloor u\rfloor$. Two consecutive fresh virtual boards of the smaller budget cost at most twice its value, so the convention preserves the exponent.

Chen's December 2026 interval $[0.5548,0.65574]$~\cite{chen} shrinks in width by approximately $33.9\%$ using Theorem~\ref{thm:interval}. Moreover, Chen's Theorem 15 proves that the previous upper and lower SPR reductions are separated by at least $0.00058$ in exponent regardless of the true SPR curve, so prior reductions could not identify the calibration exponent even if SPR were solved completely. The shared-capacity descent charge in Sections~\ref{sec:counts}--\ref{sec:excursions} bypasses this barrier and, combined with Appendix~\ref{sec:foundations}, already establishes equality of the two limiting exponents; Section~\ref{sec:split} further yields the same-horizon $O(D^8)$ comparison.

We use the accessible manuscript of Foster and Vohra, arXiv v4 for the theorem numbering and details of Dagan et al., and arXiv v2 for Hart. Dagan et al.\ appeared online in \emph{SIAM Journal on Computing} on 3 November 2026 (DOI \url{https://doi.org/10.1137/25M179587X}). Hart's chapter appeared with Springer in 2025 (DOI \url{https://doi.org/10.1007/978-981-96-6661-4_8}). We could not independently compare the restricted publisher texts. Two restricted OpenReview submissions (\texttt{EmVTVcyZwW} and \texttt{yUBw8ooX1o}) were accessible there only at the abstract level; the first corresponds to~\cite{zhang}. Our comparisons are limited to the stated versions.

\begin{center}
\small
\begin{tabular}{@{}lll@{}}
\toprule
Result & Exponent or interval & Scope\\
\midrule
Hart~\cite{hart} & $2/3$ & Adaptive upper bound\\
Chen~\cite{chen} & $[0.5548,0.65574]$ & Oblivious lower, adaptive upper\\
Theorems~\ref{thm:equivalence}--\ref{thm:interval} & $(0.5711468219,3000/4703]$ & Common minimax exponent\\
Theorem~\ref{thm:explicit} & $500/779$ & Explicit adaptive upper bound\\
\bottomrule
\end{tabular}
\end{center}

\subsection{Proofs and verification}\label{sec:verification}
\paragraph{Self-containment.}
All five theorems are proved in this paper, including the reductions, the variational converse and the finite verification arguments. No proof relies on an unpublished 2026 preprint. Theorem~\ref{thm:equivalence} is purely analytic and combinatorial. The numerical bounds, the explicit strategy's parameter inequalities and the finite values use computer-assisted checks. The appendices specify their mathematical tests. The companion materials supply the finite witnesses and independent checks.

\paragraph{Scope of the Lean 4 proof.}
The core same-horizon theorem and equality of exponents have been mechanically verified in Lean 4. With $D=D(T)$, the formalized statements are
\[
 \begin{aligned}
 2^{-47}T^E D^{-7}&\le V_o(T)\le V_a(T)\le 2^{24}T^E D^{3-2E},\\
 1&\le V_a(T)/V_o(T)\le 2^{71}D^9,\\
 \lim_{T\to\infty}\log_T V_o(T)&=\lim_{T\to\infty}\log_T V_a(T)=E .
 \end{aligned}
\]
The witness theorem also gives failure probability at most $T^{-2}$ at the displayed upper threshold. The formalization contains no \texttt{sorry}. The four audited declarations depend only on \texttt{propext}, \texttt{Classical.choice} and \texttt{Quot.sound}. Section~\ref{sec:split} proves a further improvement by disjointness across age bands. The lower bound $2^{-44}T^E D^{-6}$ and ratio $2^{68}D^{9-2E}=O(D^8)$ use that additional paper argument.

\paragraph{Paper organization.}
Section~\ref{sec:preliminaries} fixes the model. Sections~\ref{sec:counts}--\ref{sec:split} give the count, flow, adaptive and finite-budget arguments for Theorem~\ref{thm:equivalence}. Section~\ref{sec:discussion} explains the remaining results and their limitations. Appendix~\ref{sec:foundations} proves the underlying transfers and interval-tree principles. Appendix~\ref{app:weighted} develops the weighted strategy. Appendix~\ref{app:curve} proves the numerical envelopes and the viability obstruction. Appendices~\ref{app:sparse} and~\ref{sec:finite} treat sparse play and short horizons.

\section{Model and unified notation}\label{sec:preliminaries}
\paragraph{Sequential calibration.}
The horizon $T\ge1$ is known. On date $t$ the forecaster announces $p_t\in[0,1]$ and Nature chooses $y_t\in\{0,1\}$ simultaneously. Strategies are measurable functions of the public past $((p_i,y_i))_{i<t}$ and independent private seeds. Adaptive Nature may know the policy but cannot see the current draw. Oblivious Nature samples its entire string before play. Set
\[
 r_0(v)=0,\qquad r_t(v)=\sum_{i\le t:p_i=v}(y_i-v),\qquad
 C_T=\sum_{v\in\{p_1,\ldots,p_T\}}|r_T(v)|.
\]
Only exact equality identifies reports. Write $V_o(T)$ and $V_a(T)$ for the infimum over forecasters of the supremum of $\mathbb E C_T$ against oblivious and adaptive Nature respectively, averaging over both seeds. All probability guarantees below hold separately against each opponent.

\paragraph{The ordered game.}
In \emph{sign preservation with reuse} (SPR), a pointer may stop or request an empty cell of an initially empty ordered board of $n\ge1$ cells. The labeler sees the request, may erase any subset of minuses strictly to its left and pluses strictly to its right, then writes a sign in that cell. Erased cells are available again. The pointer maximizes and the labeler minimizes final occupancy after at most $m$ requests. Write $S(n,m)$ for the value, attained by pure policies by backward induction, and $S(n,0)=0$. The board starts empty. All logarithms without a base are natural.

\begin{center}
\small
\begin{tabular}{@{}lp{.69\linewidth}@{}}
\toprule
Symbol & Meaning throughout the paper\\
\midrule
$T,\ D=D(T)$ & Calibration horizon and its dyadic depth, $1+\lfloor\log_2 T\rfloor$.\\
$p_t,y_t,r_t(v),C_T$ & Report, bit, signed residual at the exact report $v$, terminal score.\\
$V_o(T),V_a(T)$ & Oblivious and adaptive minimax expected scores.\\
$[n],m,S(n,m)$ & Ordered cells $\{1,\ldots,n\}$, request budget and SPR value.\\
$b(a),E$ & SPR growth at aspect $a$ and the common calibration exponent.\\
$r(h),l(h)$ & Joint masses of prefix $h$ and a strict right or left suffix.\\
$R(h),L(h)$ & Corresponding weak suffix masses, allowing ties.\\
$U(n,m),O(n,m)$ & Optimal strict counts on all words and on distinct-letter words.\\
$G(P),A(X)$ & Geometric count of a word law and its scaled maximum at budget $X$.\\
$d_{\mathrm{TV}},\mathrm{KL}$ & Total variation distance and relative entropy in natural units.\\
\bottomrule
\end{tabular}
\end{center}
The infimum over policies precedes the supremum over opponents. A tail guarantee holds separately under each opponent's law. We use zero-based indices for grid cells and translate by one when applying word bounds. Auxiliary parameters are defined in their own constructions. In particular, $\tau$ denotes a relative price-switch threshold, $\vartheta$ the normalized logarithmic derivative and $\kappa$ the recursive board factor.

\paragraph{Dyadic depth.}
For $x\ge1$, $D(x)=1+\lfloor\log_2 x\rfloor$ counts the dyadic bands meeting $[1,x]$. Thus $D(x^{2^i})\le2^iD(x)$. In Section~\ref{sec:split} the quadratic cost in $D$ survives iteration, then doubles in degree on reflection. One band selection and one batch transfer give the final factor $D^{-6}$ in the lower bound.

\paragraph{Policy spaces.}
The infimum is unchanged in either game if the policy must use a finite grid announced at the start. For any positive $\eta$ round each virtual real report by a fixed map to a grid within $\eta$. The forecaster keeps its virtual history privately. Against each adaptive opponent on rounded reports there is an opponent in the virtual game using just the rounded past, producing the same bit process under the coupling. For an oblivious opponent simply use the same bit string. On each realization the rounded score increases by at most $T\eta$ by grouping identical virtual reports first, applying the triangle inequality at each new report and bounding the rounding displacement. Taking infima, then $\eta\downarrow0$, proves the claim since finite-grid policies are also real-report policies. This comparison constructs a new reporting policy. No reports are merged after the fact when evaluating the real-report score.

\paragraph{Finite minimax.}
We use finite minimax in the following form. If for every probability vector on the columns of a finite loss matrix some row has average loss at most $v$, there is a mixture of rows with every coordinate at most $v$. Indeed minimize $\sum_i(z_i-v)_+^2$ over the convex hull of rows. If this minimum is positive, at a minimizer $z$ every row $w$ has $\sum_i(z_i-v)_+(w_i-z_i)\ge0$ by the one-sided directional derivative. Normalizing the positive excesses gives a column law under which every row costs strictly more than $v$, a contradiction. Negating payoffs gives the reward version.
For an oblivious law the same rounding argument is uniform in the law. Applying finite minimax on successively finer grids therefore also gives $V_o(T)=\sup_Q\inf_F\mathbb E_{Q,F}C_T$ with real reports. We use this equality only when interpreting a fixed hard distribution. A lower bound witnessed by one such law already holds in the original order of play.

\section{Strict suffixes, sign preservation and geometric counts}\label{sec:counts}

Work with finite words over $[n]=\{1,\ldots,n\}$, of length at most $m$, including the empty word. A word law $P$ may contain repetitions. For a nonempty prefix $h$ ending at $c$, let
\[
 \begin{aligned}r(h)&=P(h\text{ is a prefix and every following entry is }>c),\\
 l(h)&=P(h\text{ is a prefix and every following entry is }<c).\end{aligned}
\]
These are \textbf{joint} probabilities. Stopping there qualifies for both, and a future tie spoils both. Write
\[
 U(n,m)=\max_P\sum_h\min(r(h),l(h)),\qquad
 G(P)=\sum_h\sqrt{r(h)l(h)} .
\]
There are only finitely many words and the objective is continuous on a compact simplex. The list here is a counting device. Repeated requests at occupied cells would be illegal in the sign game.

\subsection{Basic comparison and shape}

Let $O(n,m)$ be the same maximum as $U(n,m)$ restricted to words with distinct letters. At $m=0$ all three values $O,U,S$ are zero.

For integers $n,m\ge1$, a single letter and inclusion give the first two inequalities in
\begin{equation}
 1\le O(n,m)\le U(n,m)\le S(n,m)\le 2U(n,m)-1.\label{eq:1}
\end{equation}
For $U\le S$ run an optimal labeler, skipping a request at an occupied cell and reading the existing sign in that case. Count a plus if all later letters are strictly greater and a minus if all are strictly smaller. Counted signs survive, with no duplicate cell. The sign read is a function of the prefix, so the expected count is at least the sum of the minima.

For the reverse inequality let a word earn the number of counted signs against a table assigning one sign to every nonempty prefix. Fix any distribution on tables. At each prefix $h$ choose a majority sign $\sigma(h)$ under this distribution, breaking ties toward plus. Run an optimal SPR pointer against the deterministic labeler that erases every eligible sign before writing $\sigma(h)$ at the requested empty cell. This legal play fixes a word independently of the sampled table.
Each of the at least $S(n,m)$ surviving writes has a strict safe suffix, since a later unfavorable request would erase it and a tie is illegal while it survives. Its sign agrees with the sampled table with probability at least $1/2$. There is a last write because $n,m\ge1$ and $S(n,m)\ge1$. It scores with either sign. The expected payoff is therefore at least $(S(n,m)+1)/2$. Finite minimax gives one word law with this guarantee against every table. Minimizing separately at each prefix gives the sum of minima, hence $S(n,m)\le2U(n,m)-1$.

\textbf{Substitution rule.} Sample an outer word and independently substitute a fresh inner word for each letter. The printed alphabet consists of lexicographically ordered pairs. For given nonempty prefixes $h,k$ of the outer and current inner words, the event of the two right conditions has mass $r(h)r'(k)$. Similarly the left mass is $l(h)l'(k)$. The mass of each event splits over printed prefixes through this occurrence according to the same distribution, since earlier inner words have unrestricted independent laws. This statement also covers an event of zero mass. The respective strict suffix conditions hold for the printed prefix. For fixed printed prefix, contributions on each side are disjoint across pairs of addresses, since each printed position has a unique generating pair of positions on a realization. Empty inner words cause no ambiguity in this statement. Taking the smaller mass after grouping can only increase the sum of the smaller masses. For any number of levels, specify the nonempty prefixes on the chain to a single final printed letter. The all-right event has probability equal to the product of the right masses and similarly for the all-left event. The earlier sibling subtrees at every level are unrestricted, so the distribution used to split these two masses is again common. Any later printed letter differs at a first later sibling on this chain, giving the strict order required. The chain for a given output position is unique on each realization. This gives the lower bound
\begin{equation}
 \sum_{h_1,\ldots,h_d}
 \min\left(\prod_i r_i(h_i),\prod_i l_i(h_i)\right)\label{eq:2}
\end{equation}
on the strict count for the composite law. In particular $U(nn',mm')\ge U(n,m)U(n',m')$.

For $a\ge0$ define $b(a)=\sup_{n\ge2}\log_n U(n,\lfloor n^a\rfloor)$. Taking $\lfloor\log_n N\rfloor$ copies of any fixed law by substitution and using monotonicity yields
\[
 b(a)=\lim_{N\to\infty}\log_N U(N,\lfloor N^a\rfloor)
     =\lim_{N\to\infty}\log_N S(N,\lfloor N^a\rfloor).
\]
Indeed the power of $n$ fits in $N$, the corresponding product of budgets fits in $\lfloor N^a\rfloor$, and \eqref{eq:1} costs at most a factor two. The defining supremum gives the reverse bound. The function is nondecreasing and lies between zero and $\min(1,a)$. It is concave by substituting boards of sizes $\lfloor N^t\rfloor$ and $\lfloor N^{1-t}\rfloor$ with respective powers $a,c$, for $0<t<1$. The product budget fits the power $ta+(1-t)c$. Taking the limits gives the concavity inequality. Continuity follows on the interior by concavity and at zero by the bound $b(a)\le a$. Decreasing secant slopes and $b(a)\le a$ also give the $1$-Lipschitz property.

Consequently
\begin{equation}
 E=\max_{a\ge0}\frac{1+b(a)}{2+a}
 =\sup_{n\ge2,\,m\ge1}\frac{\log(n U(n,m))}{\log(n^2m)}
 \in[1/2,2/3].\label{eq:3}
\end{equation}
The maximum exists since the quotient tends to zero at infinity. The range follows from $b(0)=0$ and $b(a)\le\min(1,a)$, with the upper quotient maximized at $a=1$. Use $a=\log_n m$ for one inequality and $m=\lfloor n^a\rfloor$, $n\to\infty$ for the other. In particular $U(n,m)\le n^{2E-1}m^E$, also true for $n=1$ since $U(1,m)=1$.

In fact $E\ge\log(9/2)/\log 18>1/2$. Request cell 2 on a three-cell board, then a fair choice of 1 or 3. The strict count is $3/2$, and $(9/2)^2>18$.

\subsection{Geometric bound with a mean length budget}

\begin{lemma}[Geometric count]\label{lem:geometric}
For any finitely supported law $P$ on finite words over $[n]$ with expected length $\mu$,
\begin{equation}
 \boxed{G(P)\le n^{2E-1}\mu^E.}\label{eq:4}
\end{equation}
\end{lemma}

When $\mu\le 1$, use $G(P)\le\sum_h P(\text{prefix }h)=\mu\le\mu^E$. For $\mu>1$ we first observe that the strict count of a word law is bounded by
\[
 \left(1+\frac{\mu}{k}\right)U(n,k)\qquad (k\text{ a positive integer}).
\]
Indeed, split the printed word into consecutive blocks of at most $k$ symbols, with all but the last of length $k$. For each block position, conditional on that block being nonempty, its law has strict count at most $U(n,k)$. Dropping the preceding blocks from its prefix and dropping the later blocks from its suffix cannot decrease the contribution in question. Both conditions on the full word imply the corresponding block conditions, and the minimum of two sums of nonnegative masses dominates the sum of their pairwise minima. Sum the bounds weighted by the probabilities of nonempty blocks, which add to at most $1+\mu/k$.

Use $d$ copies of $P$ and then $d$ copies of its reflection (replace $c$ by $n+1-c$) in \eqref{eq:2}. The composite word on $[n^{2d}]$ has expected length $\mu^{2d}$ by independence and conditioning on the outer word at each substitution. Index reflected prefixes by their original names. Retain terms where both halves have identical multiplicities for every prefix. Their products on the two sides are equal. If $z_v$ is the sum of $\prod_{i=1}^d\sqrt{r(h_i)l(h_i)}$ over tuples of multiplicities $v$, applying the block bound with $k=\lceil\mu^{2d}\rceil$ gives
\[
 2 n^{2d(2E-1)}\lceil\mu^{2d}\rceil^E\ \ge\ 2 U(n^{2d},k)
 \ \ge\ \sum_v z_v^2
 \ \ge\ \frac{G(P)^{2d}}{(d+1)^H},
\]
where $H$ is the number of possible nonempty prefixes of the fixed input law. The last inequality is Cauchy--Schwarz. Taking $2d$-th roots and then sending $d$ to infinity proves \eqref{eq:4}. The factor involving $H$ disappears for each fixed law. This yields a bound uniform in both sizes even when the two directional probabilities differ greatly.

\section{A shared capacity for weak suffixes}\label{sec:flow}

The next lemma is the main combinatorial step. Weak suffixes allow ties. The bound needs a shared capacity on just one side. All probabilities refer to one arbitrary law on words and all sums are finite.

\subsection{The flow estimate}

Fix integers $T\ge1$ and $n\ge1$. Fix a positive integer $B$ and put $D=1+\lfloor\log_2 T\rfloor$. Let $P$ be a law on words of length at most $T$ in $[n]$. Define $R(h),L(h)$ as in the strict count in Section~\ref{sec:counts}, now with inequalities $\ge,\le$ in the suffix. Write $s\in L_h$ if $s$ extends $h$ and satisfies this weak left condition, with $R_h$ defined similarly. A word extends itself. Let $c(h)$ denote the last symbol of $h$.

\begin{lemma}[One shared capacity]\label{lem:capacity}
Suppose a nonnegative amount $f(h)$ at every nonempty prefix satisfies
\begin{equation}
 f(h)\le \frac1n\min\{R(h),L(h)\}.\label{eq:5}
\end{equation}
Suppose further that there are nonnegative allocations $a(h,s)$ supported on $s\in L_h$ such that
\begin{equation}
 \sum_s a(h,s)=f(h),\qquad
 \sum_{h:c(h)=c} a(h,s)\le BnP(s)\quad\text{for each }(s,c).\label{eq:6}
\end{equation}
Then
\begin{equation}
 \sum_h f(h)\le H_B,\qquad
 H_B=C_*\,[B(2D-1)]^{1-E}T^E,\qquad
 C_*=1+\frac{1}{1-2^{-(E-1/2)}}.\label{eq:7}
\end{equation}
The constant is finite by \eqref{eq:3} and the three-cell example. The same holds when \eqref{eq:6} uses right extensions by reflecting the alphabet.
\end{lemma}

\subsubsection{Filter by two ages}

To compute the ages only, replace every maximal consecutive run of identical input symbols by its first symbol. In this sequence of run heads $x_1,x_2,\ldots$, define for $c=x_t$
\[
 A_t=t-\max(\{i<t:x_i<c\}\cup\{0\}),\qquad
 J_t=t-\max(\{i<t:x_i>c\}\cup\{0\}).
\]
Give \textbf{every original occurrence} in the run the pair of integer parts of $\log_2 A_t,\log_2 J_t$. At least one age is 1 since successive heads differ, and at the first head both are 1. Thus there are at most $2D-1$ pairs. Fix one pair. Retain all the original occurrences with this pair, including all copies in their runs. In the resulting filtered word, a run is a maximal consecutive string of equal symbols. Rank starts at one and increases by one at each successive occurrence in this filtered run, even across gaps in the input word. Retention, rank and serial position in the filtered word are all functions of the input prefix. Let $u$ denote the expected filtered length for this pair.

\textbf{Key property.} If a retained occurrence has a weak right suffix in the input, every run strictly after its own in the filtered word has symbol strictly greater than its own. For if $i<j$ are the head indices of this occurrence and a later retained run of the same symbol $c$, there was no strictly smaller symbol between them. Thus $A_j-A_i=j-i$. If the common lower-age band is $[2^v,2^{v+1})$, then $j-i<2^v$. Any larger symbol at $k$ between them has $A_k\le k-i<2^v$, excluding it from the filtered word. All later retained copies therefore belong to the same run. The weak left case follows by interchanging the ages. In particular if we emit at most one symbol per run, a weak condition at \emph{any} retained position of an emitting run guarantees the strict condition at the output of that run, even if emission was earlier.

\subsubsection{Ranks below $Bn^2$}

Write $M=Bn^2$. For each offset $j=0,\ldots,M-1$, emit just the retained occurrences of rank $<M$ whose \textbf{serial position within the filtered word} is $j$ modulo $M$. The modulus uses the filtered-word index throughout. The first $M-1$ ranks in a run occupy consecutive filtered positions, so each run emits at most once, and the output has expected length $\mu_j$, with $\sum_j\mu_j\le u$. Each retained prefix of these ranks contributes to precisely one offset.

For a fixed offset and fixed nonempty output prefix $g$, collect the input prefixes $h$ at which that emission occurs and gives $g$. The cylinders of these $h$ are disjoint since the $|g|$-th emission occurs only once and is determined when it occurs. By the key property the strict right and left masses of $g$ dominate the sums of the corresponding weak joint masses over those $h$. Thus by \eqref{eq:5}, $n\sum_h f(h)$ in this group is bounded by the smaller strict mass. The smaller mass is at most the geometric mean. Sum first over $g$ and apply \eqref{eq:4} to the output law at this offset. Summing over offsets and using concavity bounds the total for these ranks by
\begin{equation}
  n^{2E-2}\sum_j \mu_j^E\le n^{2E-2} M^{1-E} u^E=B^{1-E}u^E.\label{eq:8}
\end{equation}
For $M=1$ this part is empty.

\subsubsection{Ranks from $K$ to $2K-1$, with $K=2^j M\le T$ and $j\ge0$}

For this separate output law emit exactly the $K$-th occurrence of each run reaching that length. The output length is at most $\lfloor T/K\rfloor$, and its expectation is at most $u/K$. Associate every retained prefix $h$ of rank in this range to the output prefix $g$ through the emission of its current run. This association depends only on $h$. Write $F_g$ for the sum of its assigned $f(h)$.

\par\smallskip\noindent\textbullet\enspace For a fixed input word $s$ there are at most $K$ such prefixes of $s$ assigned to $g$. All belong to the run responsible for the $|g|$-th emission. Each with $s\in R_h$ ensures strict right protection at $g$. Hence $n F_g\le\sum_{h\mapsto g}R(h)\le K r(g)$, with $r(g)$ the output joint mass.
\par\smallskip\noindent\textbullet\enspace Every allocation to an extension $s\in L_h$ from any of these prefixes gives strict left protection at $g$. All have the same last symbol. By the capacity \eqref{eq:6} the total allocated to any one such $s$ is at most $BnP(s)$. Thus $F_g\le Bn l(g)$.

Multiplying the inequalities gives $F_g\le\sqrt{BK}\sqrt{r(g)l(g)}$. By Lemma~\ref{lem:geometric} the total for this range is at most
\begin{equation}
  \sqrt{BK}\, n^{2E-1}(u/K)^E
 = B^{1-E}u^E (M/K)^{E-1/2}.\label{eq:9}
\end{equation}
Since $K=2^jM$, summing the geometric series and \eqref{eq:8} gives $C_* B^{1-E}u^E$. The expected filtered lengths add to at most $T$ over all age pairs. Concavity gives $\sum_{\rm pairs}u^E\le(2D-1)^{1-E}T^E$, proving \eqref{eq:7}. In particular no lower bound on prefix probabilities or uniformity of the input law is required.

\subsection{A deterministic rule at one resolution}

For each nonempty input prefix choose an action from $+, -, \downarrow$. For a word $s$ charge
\begin{equation}
 \begin{aligned}
 W(s)={}&\frac1n\#\{+\text{ choices with weak right suffix}\}\\
 &+\frac1n\#\{-\text{ choices with weak left suffix}\}\\
 &+Bn\sum_{c=1}^n\sum_{d\in\{R,L\}}
 \mathbf1\{\text{some }\downarrow\text{ at }c\text{ has weak suffix }d\}.
 \end{aligned}\label{eq:10}
\end{equation}
Every position is acted on, and $\downarrow$ is just an action in this word problem. The last term charges a cell at most once per direction, however often it recurs.

\begin{lemma}[Deterministic prefix table]\label{lem:table}
There is a deterministic prefix table with $W(s)\le 6H_B$ on every word of length at most $T$.
\end{lemma}

Fix any law $P$. Consider a network with source, prefix vertices $h$, vertices $(s,c,d)$ for word, cell and direction, and sink. The source capacity into $h$ is $\min(R(h),L(h))/n$. From $h$ put an arc to every $(s,c(h),d)$ for which $s\in d_h$. These arcs have capacity $T+1$, exceeding the source cut, whose capacity is at most $\mathbb E|s|/n\le T/n$. Each triple has sink capacity $BnP(s)$.

A cut of minimum capacity therefore crosses no middle arc. At source-side prefixes choose $\downarrow$, and elsewhere choose the cheaper sign for this law. The expected cost is at most the cut capacity because every incurred triple must also lie on the source side. Conversely, for any table put the descending prefixes and exactly their incident triples on the source side. The cut costs at most its expected charge. Thus the minimum expected charge equals the minimum cut. For clarity, maximum flow equals this cut even for real capacities. A maximum exists by compactness, its residual network has no source-to-sink augmenting path, and the set reachable from the source defines a cut with all outgoing arcs saturated and incoming flows zero.

Split a maximum flow into the amounts going to left and right triples. Each part separately satisfies \eqref{eq:5} and \eqref{eq:6} in its direction by source and sink capacities and conservation. Lemma~\ref{lem:capacity} gives minimum expected charge at most $2H_B$.

Finite zero-sum minimax for words against tables now gives a distribution of tables with this bound in expectation on \textbf{every fixed word}. Choose the deterministic table $\pi^*$ once and for all by maximizing $\Pr_{\pi}[\pi(h)=a]$ over the three actions at every prefix $h$, breaking ties deterministically. Each chosen action has unconditional marginal probability at least $1/3$ under the mixture. We do not condition on reaching the prefix.

Now fix an arbitrary word $s$. Each sign charge of $\pi^*$ on $s$ occurs in the mixture with probability at least $1/3$. For every triple $(s,c,d)$ charged by $\pi^*$, select the earliest witnessing prefix $h$ of $s$ where $\pi^*(h)=\downarrow$ at $c$ and the remaining suffix is weakly in direction $d$. Both $s$ and $\pi^*$ are fixed before this selection. If the sampled table chooses $\downarrow$ at this particular $h$, it charges the same triple, regardless of its other actions. The probability is at least $1/3$ by the unconditional marginal. Summing these indicators with their costs gives $W_{\pi^*}(s)\le3\mathbb E_\pi W_\pi(s)\le6H_B$. This proves Lemma~\ref{lem:table} simultaneously for every word, including words generated in response to earlier actions.

\section{From prefix tables to adaptive forecasts}\label{sec:excursions}

A descent pays for noise at the next resolution, even if the residual ultimately has the opposite sign to the one chosen. We first answer a known distribution over Nature's policies.

\subsection{Conditional means and a fixed grid}

Let $N$ be the largest power of two at most $\sqrt T$. For every $n=1,2,4,\ldots,N$ partition $[0,1]$ into cells $I_{n,i}$ of width $1/n$, indexed by $0\le i<n$, with left endpoint $i/n$. Use left-closed, right-open intervals except that the last includes 1. For $n<N$ make two accounts per cell, with reports
\[
 p_{n,i,+}=\max(0,(i-1/2)/n),\qquad
 p_{n,i,-}=\min(1,(i+3/2)/n).
\]
At $N$ use one account per cell at its midpoint. All accounts start at zero. These reports form the entire grid. On an update at an account with report $p$, add $y-p$ to its residual $Z$. Distinct accounts may use the same report. At every date the exact error is bounded by $\sum |Z|$ by the triangle inequality separately at each exact report.

With this grid there are finitely many pure public-history policies for each player. Against any distribution over Nature's pure policies we may construct a deterministic response knowing that distribution. Just before acting it computes the probability $q$ of bit one conditional on the public history under that law and its own earlier choices. Histories of probability zero may be filled arbitrarily. The simultaneous timing makes this probability independent of the current action at the given history. A uniform bound for the probability of exceeding a fixed threshold suffices by finite minimax applied to the indicator of that event. The score on the exceptional event is at most $T$. In particular the final forecaster need not observe $q$. Private random seeds of either side can be sampled in advance, inducing distributions on pure policies on the finite history tree. More explicitly, for a fixed law $\nu$ the response $\phi_\nu$ below breaks all ties deterministically. Induction on a reachable public history reconstructs all past conditional means, selected accounts, balances and residue words from the outcome prefix and $\nu$, even if several accounts have the same report. Thus the updates are predictable before each bit and $\phi_\nu$ is a pure public-history policy.

\subsection{Response rule and the word on which it is evaluated}

For an account at resolution $n$, give priority to a \textbf{correction} if, for some $s\in\{-1,1\}$,
\[
 s Z>1,\qquad s(q-p)\le-1/(4n).
\]
Choose any one eligible account by a fixed ordering and update it with this date's bit. Its report is the actual action.

If no correction is possible this is a \textbf{placement}. At every nonfinal resolution $n<N$ append the index $i$ of the cell containing $q$ to the word for residue $i\bmod 4$ at that resolution. Use the table of Lemma~\ref{lem:table} with parameters $n,T$ and a common integer weight $B\ge1$ on each word (add one to indices to use $[n]$). Each residue word uses a subset of the full alphabet, and we keep the original spacing and the scale $n$ in the charge. Obtain an action at every such resolution, even those not reached by the following search.

Starting at 1 and doubling $n$, descend on $\downarrow$ and stop at the first sign, reporting and updating the corresponding account of the cell containing $q$. If no earlier sign is used, update the midpoint account at $N$. Just one account is updated on the date. Correction dates contribute no letters. Each table is applied to a word of length at most $T$, so its deterministic bound holds on every realized word under this response.

Write $W_n$ for the sum of \eqref{eq:10} over the four words of resolution $n$. Put $D=1+\lfloor\log_2 T\rfloor$. We have
\begin{equation}
 W_n\le24H_B=24C_* [B(2D-1)]^{1-E}T^E.\label{eq:11}
\end{equation}

\subsection{Noise and final excursions}

Let $L=\log(2T)$. Except on an event of probability at most $T^{-2}$, simultaneously for each account at resolution $n$ and every chronological interval containing $u$ updates of that account,
\begin{equation}
 \left|\sum_{\rm updates}(y-q)\right|\le u/(8n)+128 n L.\label{eq:12}
\end{equation}
Indeed for either sign of the sum and $\lambda=1/(8n)$, conditional expectation of $\exp(\pm\lambda(y-q))$ is at most $\exp(\lambda^2)$ by $e^x\le1+x+x^2$ on $[-1,1]$, centering and boundedness. The update indicator is predictable. Thus the exponential of the signed sum times $\lambda$ minus $\lambda^2 u$ has expectation at most one for each fixed interval. Markov bounds each failure by $(2T)^{-16}$. There are fewer than $3N$ accounts, two signs and at most $T^2$ intervals. The union bound $6NT^2(2T)^{-16}\le T^{-2}$ proves \eqref{eq:12}.

On \eqref{eq:12} pay one unit per account. For an account ending with $s Z>1$ for $s=\pm1$, take its final excursion, beginning with the update crossing from $s Z\le1$ to $s Z>1$ and lasting to the end. Its first update must be a placement, since a correction requires magnitude greater than one and a single increment has magnitude at most one. Every correction on this account within the excursion has drift in direction $s$ at most $-1/(4n)$.

For an interior level $n<N$, a placement at a sign account with sign $\sigma$ has $\sigma(q-p)$ between $1/(2n)$ and $3/(2n)$ when unclipped. A clipped account at 0 or 1 has monotone residual in direction $\sigma$ and drift at most $1/n$ in that direction. Hence on adding the $1/(8n)$ per update from \eqref{eq:12}, corrections can be discarded and placements can give positive cost only for $s=\sigma$, at most $2/n$ each. At $n=N$ the placement cost including this allowance is at most $1/N$ in either direction. Altogether each final excursion costs, above the one unit,
\begin{equation}
 128 n L + \begin{cases}
 (2/n)\,{\bf1}_{s=\sigma}\,u_P & n<N,\\
 u_P/N & n=N,
 \end{cases}\label{eq:13}
\end{equation}
where $u_P$ counts only placements updating that account during its final excursion. The direction of the excursion may be opposite the intended sign. The first term covers this case as well.

\subsection{Charging the final excursions}

An account of cell $i$ at resolution $n$ has report in $[(i-1/2)/n,(i+3/2)/n]$. If $n\ge2$ its parent has resolution $m=n/2$ and index $j=\lfloor i/2\rfloor$. The child account's report also lies in $[(j-1/2)/m,(j+3/2)/m]$, by the same bounds after rescaling. Consider either resolution $m$ (its own or its parent's), writing $j$ for the index there. On a later placement in the same residue word with strictly smaller index, $q\le(j-3)/m$. On one with strictly larger index, $q\ge(j+4)/m$. In the first case a positive excursion still above one would have made correction eligible, and in the second a negative excursion would have done so. The margins are at least $5/(2m)\ge 1/(4n)$.

It follows that each placement updating the account on its final excursion has a weak right suffix for $s=+1$ and a weak left suffix for $s=-1$, within the corresponding modulo-$4$ residue class at its own level and at its parent level when present. This conclusion uses all later \emph{placements}, regardless of the level at which they stop. Consequently the total variable cost in \eqref{eq:13} is at most $2\sum_{n<N}W_n+T/N$. The sign chosen at a charged placement is exactly the one required in \eqref{eq:10}.

For the noise term, at $n=1$ there are at most two accounts. At any $n\ge2$ use the first placement updating each account on its final excursion. At the parent level $m=n/2$ its action had to be $\downarrow$, with the just-proved weak suffix in direction $s$. Thus its parent cell and direction are charged in \eqref{eq:10}. One parent $\downarrow$ charge for a fixed cell and direction is shared by at most four child accounts, two cells with at most two signs each, and $n=2m$. Hence the sum of resolutions over final excursions is at most $2+(8/B)\sum_{m<N} W_m$. This controls both signs even when a cell was visited many times.

The factor four is tight for this charging rule. Take $T=64$, $N=8$ and all bits one. Use $q=1/8$ for four dates, $q=3/8$ for five, then $q=1$. On the first nine dates descend at levels one and two. At resolution four choose plus on the first two visits to each cell and minus thereafter. Then stop at the root with plus on all remaining dates. These actions depend only on the corresponding word prefixes. The reports in cells zero and one are respectively $(0,3/8)$ and $(1/8,5/8)$. After nine dates their balances are $(2,5/4)$ and $(7/4,9/8)$. No correction intervenes, since each balance first exceeds one on its last update before $q$ rises to at least its report. All four excursions charge the same parent cell zero in the right direction.

Combining \eqref{eq:11}--\eqref{eq:13}, the exact score is at most
\[
 3N+T/N+2\sum_{n<N}W_n
       +128 L\left(2+\frac8B\sum_{n<N} W_n\right).
\]
Choose $B=D$, so $L\le 2B$. There are at most $D$ levels, $T/N\le2\sqrt T$, and $E\ge1/2$. Thus the threshold is $O(T^E D^{3-2E})$. Apply minimax on the finite policy space to the event of exceeding the deterministic threshold obtained by substituting \eqref{eq:11}. The exceptional event contributes at most $1/T$ to the expectation since $C_T\le T$. This proves the asserted uniform bound, including $N=1$.

For the explicit constant, $(9/2)^{25}>18^{13}$ gives $E>13/25$ by the three-cell example. Since $(100/99)^{50}<2$, the constant $C_*$ in \eqref{eq:7} is at most 101. With $B=D$, \eqref{eq:11} yields $W_n\le24\cdot202\,T^E D^{2-2E}$. Since $3-2E\ge 5/3>1$, we have $256 L\le512D\le512 T^E D^{3-2E}$. Use $\log(2T)\le2D$ in the final bound there. The base costs, midpoint cost and expected exceptional contribution total at most $(5+512+1)T^E D^{3-2E}$. The other terms cost at most $24\cdot202\cdot(2+2048)T^E D^{3-2E}$. Their sum fits $2^{24}$ times this rate, also covering the threshold used for the tail.
\paragraph{Remark (private coins in place of outer minimax).}
We can generate $q$ directly using the interval weights of Appendix~\ref{sec:transfer}. For each account of resolution $n$, chronological interval $I$ and sign $\eta=\pm1$, start a weight at one. Multiply it by $1+\eta\lambda_n(y-q)$ on updates of that account in $I$, where $\lambda_n=1/(8n)$. Their sum $M$ starts at $M_0\le6NT^2$. Previewing the deterministic response on a copy of the state identifies one account and a change $a(q)(y-q)$ with $|a(q)|\le M/8$. Commit only the chosen preview, including its placement words.

Take $0$ if $a(0)\le0$, or $1$ if $a(1)\ge0$. Otherwise bisect for $2D$ steps, keeping $a(l)>0>a(r)$ or taking any zero immediately. No continuity is needed. At gap $\Delta=2^{-2D}\le T^{-2}$ put $\pi=-a(r)/(a(l)-a(r))$. Choose $l$ with probability $\Delta\lfloor\pi/\Delta\rfloor$ using $2D$ fresh private bits, and $r$ otherwise. Conditional on the past and either current bit, exact mixing increases $M$ in expectation by $\pi a(l)\Delta\le M\Delta/8$. Rounding adds at most $M\Delta/4$. Thus $\mathbb E M_T\le6NT^2 e^{3/8}$, and Markov gives $M_T\le(2T)^{16}$ except with probability at most $T^{-2}$. Applying $\log(1+v)\ge v-v^2$ to both signs gives $\lambda_n|\sum(y-q)|-\lambda_n^2u\le16\log(2T)$ on each interval, exactly \eqref{eq:12}. The remaining charges hold pathwise. This removes the conditional-mean oracle and the outer minimax step. It still requires the finite deterministic tables of Lemma~\ref{lem:table} and gives no polynomial running-time bound.

\section{Splitting the budget and comparing horizons}\label{sec:split}

The bridge to oblivious play is Lemma~\ref{lem:oblivious} in Appendix~\ref{sec:batches}. For $n,m\ge1$ and $T\ge16n^2m$, one bit law forces at least $nU(n,m)/(2048\log_2(4m))$ in expected error. Repeated visits are allowed.

To see the equality of powers directly, fix $n,m$ in \eqref{eq:3} and take the largest $d$ with $16(n^2m)^d\le T$. Substitution and \eqref{eq:14} give
\[
 V_o(T)\ge\frac{(nU(n,m))^d}{2048\log_2(4m^d)}.
\]
Take the lower limit of the logarithmic ratio as $T\to\infty$ before the supremum over $n,m$. The denominator contributes only $O(\log(d+1))$ to the logarithm, so the lower limit is at least $E$. The adaptive upper bound gives the reverse inequality. This section proves a stronger statement. The oblivious law at horizon $T$ can achieve $T^E$ up to a fixed power of a logarithm, even if the supremum in \eqref{eq:3} is approached very slowly by particular constructions.

Use $D(X)=1+\lfloor\log_2 X\rfloor$ for $X\ge1$. For integer $X\ge1$ define the finite maximum
\[
 A(X)=\max_{n^2m\le X}\ nG(P),
\]
where $n$ is a power of two (including one), $m\ge1$ is integral and we also maximize over laws on words of length at most $m$ on $[n]$. The maximum exists by continuity on finitely many compact simplices. We have
\begin{equation}
 1\le A(X)\le X^E,\qquad
 \lim_{X\to\infty}\frac{\log A(X)}{\log X}=E.\label{eq:16}
\end{equation}
For the upper bound use \eqref{eq:4}. For the lower limit fix $n,m$ in \eqref{eq:3}, substitute $d$ copies of a maximizing law for $U(n,m)$, and embed $n^d$ letters in order into the next power of two, at most $2n^d$. This costs budget at most $4(n^2m)^d$ and gives $A(X)\ge(nU(n,m))^d$ whenever this budget fits, since $G$ dominates the sum of minima. Use the largest such $d$ and take the supremum over fixed $n,m$.

\subsection{A split at the square root of the budget}

We will prove, for every positive integer $X$,
\begin{equation}
 \boxed{A(X^2)\le 512\,D(X)^2 A(X)^2.}\label{eq:17}
\end{equation}
In particular this uses a bound in the opposite direction to substitution.

Fix any input law counted in $A(X^2)$ with $n=2^a$, $n^2m\le X^2$, so $a\le\log_2 X$. At level $j=0,\ldots,a$ project each letter to its block in a partition of $[n]$ into $p=2^j$ consecutive blocks of size $q=n/p$. On this projected word use the \textbf{two ages on run heads} of the flow proof in Section~\ref{sec:flow}. Each original visit has an age pair at this level (meaning the two dyadic classes), and a rank $k_j$ in the equal-symbol run of the word filtered by its pair at this level. Compute these separately at each level, always from the entire projected input. There are at most $2D(m)-1\le4D(X)$ pairs per level.

For each input prefix $h$, let $x_j=q^2 k_j$ at its last visit. All these quantities are functions of $h$. Classify the visit as follows.

\par\smallskip\noindent\textbf{1.} If $x_0\le X$, use the initial segment case.
\par\smallskip\noindent\textbf{2.} Otherwise, if there is a first $j$ with $x_j>X$ and $x_{j+1}\le X$, use that split.
\par\smallskip\noindent\textbf{3.} In the remaining case $x_a>X$, and we use the final level.

No monotonicity of $k_j$ in $j$ is being asserted.

\textbf{Initial segment.} At level zero all visits have the same symbol, same pair and rank equal to the original date. The eligible positions are therefore covered by truncating at $\lfloor X/n^2\rfloor$. Strict suffixes survive truncation, so $n$ times the sum of $\sqrt{r(h)l(h)}$ in this class is at most $A(X)$, or zero if the truncation is empty.

\textbf{One split.} Fix the level $j$ and the parent age pair. Call the visits assigned to this split and parent pair selected. We keep track of their child age pairs $\gamma$ separately. Set
\[
 K=\lfloor X/q^2\rfloor+1,\qquad s=q/2,\qquad M=\lfloor X/s^2\rfloor.
\]
Selected visits have parent rank at least $K$ and child rank at most $M$. We may suppose the class nonempty. In the level-$j$ word filtered by its fixed pair, emit the $K$-th letter of every run reaching $K$. Let $Q$ be this output law. Its alphabet is $[p]$, and its length is at most $\lfloor m/K\rfloor$. Since $K>X/q^2$, we have $p^2 m/K\le X$. Hence $p G(Q)\le A(X)$.

Each selected prefix $h$ identifies a nonempty output prefix $g$ through the emission of its current parent run. It also specifies a half $b\in\{0,1\}$ of that parent block, hence a particular child block once $g$ is fixed. Both identifications are determined by $h$. Write $r_Q(g),l_Q(g)$ for the strict joint masses in $Q$. A strict right success at $h$ implies a weak right suffix in both projections. Thus it gives a strict right success at $g$ by the key property in the flow proof. The same holds on the left.

Fix $g,b$. They determine the child symbol $c$. For a child age pair $\gamma$, let $R_\gamma$ be the probability under the input law that some selected visit with data $(g,b,\gamma)$ has a weak right suffix in the \emph{full} child projection. Define $L_\gamma$ by weak left suffixes. Each witness also has the corresponding weak parent suffix, hence a strict suffix at the emission $g$. In particular $R_\gamma\le r_Q(g)$ and $L_\gamma\le l_Q(g)$.

\paragraph{Conditioning on a child witness.}
For each fixed $\gamma$ we claim
\begin{equation}
 \sum_{h\mapsto(g,b,\gamma)}\sqrt{r(h)l(h)}
 \le \frac{2A(X)}{s}\sqrt{R_\gamma L_\gamma}.\label{eq:18}
\end{equation}
If either mass vanishes, strict input success on that side is impossible for every prefix in the sum. Otherwise flip a fair coin to choose a direction, then sample the input word conditional on the corresponding witness event. The right and left parent successes may overlap, as may the two witness events. The coin selects two separate conditional laws, so no disjointness between directions is needed.

For a selected prefix $h$ in the sum let $u(h)$ record the within-block positions in $[s]$ from the start of its filtered child run through its last visit. Retain every entry of this run up to $h$, including unselected visits and visits before the parent emission. Thus $h$ determines $u(h)$ and $|u(h)|=k_{j+1}\le M$.

\begin{claim}[Unique run and occurrence on a fixed side]\label{clm:run}
Fix a split level $j$, a parent age pair, an emitted prefix $g$, a half $b$, a child age pair $\gamma$ and one direction. On any input word with a qualifying weak witness on that side there is a unique filtered child run containing all such witnesses. For fixed $u$, at most one selected occurrence with data $(g,b,\gamma,u)$ can have strict input success on that side.
\end{claim}
\begin{proof}
The split selects the first downward crossing of $X$ by the successive costs $x_j$. This is a prefix rule even when the ranks $k_j$ or the costs rise again at later levels. For the fixed parent filter, $g$ includes the entire output through the current emission. Its length specifies the emission number. Two distinct emissions on one word therefore cannot produce the same $g$, even if their last symbols coincide.

The last symbol of $g$ and the half $b$ determine the child symbol $c$. In the child word filtered by $\gamma$, the first qualifying witness has a weak suffix in the full projection. By the key property of Section~\ref{sec:flow}, every subsequent filtered run is strictly on the chosen side of $c$. Thus no other run contains a witness. Strict success in the original word implies weak success in the projection. Within the unique run the rank $|u|$ identifies one visit, precisely because $u$ includes the intervening unselected visits. This proves the assertion separately on each side.
\end{proof}

Print the first $M$ entries of the qualifying run, or the whole run if shorter, using within-block positions. This law may use the future to choose the run. On strict input success at $h$ the experiment for that direction prints $u(h)$ with strict suffix success, because the within-block order preserves the original order. Claim~\ref{clm:run} makes these input events disjoint for fixed $u$ on that side. The two directions can use different runs.

Write $H_u=\{h:h\mapsto(g,b,\gamma),\ u(h)=u\}$ for the group in \eqref{eq:18} with printed prefix $u$. The mixed law has masses
\[
 r'(u)\ge \frac{\sum_{h\in H_u}r(h)}{2R_\gamma},\qquad
 l'(u)\ge \frac{\sum_{h\in H_u}l(h)}{2L_\gamma}.
\]
Cauchy--Schwarz within each group bounds its contribution by
$2\sqrt{R_\gamma L_\gamma}\sqrt{r'(u)l'(u)}$. Summing proves \eqref{eq:18} because $s^2M\le X$.

\paragraph{Disjointness across child age bands.}
For $\gamma=(v,0)$ with $v>0$, the lower age at the original child run head is at least two. Its immediately preceding head exists and must be strictly larger than $c$, since adjacent heads differ. Two witnesses for distinct positive bands must lie in different original runs of $c$, as all visits in a run share one pair. The larger head immediately before the later run violates the weak left suffix at the earlier witness. Thus the weak left events are pairwise disjoint in this family. Reflection gives the other family, so
\[
 \sum_{v>0}L_{(v,0)}\le l_Q(g),\qquad
 \sum_{v>0}R_{(0,v)}\le r_Q(g).
\]
There are at most $D(m)-1\le2D(X)$ positive bands in either family. For example, $\sum_{v>0}R_{(v,0)}\le2D(X)r_Q(g)$. Treating $(0,0)$ separately and applying Cauchy--Schwarz to each family gives
\[
 \begin{aligned}
 \sum_\gamma\sqrt{R_\gamma L_\gamma}
 &\le (1+2\sqrt{2D(X)})\sqrt{r_Q(g)l_Q(g)}\\
 &\le 4\sqrt{D(X)}\sqrt{r_Q(g)l_Q(g)} .
 \end{aligned}
\]
Sum \eqref{eq:18} over $\gamma$, the two halves and $g$. Since $n=2ps$, at this level and parent pair we obtain
\begin{equation}
 n\sum_{h\ \mathrm{selected}}\sqrt{r(h)l(h)}
 \le 32\sqrt{D(X)}\,pG(Q)A(X).\label{eq:19}
\end{equation}

\textbf{Final level.} For each fixed age pair at level $a$, emit rank $X+1$ of each filtered run that reaches it. This output has budget $n^2\lfloor m/(X+1)\rfloor\le X$. Associate each selected final-level prefix to the output prefix of its run. For fixed output prefix the original strict right successes are disjoint, since two different occurrences of the same actual letter cannot both have strict right suffixes. Each implies strict output success. The same holds on the left. Cauchy--Schwarz therefore bounds the sum of geometric means for that prefix by its output geometric mean. This costs at most $A(X)$ after multiplying by $n$ for each pair. An empty class costs zero.

\textbf{Summing the cases.} To sum over parent pairs we use their actual mean lengths.

For any parent output $Q$ above with mean length $\mu$,
\[
 G(Q)\le 6 A(X)\sqrt{\mu/X}.
\]
For $\mu<1$, use $G(Q)\le\mu\le\sqrt\mu=\sqrt X\sqrt{\mu/X}\le2A(X)\sqrt{\mu/X}$ and $A(X)\ge\sqrt X/2$ from the largest dyadic alphabet of size at most $\sqrt X$ and one letter. Otherwise set $k=\lceil\mu\rceil$, so $k\le\lfloor X/p^2\rfloor$ by the deterministic output budget. Take the largest dyadic $p'\le\sqrt{X/k}$, which satisfies $p'\ge p$ and $p'\ge\sqrt{X/(2\mu)}/2$. Split the word into blocks of length at most $k$ as in the block estimate in Section~\ref{sec:counts}. The grouping argument for the geometric mean uses $\sum_i\sqrt{r_i l_i}\le\sqrt{(\sum_i r_i)(\sum_i l_i)}$. Each conditional block law embeds into $[p']$ with geometric count at most $A(X)/p'$. There are at most two blocks in expectation. This proves the inequality since $4\sqrt2\le6$.

For fixed $j$ the parent output laws are determined by the parent age pair alone. Their mean lengths sum to at most $m/K\le X/p^2$ since the parent filters partition the visits and each emission costs at least $K$ visits. Thus Cauchy--Schwarz gives $\sum_{\rm parent\ pairs} pG(Q)\le12\sqrt{D(X)}A(X)$. By \eqref{eq:19}, the contribution at this level is at most $384D(X)A(X)^2$. There are at most $D(X)$ split levels. Including both boundary cases gives
\[
 nG(P)\le384D(X)^2 A(X)^2+(1+4D(X))A(X)
 \le512D(X)^2 A(X)^2
\]
since $A(X),D(X)\ge1$. Maximizing over the input law $P$ and admissible sizes proves \eqref{eq:17}.

\subsection{Iteration and return to oblivious strings}

For $X\ge2$ put $X_i=X^{2^i}$. Since $D(X_i)\le 2^i D(X)$, iteration of \eqref{eq:17} gives
\[
 \frac{\log A(X_j)}{2^j}
 \le \log A(X)+\sum_{i=0}^{j-1}2^{-i-1}\log\big(512\cdot 2^{2i}D(X)^2\big).
\]
The weights $2^{-i-1}$ and the weights $i2^{-i-1}$ both sum to one over $i\ge0$. The left side tends to $E\log X$ by \eqref{eq:16}. Using $512\cdot2^2=2048$ yields
\begin{equation}
 A(X)\ge X^E/(2048 D(X)^2).\label{eq:20}
\end{equation}
This also holds at $X=1$.

Let $P$ maximize $A(X)$ with alphabet size $n$ and budget $m$. Then $G(P)\ge1$ since at these same sizes a singleton is feasible. Substitute an independent reflected copy of $P$ at every letter of $P$. We have
\begin{equation}
 U(n^2,m^2)\ge\sum_{h,k}\min(r(h)l(k),l(h)r(k))
 \ge\frac{G(P)^2}{128D(X)}.\label{eq:21}
\end{equation}
For the second inequality discard terms of $G$ with zero product or ratio $r/l$ outside $[2^{-4D(X)},2^{4D(X)})$. Their contribution is at most $2m\,2^{-2D(X)}\le1/2$, using $m\le X<2^{D(X)}$ (for $D(X)=1$ use $m=1$). Divide the rest into $8D(X)$ dyadic ratio bands. Within a band the two cross products have ratio between $1/2$ and $2$. Their minimum therefore dominates $1/\sqrt2$ times the product of the two geometric means. Cauchy--Schwarz on the band totals and the retained mass $\ge G(P)/2$ give the claimed constant.

For $T\ge16$ take $X=\lfloor\sqrt T/4\rfloor$. Then $16(n^2)^2 m^2\le16X^2\le T$ and $X\ge\sqrt T/8$. In particular $4m^2\le T/4$, so $\log_2(4m^2)\le D(T)$, and $D(X)\le D(T)$. By the oblivious transfer \eqref{eq:14} in Appendix~\ref{sec:batches}, \eqref{eq:20} and \eqref{eq:21},
\begin{equation}
 V_o(T)\ge\frac{A(X)^2}{2048\cdot128\,D(X)\log_2(4m^2)}
 \ge 2^{-44}\,T^E D(T)^{-6}.\label{eq:22}
\end{equation}
Indeed $X^{2E}\ge T^E/16$ since $2E\le4/3$. Squaring \eqref{eq:20} costs four powers of $D(X)$, reflection costs one more and the batch transfer costs one power of $D(T)$. The denominator constant is $16\cdot2048^2\cdot128\cdot2048=2^{44}$.

For $1\le T<16$, repeat one fair bit on every date. All discrepancies have the same sign on each resulting string, so the first report alone gives expected error $1/2$. This exceeds $2^{-44}T^E D^{-6}\le 15\cdot 2^{-44}$. Thus at every horizon one law forces the bound uniformly over real-report forecasters. Dividing the adaptive upper bound by \eqref{eq:22} gives $1\le V_a(T)/V_o(T)\le2^{68}D^{9-2E}=O(D^8)$ since $E\ge1/2$. Taking logarithms gives both limits in Theorem~\ref{thm:equivalence}.

\subsection{A converging interval from finite programs}

For each integer $t\ge2$ let
\[
 F(t)=\max_{n^2m\le t}\ n U(n,m),\qquad n,m\in\mathbb N_{>0}.
\]
By \eqref{eq:3} and \eqref{eq:20}--\eqref{eq:21},
\[
 \frac{t^E}{2^{31} D(t)^5}\le F(t)\le t^E.
\]
Indeed use $X=\lfloor\sqrt t\rfloor$, so $X^{2E}\ge t^E/4$, and reflect a maximizing law for $A(X)$. The constant is $4\cdot2048^2\cdot128=2^{31}$. For each $n,m$, $U(n,m)$ is a finite rational linear program. Use a probability per word and a nonnegative variable per nonempty prefix constrained above by each of its two joint masses. Maximize the sum of these variables. The result can, for instance, be evaluated by enumerating vertices and using rational arithmetic. Thus the interval
\[
 \left[\frac{\log F(t)}{\log t},\
 \frac{\log F(t)+31\log 2+5\log D(t)}{\log t}\right]
\]
contains $E$ and shrinks to a point. This establishes computability with no efficiency claim.

\subsection{A split-free comparison at a squared horizon}\label{sec:comparison}

For all positive integers $T$, with $D=1+\lfloor\log_2 T\rfloor$, we have
\[
 \boxed{V_a(T)\le C D^3\sqrt{V_o(T^2)}}.
\]
Here $C$ is absolute. This argument uses just two levels of word substitution. It compares different horizons and gives no constant-factor conclusion at equal horizons.

\subsubsection{The price of a pair of reflected words}

Use the strict count notation in Section~\ref{sec:counts}, and put $V=V_o(T^2)$. By restarting a near-optimal oblivious forecaster on each of $b$ fixed blocks of length $t$, we get $V_o(bt)\le bV_o(t)$. On every fixed string, the expected score within each block satisfies the guarantee, and the triangle inequality at each exact report bounds the total by their sum. Let the optimality slack tend to zero.

The oblivious transfer in Appendix~\ref{sec:batches} gives
\[
 a U(a,m)\le 2048\log_2(4m) V_o(t)
 \qquad (t\ge16a^2m).
\]
In particular $V\ge 2^{-16}T$ by taking $a=T$, $m=1$, $t=16T^2$ and applying the block inequality.

Let $Q$ be a law of words on $n$ symbols, of length at most $T$ and expected length $\alpha\le 2T/n^2$. At each position of a word from $Q$, substitute an independent word drawn from the reflected law. Take the lexicographically ordered alphabet on $n^2$ pairs. The resulting law has mean length $\alpha^2$. Write $H$ for its strict count, the sum of the minima. By the substitution rule in Section~\ref{sec:counts}, indexing prefixes of the reflected copy by their preimages,
\begin{equation}
 H\ge \sum_{g,h}\min\{r(g)l(h),l(g)r(h)\},
 \qquad H\ge \left(\sum_g\min\{r(g),l(g)\}\right)^2.
\label{eq:F1}
\end{equation}
Here $r,l$ are for $Q$. We claim
\begin{equation}
 H\le 2^{22}D\,\frac{\alpha V}{T}.\label{eq:F2}
\end{equation}
For $\alpha<1$, use $H\le\alpha^2\le\alpha$ and $V\ge 2^{-16}T$. Otherwise let $a=\lfloor 2T/\alpha\rfloor\ge n^2$ and $m=\lceil\alpha^2\rceil$. Embed the pair alphabet in $[a]$ in order. Split the resulting word into blocks of length $m$, with a possible shorter last block. The expected number of nonempty blocks is at most $1+\alpha^2/m\le 2$. Each block's contribution to $H$ is at most its probability of existence times $U(a,m)$. Indeed, a strict suffix stays strict inside the block. Grouping full prefixes ending in that block by their prefixes within the block can only increase the sum of minima of the two masses. The masses after dropping earlier blocks and the suffix after the block are precisely the in-block masses multiplied by the probability of existence. Thus $H\le2U(a,m)$.

We have $16a^2m\le128T^2$, $a\ge T/\alpha$, and $\log_2(4m)\le \log_2(8T^2)\le5D$. Apply the lower transfer with $t=128T^2$ and the block inequality with $b=128$. Then $H\le 2\cdot2048\cdot5D\cdot128 V/a$, proving \eqref{eq:F2}.

\subsubsection{A finite estimate on the flow}

Use the weak flow conditions \eqref{eq:5} and \eqref{eq:6} in Section~\ref{sec:flow} with $B=D$, left capacity $BnP(s)$, and $n^2\le T$. We obtain
\begin{equation}
 \sum_h f(h)\le 2^{13} D^2\sqrt V.\label{eq:F3}
\end{equation}
By reflection this suffices for either direction. The point of \eqref{eq:F1} is to multiply the right bound for one prefix and the left bound for a potentially different prefix.

For clarity we specify the filters used in this estimate. First represent each maximal constant run of the input by its initial symbol, keeping the multiplicity separately. On this sequence of run heads compute the ages since the last strictly smaller and the last strictly larger symbol, using position zero as default. The two ages at the first head are both one. At every subsequent head one is one because the preceding head is different. Thus there are at most $2D$ pairs of dyadic age classes. Assign the head's pair to all occurrences in its run and filter the original input by this pair. All decisions are determined by prefixes. If a retained occurrence has a weak right suffix, every later retained equal belongs to its own filtered run. Indeed the lower ages at the two corresponding heads differ by their distance in the head sequence. If both are in $[2^u,2^{u+1})$, the distance is below $2^u$. Every intervening larger symbol has lower age below $2^u$ and is filtered out. For the same original run this conclusion holds immediately. Exchange larger and smaller for the other direction. Consequently a weak condition at any occurrence in a filtered run gives a strict condition at its emission when we emit at most once per run.

For each pair of classes use the following groups, with $M=Bn^2$. In each group let $F$ be its sum of $f(h)$. Define a nonnegative weight $w$ such that
\begin{equation}
 F^2\le 2^{22}D\,(V/T) w.\label{eq:F4}
\end{equation}

\par\smallskip\noindent\textbullet\enspace For the single group of ranks below $M$, choose a uniform offset $j$ modulo $M$ independently of the word. Emit each occurrence of these ranks whose serial position in the filtered word matches $j$. Every run emits at most once. Write $\alpha_j$ and $C_j$ for the mean length and strict count conditional on this offset. The mixed output law has mean length $\alpha=M^{-1}\sum_j\alpha_j\le T/M$ because each eligible occurrence emits at one offset. Its strict count $C_0^*$ is at least the average of $C_j$ by concavity of the minimum. For each offset the input prefixes giving the same output prefix at emission have disjoint cylinders. Thus \eqref{eq:5} and the weak-to-strict implication give $F\le n^{-1}\sum_j C_j\le Bn C_0^*$. By \eqref{eq:F1} and \eqref{eq:F2} for the mixed law, we obtain \eqref{eq:F4} with $w=B^2 n^2 \alpha=B\sum_j\alpha_j$.
\par\smallskip\noindent\textbullet\enspace For each $K=2^j M\le T$, $j\ge0$, group ranks $K$ through $2K-1$. Emit rank $K$ of every qualifying run. The length is at most $T/K$ and we denote its mean by $\alpha$. Write $F_g$ for the part of $F$ assigned to the emitted prefix $g$ of its run. As in the flow proof in Section~\ref{sec:flow}, $F_g\le K r(g)/n$ since at most $K$ ranks can contribute on any one word, and $F_g\le Bn l(g)$ by the shared capacity per symbol on left extensions. Hence $F_g F_h\le BK\min\{r(g)l(h),l(g)r(h)\}$. Summing and applying \eqref{eq:F1}--\eqref{eq:F2} gives $F^2\le BKH$, proving \eqref{eq:F4} with $w=BK\alpha$.

The weights sum to at most $3BT$ over all groups. In a filtered run of length $d$, the short group emits at most $d$ occurrences across its offsets. For the other groups the sum of thresholds $K\le d$ is at most $2d$. All filters together partition the input occurrences. Taking expectations and multiplying by $B$ proves the claim. There are at most $2D(1+D)\le4D^2$ groups. Cauchy--Schwarz and \eqref{eq:F4} bound the square of the total flow by $4D^2\cdot 2^{22}D(V/T)\cdot3BT\le2^{26}D^4 V$, proving \eqref{eq:F3}.

\subsubsection{Returning to the simultaneous game}

Use the deterministic rule in Section~\ref{sec:flow} with $B=D$. The two parts of its maximum flow each satisfy \eqref{eq:F3}. Rounding the minimax distribution over tables costs a factor of three. Thus the charge \eqref{eq:10} on every word is at most $6\cdot 2^{13}D^2\sqrt V$.

Apply the adaptive construction in Section~\ref{sec:excursions} with these tables. In the $B=D$ accounting, each placement updating an account on its final excursion below the finest level and contributing positive drift costs at most twice the sign charge. For a final excursion at resolution $n\ge2$, its noise allowance is at most $128 n\log(2T)$ above the one-unit base cost, covered by the descent charge $Bn/2$ at resolution $n/2$ up to a factor $256\log(2T)/B=O(1)$. The suffix test is within the corresponding modulo-$4$ residue class. At most four accounts share each parent cell and direction. There are four words per resolution and at most $D$ resolutions. The coarsest accounts, unit base costs, midpoint drift and exceptional event add $O(\log(2T)+\sqrt T)$. The total expectation is consequently
\[
 O\big(\log(2T)+\sqrt T + D^3\sqrt V\big)
 = O\big(D^3\sqrt V\big).
\]
The last equality uses $V\ge 2^{-16}T$. The same finite minimax step as in the adaptive construction removes access to the adversary's conditional means.

\section{Beyond the common exponent}\label{sec:discussion}
Theorem~\ref{thm:equivalence} turns the calibration question into a question about the whole curve $b$. A single point gives a lower bound. An upper bound must control every aspect ratio. We explain how the two constructions meet these different requirements, and what else the curve tells us about the game.

\subsection{Keeping a child alive across a price change}
On a dyadic board, a request in the right half can erase all minuses in the left half but cannot erase its pluses. A recursive labeler therefore has reason to favor one sign while a half is active. That preference can change long before the pointer leaves the half. Restarting at each change pays separately for two segments, losing the saving from concavity.

The strategy in Appendix~\ref{sec:labeler} first handles a block spanning both halves. Once play stays in one half, it mixes schedules drawn from 21 thresholds. Each request carries a duration and a price for each sign. A surviving write keeps the price it had when written. In a retained child, early time is multiplied by $\delta$ and late time is unchanged. If the two segments last $h_1,h_2$, the child controls both its early survivors and its total survivors. The saving for the second price coefficient $b_2$ is
\[
 b_2\big[(\delta h_1)^\beta+h_2^\beta-(\delta h_1+h_2)^\beta\big].
\]
This is strictly positive when both effective durations are positive. A single child, charged at two times, is essential to this estimate. The weighted game permits this accounting while preserving the feasible product exponents of ordinary SPR (Lemma~\ref{lem:four}).

For comparison, a fresh child with concave budgets must accommodate every abstract update of Appendix~\ref{sec:profiles} under the universal viability test. A finite string of updates forces the ratio envelope of that test to reach at least $0.6395$. The retained child need only control the coupled prefixes above. Its product bound yields
\[
 b(a)\le\min\{1,47/1750+6a/7\}.
\]
The ratio for this line increases until the board cap at $a=1703/1500$ and decreases thereafter. Its maximum $3000/4703$ lies below the viability obstruction.

There are two ways back to forecasts. Theorem~\ref{thm:equivalence} uses the entire envelope and gives the smaller exponent. For the explicit forecaster, Chen~\cite[Corollary~4]{chen} applied to our bound $S(n,m)\le 2n^{47/1750}m^{6/7}-1$ gives the time exponent $2/(4-d)=500/779$ at $d=221/250$. Our polynomial-bit implementation replays the retained-child labeler on stacks of requests and uses private two-point bisection to control the noise of every active account (Appendix~\ref{sec:transfer}). Lemma~\ref{lem:optimum} identifies precisely the optimum of this family of cost estimates.

\subsection{A lower witness from a tree of intervals}
An interval in a recursive construction determines where a block can print its letters. If the sign at that block is plus, the construction benefits when every later interval lies to its right. A minus needs the opposite order. Overlapping intervals are useful because only the intervals on a successful suffix must be ordered. The earlier signed prefix must have the same conditional law under the two successes, so an observer cannot use it to tell them apart.

The lower construction passes a sign to a child and splits the child according to its posterior sign probabilities. A second probability law selects typical addresses for the analysis. Its stationarity makes the space, time and carry rates additive up to a bounded endpoint correction. At rates $N,R,L$ the resulting words give $b(R/N)\ge L/N$. The ratio $(N+L)/(2N+R)$ exceeds $0.5711468219$ for one certified table. Two others bracket the diagonal tightly enough that their chord gives $b(1)>0.7092740191$.

\begin{figure}[tbp]
\centering
\begin{tikzpicture}[font=\footnotesize,line join=round,line cap=round]
\begin{scope}[xshift=0cm]
\node[anchor=west,ink] at (-.16,4.15) {\textbf{(a)}\quad $b(a)$};
\fill[ocean!9] (0.00000,0.00000)--(0.03533,0.03627)--(0.17534,0.17233)--(0.67010,0.62871)--(0.87504,0.81006)--(1.17993,1.06918)--(1.43756,1.28379)--(1.76769,1.54665)--(1.84521,1.60808)--(1.95907,1.69594)--(2.23585,1.90472)--(2.79807,2.31013)--(3.19922,2.55295)--(3.20107,2.55399)--(3.99057,2.86810)--(6.40000,3.60000)--(6.40000,3.60000)--(3.63307,3.60000)--(1.26613,1.31760)--(1.22880,1.27980)--(0.57523,0.60581)--(0.28672,0.30442)--(0.11648,0.12487)--(0.03226,0.03485)--(0.00616,0.00671)--(0.00010,0.00011)--(0.00000,0.00000)--cycle;
\draw[ink!16] (0,0) node[left,ink] {$0$} -- ++(6.4,0);
\draw[ink!16] (0,0.9) node[left,ink] {$0.25$} -- ++(6.4,0);
\draw[ink!16] (0,1.8) node[left,ink] {$0.5$} -- ++(6.4,0);
\draw[ink!16] (0,2.7) node[left,ink] {$0.75$} -- ++(6.4,0);
\draw[ink!16] (0,3.6) node[left,ink] {$1$} -- ++(6.4,0);
\draw[ink!70] (0,3.74)--(0,0)--(6.4,0) node[right,ink] {$a$};
\foreach \x in {0,0.5,1,1.5,2} \draw[ink!70] (3.2*\x,0)--++(0,-.055) node[below,ink] {$\x$};
\draw[rust,line width=1pt] (0.00000,0.00000)--(0.00010,0.00011)--(0.00616,0.00671)--(0.03226,0.03485)--(0.11648,0.12487)--(0.28672,0.30442)--(0.57523,0.60581)--(1.22880,1.27980)--(1.26613,1.31760)--(3.63307,3.60000)--(6.40000,3.60000);
\draw[ink,densely dashed,line width=.52pt] (0.00000,0.00000)--(0.00010,0.00011)--(0.00616,0.00671)--(0.03226,0.03485)--(0.11648,0.12487)--(0.28672,0.30442)--(0.57523,0.60581)--(1.22880,1.27980)--(1.26720,1.31868)--(2.54464,2.57616)--(3.60640,3.60000)--(6.40000,3.60000);
\draw[ocean,line width=1pt] (0.00000,0.00000)--(0.03533,0.03627)--(0.17534,0.17233)--(0.67010,0.62871)--(0.87504,0.81006)--(1.17993,1.06918)--(1.43756,1.28379)--(1.76769,1.54665)--(1.84521,1.60808)--(1.95907,1.69594)--(2.23585,1.90472)--(2.79807,2.31013)--(3.19922,2.55295)--(3.20107,2.55399)--(3.99057,2.86810)--(6.40000,3.60000);
\fill[ocean] (0.03533,0.03627) circle (1.15pt);
\fill[ocean] (0.17534,0.17233) circle (1.15pt);
\fill[ocean] (0.67010,0.62871) circle (1.15pt);
\fill[ocean] (0.87504,0.81006) circle (1.15pt);
\fill[ocean] (1.17993,1.06918) circle (1.15pt);
\fill[ocean] (1.43756,1.28379) circle (1.15pt);
\fill[ocean] (1.76769,1.54665) circle (1.15pt);
\fill[ocean] (1.84521,1.60808) circle (1.15pt);
\fill[ocean] (1.95907,1.69594) circle (1.15pt);
\fill[ocean] (2.23585,1.90472) circle (1.15pt);
\fill[ocean] (2.79807,2.31013) circle (1.15pt);
\fill[ocean] (3.19922,2.55295) circle (1.15pt);
\fill[ocean] (3.20107,2.55399) circle (1.15pt);
\fill[ocean] (3.99057,2.86810) circle (1.15pt);
\draw[rust,fill=white,line width=.7pt] (1.26613,1.31760) circle (1.65pt);
\draw[rust,thin] (1.225,1.357)--(.86,2.02) node[above,fill=white,inner sep=1pt] {$1187/3000$};
\draw[rust,fill=white,line width=.7pt] (3.2,3.18240) circle (1.65pt);
\draw[rust,thin] (3.15,3.20)--(2.65,3.32) node[left,fill=white,inner sep=1pt] {$0.884$};
\end{scope}
\begin{scope}[xshift=7.6cm]
\node[anchor=west,ink] at (-.16,4.15) {\textbf{(b)}\quad $(1+b(a))/(2+a)$};
\fill[ocean!9] (0.00000,0.00000)--(0.03533,0.05437)--(0.12800,0.17752)--(0.17534,0.23910)--(0.25600,0.32925)--(0.38400,0.46792)--(0.51200,0.60146)--(0.64000,0.73014)--(0.67010,0.75972)--(0.76800,0.84329)--(0.87504,0.93208)--(0.89600,0.94702)--(1.02400,1.03639)--(1.15200,1.12272)--(1.17993,1.14117)--(1.28000,1.20150)--(1.40800,1.27640)--(1.43756,1.29335)--(1.53600,1.33916)--(1.66400,1.39706)--(1.76769,1.44264)--(1.79200,1.45291)--(1.84521,1.47519)--(1.92000,1.50203)--(1.95907,1.51586)--(2.04800,1.54298)--(2.17600,1.58103)--(2.23585,1.59843)--(2.30400,1.61240)--(2.43200,1.63807)--(2.56000,1.66300)--(2.68800,1.68723)--(2.79807,1.70752)--(2.81600,1.70598)--(2.94400,1.69512)--(3.07200,1.68455)--(3.19922,1.67433)--(3.20000,1.67419)--(3.20107,1.67400)--(3.32800,1.60633)--(3.45600,1.53986)--(3.58400,1.47509)--(3.71200,1.41196)--(3.84000,1.35040)--(3.96800,1.29037)--(3.99057,1.27994)--(4.09600,1.21164)--(4.22400,1.13054)--(4.35200,1.05137)--(4.48000,0.97406)--(4.60800,0.89855)--(4.73600,0.82478)--(4.86400,0.75268)--(4.99200,0.68221)--(5.12000,0.61330)--(5.24800,0.54590)--(5.37600,0.47997)--(5.50400,0.41546)--(5.63200,0.35232)--(5.76000,0.29051)--(5.88800,0.22999)--(6.01600,0.17071)--(6.14400,0.11265)--(6.27200,0.05575)--(6.40000,0.00000)--(6.40000,0.00000)--(6.27200,0.12121)--(6.14400,0.24490)--(6.01600,0.37113)--(5.88800,0.50000)--(5.76000,0.63158)--(5.63200,0.76596)--(5.50400,0.90323)--(5.37600,1.04348)--(5.24800,1.18681)--(5.12000,1.33333)--(4.99200,1.48315)--(4.86400,1.63636)--(4.73600,1.79310)--(4.60800,1.95349)--(4.48000,2.11765)--(4.35200,2.28571)--(4.22400,2.45783)--(4.09600,2.63415)--(3.96800,2.81481)--(3.84000,3.00000)--(3.71200,3.18987)--(3.63307,3.30938)--(3.58400,3.28352)--(3.45600,3.21484)--(3.32800,3.14436)--(3.20000,3.07200)--(3.07200,2.99768)--(2.94400,2.92133)--(2.81600,2.84286)--(2.68800,2.76217)--(2.56000,2.67918)--(2.43200,2.59379)--(2.30400,2.50588)--(2.17600,2.41535)--(2.04800,2.32208)--(1.92000,2.22593)--(1.79200,2.12679)--(1.66400,2.02449)--(1.53600,1.91889)--(1.40800,1.80984)--(1.28000,1.69714)--(1.26613,1.68471)--(1.22880,1.64597)--(1.15200,1.56102)--(1.02400,1.41552)--(0.89600,1.26491)--(0.76800,1.10893)--(0.64000,0.94727)--(0.57523,0.86321)--(0.51200,0.77702)--(0.38400,0.59761)--(0.28672,0.45666)--(0.25600,0.41031)--(0.12800,0.21247)--(0.11648,0.19428)--(0.03226,0.05541)--(0.00616,0.01082)--(0.00010,0.00018)--(0.00000,0.00000)--cycle;
\draw[ink!16] (0,0.000) node[left,ink] {$0.5$} -- ++(6.4,0);
\draw[ink!16] (0,1.200) node[left,ink] {$0.55$} -- ++(6.4,0);
\draw[ink!16] (0,2.400) node[left,ink] {$0.6$} -- ++(6.4,0);
\draw[ink!16] (0,3.600) node[left,ink] {$0.65$} -- ++(6.4,0);
\draw[ink!70] (0,3.74)--(0,0)--(6.4,0) node[right,ink] {$a$};
\foreach \x in {0,0.5,1,1.5,2} \draw[ink!70] (3.2*\x,0)--++(0,-.055) node[below,ink] {$\x$};
\draw[rust,line width=1pt] (0.00000,0.00000)--(0.00010,0.00018)--(0.00616,0.01082)--(0.03226,0.05541)--(0.11648,0.19428)--(0.12800,0.21247)--(0.25600,0.41031)--(0.28672,0.45666)--(0.38400,0.59761)--(0.51200,0.77702)--(0.57523,0.86321)--(0.64000,0.94727)--(0.76800,1.10893)--(0.89600,1.26491)--(1.02400,1.41552)--(1.15200,1.56102)--(1.22880,1.64597)--(1.26613,1.68471)--(1.28000,1.69714)--(1.40800,1.80984)--(1.53600,1.91889)--(1.66400,2.02449)--(1.79200,2.12679)--(1.92000,2.22593)--(2.04800,2.32208)--(2.17600,2.41535)--(2.30400,2.50588)--(2.43200,2.59379)--(2.56000,2.67918)--(2.68800,2.76217)--(2.81600,2.84286)--(2.94400,2.92133)--(3.07200,2.99768)--(3.20000,3.07200)--(3.32800,3.14436)--(3.45600,3.21484)--(3.58400,3.28352)--(3.63307,3.30938)--(3.71200,3.18987)--(3.84000,3.00000)--(3.96800,2.81481)--(4.09600,2.63415)--(4.22400,2.45783)--(4.35200,2.28571)--(4.48000,2.11765)--(4.60800,1.95349)--(4.73600,1.79310)--(4.86400,1.63636)--(4.99200,1.48315)--(5.12000,1.33333)--(5.24800,1.18681)--(5.37600,1.04348)--(5.50400,0.90323)--(5.63200,0.76596)--(5.76000,0.63158)--(5.88800,0.50000)--(6.01600,0.37113)--(6.14400,0.24490)--(6.27200,0.12121)--(6.40000,0.00000);
\draw[ink,densely dashed,line width=.52pt] (0.00000,0.00000)--(0.00010,0.00018)--(0.00616,0.01082)--(0.03226,0.05541)--(0.11648,0.19428)--(0.12800,0.21247)--(0.25600,0.41031)--(0.28672,0.45666)--(0.38400,0.59761)--(0.51200,0.77702)--(0.57523,0.86321)--(0.64000,0.94727)--(0.76800,1.10893)--(0.89600,1.26491)--(1.02400,1.41552)--(1.15200,1.56102)--(1.22880,1.64597)--(1.26720,1.68581)--(1.28000,1.69800)--(1.40800,1.81770)--(1.53600,1.93355)--(1.66400,2.04571)--(1.79200,2.15437)--(1.92000,2.25969)--(2.04800,2.36182)--(2.17600,2.46090)--(2.30400,2.55706)--(2.43200,2.65043)--(2.54464,2.73039)--(2.56000,2.74041)--(2.68800,2.82254)--(2.81600,2.90238)--(2.94400,2.98004)--(3.07200,3.05560)--(3.20000,3.12914)--(3.32800,3.20075)--(3.45600,3.27050)--(3.58400,3.33846)--(3.60640,3.35018)--(3.71200,3.18987)--(3.84000,3.00000)--(3.96800,2.81481)--(4.09600,2.63415)--(4.22400,2.45783)--(4.35200,2.28571)--(4.48000,2.11765)--(4.60800,1.95349)--(4.73600,1.79310)--(4.86400,1.63636)--(4.99200,1.48315)--(5.12000,1.33333)--(5.24800,1.18681)--(5.37600,1.04348)--(5.50400,0.90323)--(5.63200,0.76596)--(5.76000,0.63158)--(5.88800,0.50000)--(6.01600,0.37113)--(6.14400,0.24490)--(6.27200,0.12121)--(6.40000,0.00000);
\draw[ocean,line width=1pt] (0.00000,0.00000)--(0.03533,0.05437)--(0.12800,0.17752)--(0.17534,0.23910)--(0.25600,0.32925)--(0.38400,0.46792)--(0.51200,0.60146)--(0.64000,0.73014)--(0.67010,0.75972)--(0.76800,0.84329)--(0.87504,0.93208)--(0.89600,0.94702)--(1.02400,1.03639)--(1.15200,1.12272)--(1.17993,1.14117)--(1.28000,1.20150)--(1.40800,1.27640)--(1.43756,1.29335)--(1.53600,1.33916)--(1.66400,1.39706)--(1.76769,1.44264)--(1.79200,1.45291)--(1.84521,1.47519)--(1.92000,1.50203)--(1.95907,1.51586)--(2.04800,1.54298)--(2.17600,1.58103)--(2.23585,1.59843)--(2.30400,1.61240)--(2.43200,1.63807)--(2.56000,1.66300)--(2.68800,1.68723)--(2.79807,1.70752)--(2.81600,1.70598)--(2.94400,1.69512)--(3.07200,1.68455)--(3.19922,1.67433)--(3.20000,1.67419)--(3.20107,1.67400)--(3.32800,1.60633)--(3.45600,1.53986)--(3.58400,1.47509)--(3.71200,1.41196)--(3.84000,1.35040)--(3.96800,1.29037)--(3.99057,1.27994)--(4.09600,1.21164)--(4.22400,1.13054)--(4.35200,1.05137)--(4.48000,0.97406)--(4.60800,0.89855)--(4.73600,0.82478)--(4.86400,0.75268)--(4.99200,0.68221)--(5.12000,0.61330)--(5.24800,0.54590)--(5.37600,0.47997)--(5.50400,0.41546)--(5.63200,0.35232)--(5.76000,0.29051)--(5.88800,0.22999)--(6.01600,0.17071)--(6.14400,0.11265)--(6.27200,0.05575)--(6.40000,0.00000);
\fill[ocean] (0.03533,0.05437) circle (1.15pt);
\fill[ocean] (0.17534,0.23910) circle (1.15pt);
\fill[ocean] (0.67010,0.75972) circle (1.15pt);
\fill[ocean] (0.87504,0.93208) circle (1.15pt);
\fill[ocean] (1.17993,1.14117) circle (1.15pt);
\fill[ocean] (1.43756,1.29335) circle (1.15pt);
\fill[ocean] (1.76769,1.44264) circle (1.15pt);
\fill[ocean] (1.84521,1.47519) circle (1.15pt);
\fill[ocean] (1.95907,1.51586) circle (1.15pt);
\fill[ocean] (2.23585,1.59843) circle (1.15pt);
\fill[ocean] (2.79807,1.70752) circle (1.15pt);
\fill[ocean] (3.19922,1.67433) circle (1.15pt);
\fill[ocean] (3.20107,1.67400) circle (1.15pt);
\fill[ocean] (3.99057,1.27994) circle (1.15pt);
\draw[rust,dotted] (0,3.30938)--(6.4,3.30938);
\node[anchor=south east,rust,fill=white,inner sep=1pt] at (6.38,3.35) {$3000/4703$};
\draw[ocean] (2.79807,1.70752) -- (2.42,1.05) node[below] {$0.5711468219$};
\end{scope}
\foreach \x/\col/\name in {0/ocean/Lower chords,4.45/rust/Combined upper bound}
  \draw[\col,line width=1pt] (\x,-.89)--++(.58,0) node[right,ink] {\name};
\draw[ink,densely dashed] (10,-.89)--++(.58,0) node[right,ink] {Viability lines};
\end{tikzpicture}
\caption{The lower chords through the certified knots and the pointwise upper envelope $b_U$ (solid), with $b_{\rm via}$ dashed. In (a) the open circles mark the start of the retained-child segment and the diagonal. The pairwise crossing $247/625$ lies just before the active switch $1187/3000$. Panel (b) applies the ratio pointwise. The dotted line marks its upper maximum.}\label{fig:bounds}
\end{figure}
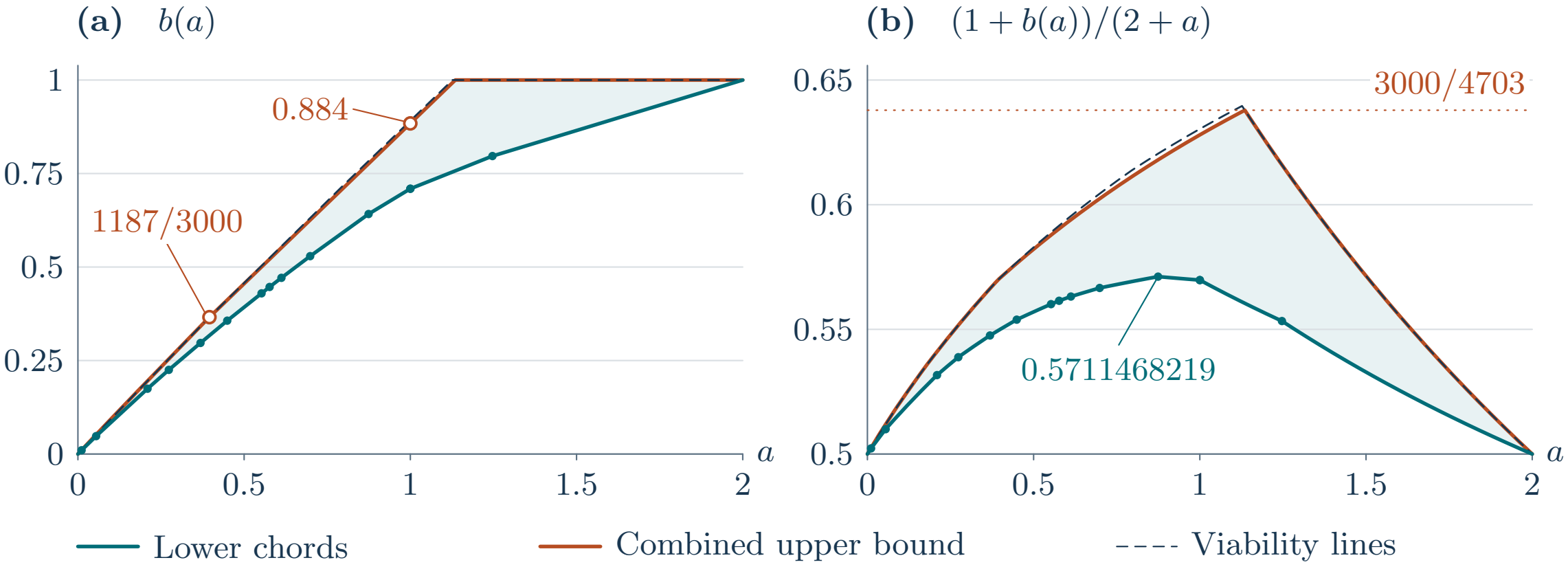

Figure~\ref{fig:bounds} shows why the largest known lower ratio need not occur at the diagonal. The left panel combines the lower chords with the pointwise minimum of the product bounds. The right panel applies the same transformation to both curves. The active upper segment changes slightly after the crossing of the two principal lines because a third line is better in a short intervening range.

\subsection{Why sparse budgets give a staircase}
Binary search can protect each new sign by placing all future requests on its safe side. It uses exponentially many cells in the number of requests. To go beyond logarithmically many requests, nest several searches. Each outer search must choose a side before the signs inside a later block are known. A fair coin retains a factor of one half per outer level, while the innermost search can still react to the last sign. This gives $2^{-k}$ between the $k$th and $(k+1)$st powers of $\log n$.

For the matching upper bound, sample future entries on nested time scales. A surviving sign must predict a common side for the sampled entries. Replacing their conditional joint law by the product of its marginals gives the independent prediction cost. Entropy bounds the total loss in this replacement. For a fixed small aspect $a$, a related weighted prediction argument instead groups the word by time and controls the comparator through a partition of the board. It gives the coefficient $\log 2$ in the deficit $a-b(a)$ and the two-sided second-order bounds in Theorem~\ref{thm:sparse}.

\subsection{Why the finite values can differ}
Against a fixed law on strings, replacing a previously unused report throughout a continuation tree produces a piecewise linear objective. A minimizer can be taken at a fraction with denominator at most the number of remaining dates. Together with exact elimination of permanently signed residuals, this makes a finite best-response computation possible. A distribution over forecasting trees attains the matching upper value on every string.

For adaptive play the opponent can instead react to the cell containing each past report. A relaxation into 20 cells already gives a lower bound strictly above the matching oblivious value at each of the six horizons. For example, at three dates it gives $V_a(3)\ge0.9699386$, whereas $V_o(3)=17/18$. No restriction on the forecaster's report grid enters this lower bound.

\subsection{Limitations and open questions}
Theorem~\ref{thm:equivalence} settles Chen's exponent question~\cite[Section 6]{chen}. The value of the common exponent within the certified interval is still unknown. Neither $E>0.575$ nor $b(1)>0.71$ follows from the current certificates. Better distributions of signs across overlapping intervals could improve both lower bounds. The $0.6395$ barrier applies to universal concave budgets with fresh children. Retaining a child across price changes gives the smaller ceiling $3000/4703$ for both games. It is open whether a polynomial-bit forecaster can attain $T^E$ up to logarithmic factors.

The constant $K_U$ is large. The first horizon at which the retained-child implementation leaves its fallback rule is exactly $281\cdot 2^{271}\approx1.07\cdot10^{84}$. Indeed, writing $N=2^b$ and $L=\lceil\log_2(2T)\rceil$ as in Appendix~\ref{sec:transfer}, eligibility requires
\[
 2^{10+3b}\le T/L\le 2^{b(4-d)},\qquad d=221/250.
\]
Hence $b\ge\lceil10/(1-d)\rceil=87$ and $T/L\ge2^{271}$. The first integer $L$ with $2^{L-1}\ge L2^{271}$ is 281. At $T=281\cdot2^{271}$ one has $N=2^{87}$ and $H=J=0$ with admissible width. This proves first eligibility, without assuming monotonicity across dyadic jumps. At all smaller horizons the all-ones string costs $T/2$.

Does $V_a(T)/V_o(T)$ remain bounded by an absolute constant? For the adaptivity question of Qiao and Valiant~\cite[Section 4]{qiao}, the strict advantage at $T=3,\ldots,8$ coexists with equal asymptotic powers. The same-horizon bound $2^{68}D^{9-2E}=O(D^8)$ leaves the constant-ratio question open. Our argument also leaves open their specific conjecture about randomizing both the pointer and the stopping rule in their construction. In the sparse sign game, the limiting curves at $m\sim c(\log n)^k$ and the existence and value of $\lim_{a\downarrow0}W(a)$ also remain open.

\subsection{Reproducibility}
The Lean 4 development, finite witnesses and certificate checkers are collected in the companion repository,
\begin{center}
\url{https://github.com/aSleepyTree/sequential-calibration-exponent}
\end{center}
\noindent The formal proof and the numerical checks are independent. The former proves the bounds stated in Section~\ref{sec:verification}. The latter test the block and switching inequalities of Appendix~\ref{sec:cert}, the stationary distributions and viability bounds of Appendix~\ref{app:curve}, and the exact rational games of Appendix~\ref{sec:finite}. None requires the optimization routines used to discover the witnesses.

\paragraph{Disclosure of AI assistance.}
Large language models assisted with exploratory calculations, verification scripts, drafting, and proofreading; all research decisions, mathematical proofs, citations, and claims are reviewed and taken full responsibility for by the author.

{\small
\bibliographystyle{plain}
\bibliography{refs}}
\clearpage
\appendix
\section{Foundational reductions and interval trees}\label{sec:foundations}
The first reduction turns strict suffix masses into a single law of outcome strings. The next three subsections give the distinct-list comparison, the interval-tree construction and its converse. We then prove the general forecasting transfer and a binary characterization of the slope tests.
\subsection{An oblivious law from repeated visits}\label{sec:batches}

The list may return to an earlier cell. To pay for a fresh batch there, we reserve part of the probability of preserving the current discrepancy. A successful strict suffix excludes every later return, which keeps the total reserve bounded.

\subsubsection{Statement and construction}

\begin{lemma}[Repeated-visit transfer]\label{lem:oblivious}
For all positive integers $n,m$ and $T\ge16n^2m$, there is one law on $T$ bits, fixed before play, such that for every forecaster with arbitrary reports in $[0,1]$,
\begin{equation}
 \mathbb E C_T\ge \frac{n U(n,m)}{2048\log_2(4m)}.\label{eq:14}
\end{equation}
\end{lemma}

Take a maximizing word law in the definition of $U$ in Section~\ref{sec:counts}. Write $C=U(n,m)$, $P_h$ for prefix mass, and $e_h=\min(r(h),l(h))/P_h$ on prefixes of positive mass. Thus the expected sum of $e_h$ at visited prefixes is $C$. Let $J=\lceil\log_2(2m/C)\rceil$. The contribution from $e_h\le2^{-J}$ is at most $m2^{-J}\le C/2$. Among the $J$ upper dyadic bands there is a band $(\epsilon,2\epsilon]$ contributing at least $C/(2J)$. Keep just these letters. The length $A$ of the new word satisfies
\[
 \epsilon\,\mathbb E A\ge C/(4J).
\]
At each positive-mass prefix of the new law each of the two strict suffix conditions has conditional probability at least $\epsilon$. Indeed, the input prefixes giving this retained position and prefix partition its event, because the retention decision uses only the prefix. On each part the original condition is sufficient and has probability at least $\epsilon$.

Let $\delta=1/(16n)$, $K=\delta^{-2}$, $b=16n^2$, and $c_i=1/4+(i-1/2)/(2n)$. For each retained occurrence of $i$ choose a fresh mean from $c_i-2\delta,c_i,c_i+2\delta$ with probabilities $1/4,1/2,1/4$. Use it on a batch of $b$ consecutive dates. All remaining dates use the last mean, or $1/2$ for an empty word. Given these latent choices the bits are independent Bernoulli draws of their respective means $q_t$. All means are in $[1/4,3/4]$, and means at strictly ordered cells have the same strict order. The entire construction is independent of the forecaster's random seed.

\subsubsection{Accounting for future returns}

For analysis let $\mathcal H_t$ reveal all cells and auxiliary draws through the current genuine batch, or the start of padding when reached. Do not reveal the word length in advance. Fix a report $p$. Define its core cell $i(p)$ by $|p-c_i|\le\delta$ if such a cell exists. The centers are spaced $8\delta$ apart so there is at most one. Let $B_t$ denote the start of a genuine batch of $i(p)$, always false for an undefined cell. Put $s_t=+1$ if $p\ge q_t$ and $s_t=-1$ otherwise. Let $A_{t,j}$ denote constancy of this sign from $t$ through $j$, and set
\[
 a_t=\Pr(A_{t,T}\mid\mathcal H_t),\qquad
 d_t=\epsilon\sum_{j>t}\Pr(A_{t,j}\cap B_j\mid\mathcal H_t),\qquad
 \alpha_t=a_t-d_t/2.
\]
We have $a_t\ge\epsilon$ since a strict left suffix preserves $+1$ and a strict right suffix preserves $-1$. Padding keeps the sign. Also $d_t\le a_t$. To see this, intersect each event in the sum with the strict suffix event from the visit at $j$ in the direction preserving $s_j$. This has conditional probability at least $\epsilon$ given $\mathcal H_j$ on the event. All intersections imply $A_{t,T}$, and they are disjoint because a successful visit excludes any further occurrence of its cell. Consequently $\epsilon/2\le\alpha_t\le1$. If the retained word is empty or padding has begun, there is no active genuine prefix and $a_t=1\ge\epsilon$, $d_t=0$, $\alpha_t=1$.

Writing $I={\bf1}_{s_{t+1}=s_t}$, the tower property gives
\begin{equation}
 \mathbb E[I\alpha_{t+1}\mid\mathcal H_t]
 =\alpha_t+\tfrac\epsilon2\Pr(I=1,B_{t+1}\mid\mathcal H_t).\label{eq:15}
\end{equation}
Indeed the recursion for $a_t$ is exact, while the sum defining $d_t$ drops its first term. Given $\mathcal H_t$ and a possible $B_{t+1}$, the two extreme auxiliary draws strictly bracket $p$. Each sign then has probability at least $1/4$.

\subsubsection{A convex potential for each exact report}

Use discrepancies $\bar r_t(p)=\sum_{u\le t:p_u=p}(p-y_u)$, the negatives of the residuals. For each report keep a counter $k$, initially zero and reset to zero immediately before a $B_t$. Increment it by one if and only if $p_t=p$, the core cell $i(p)$ exists, and the date belongs to a genuine batch of that cell with $q_t=c_{i(p)}$. Thus an increment always starts below $K$ since $b\le K$. Define
\[
 H(x)=\begin{cases}\delta x^2/2,& |x|\le1/\delta,\\
 |x|-1/(2\delta),& |x|>1/\delta,\end{cases}\qquad
 F(x,\alpha,k)=\alpha x_+-\tfrac\epsilon6 |x|
 +\tfrac\epsilon{24}\big(H(x)+k\delta^2 |x|\big).
\]
Immediately before and after the bit, evaluate with $x=s_t \bar r(p)$, $\alpha=\alpha_t$ and current $k$. The sum starts at zero and is bounded above by the exact score since $0\le H(x)\le |x|$, $k\delta^2\le1$ and $\alpha\le1$. Only finitely many used reports can contribute. The first two terms have slopes $\epsilon/6$ and $\alpha-\epsilon/6$ in increasing order. The last term is convex and $\epsilon/12$-Lipschitz. Thus $F$ is convex with slopes at least $\epsilon/12$.

Condition on the latent path, forecaster seed and earlier bits. For the current report the increment $Z=s_t(p-y_t)$ has $|Z|\le1$, mean $|p-q_t|$ and second moment at least $v=3/16$. At fixed counter the supporting-line inequality gives nonnegative expected gain at least $\epsilon|p-q_t|/12$. Increasing $k$ can only help. On a genuine center date the gain is at least $\epsilon\delta v/48$ in every case.

\par\smallskip\noindent\textbullet\enspace If $|p-q_t|>\delta$, the slope bound suffices.
\par\smallskip\noindent\textbullet\enspace Otherwise the report lies in the current core. For $|x|\le1/\delta-1$, the exact quadratic remainder in $H$ is $\delta Z^2/2$. Use supporting lines for the other convex terms, grouping the first two together. The supporting slope of $F-\epsilon H/24$ is at least $\epsilon/6-\epsilon/24$, and $\epsilon H'(x)/24\ge-\epsilon/24$. The combined linear coefficient is at least $\epsilon/12>0$, multiplying $\mathbb E Z=|p-q_t|\ge0$.
\par\smallskip\noindent\textbullet\enspace For $|x|>1/\delta-1$, the increase in $k$ adds at least $\epsilon\delta^2(1/\delta-2)/24\ge\epsilon\delta/48$.

Between dates condition instead on $\mathcal H_t$, the forecaster seed and the bits through $t$. The conditional law of future latent choices given $\mathcal H_t$ is unchanged by this further information. In particular \eqref{eq:15} applies for every previously used report, now fixed. This also follows directly by the finite latent probability tree for each fixed seed.

Before any counter reset, only the positive-part term can change. For $x\ge0$ its expected gain is $\epsilon |x|\Pr(I=1,B_{t+1}\mid\mathcal H_t)/2$ by \eqref{eq:15}. For $x<0$ it is at least $\epsilon |x|\Pr(I=0,B_{t+1}\mid\mathcal H_t)/2$ by the lower bound on $\alpha$. In either case this covers $\epsilon |x|\Pr(B_{t+1}\mid\mathcal H_t)/8$, whereas a reset costs at most $\epsilon |x|/24$ on its event. Thus the expected between-date change is nonnegative, also at the transition to padding.

Summing the gains and using the expected $b\mathbb E A/2$ center dates gives
\[
 \mathbb E C_T\ge\frac{\epsilon\delta v}{48}\frac{b\mathbb E A}{2}
 \ge \frac{\delta b v}{384}\frac C J=\frac{nC}{2048J}.
\]
Since $C\ge1$, $J\le\log_2(4m)$. This proves \eqref{eq:14}. By \eqref{eq:1} this is at least $n(S(n,m)+1)/(4096\log_2(4m))$.

\subsection{Removing repetitions from a word law}\label{sec:original}
\begin{lemma}[Random shifts]\label{lem:distinct}
For $1\le m\le n$ and $d\ge1$, there is a board of size $A_d\le n^d(1+2d^2m)$ with
\begin{equation}
 O(A_d,m^d)\ge U(n,m)^d/2.\label{eq:T5}
\end{equation}
\end{lemma}

Use $d$ levels of independent list substitution as in the substitution rule with the same maximizing law. At depth zero print one cell on a one-cell board. For this fixed $d$ set $A_0=1$ and
\[
 H_j=2d\,m^{j+1},\qquad A_{j+1}=n(A_j+H_j-1)\qquad(0\le j<d).
\]
An invocation with $j+1$ levels remaining assigns consecutive disjoint intervals of $A_j+H_j-1$ cells to its $n$ possible indices. On \textbf{each occurrence} of an index put the independent child list in its interval at a fresh uniform integer offset from $0$ to $H_j-1$. All shifts are independent of all lists and each other. Earlier and later visits to the same index may overlap. The recurrence gives
\[
 A_d/n^d=1+\sum_{j=0}^{d-1}(H_j-1)n^{-j}\le1+2d^2m
\]
because $m\le n$.

Delete every occurrence of a physical cell after its first. To check the count, specify the $d$ nonempty list prefixes along the path to one unfiltered leaf occurrence. The events with all $d$ suffixes strictly right, or all strictly left, have the respective products of joint masses. Conditional on either event, the unfiltered printed prefix through that occurrence has the same law. The earlier sibling lists are unrestricted and independent, the on-path prefixes are specified, and the shifts are unaffected. Either strict condition implies the appropriate strict condition for the physical suffix by the first differing visit and the disjoint intervals of \textbf{different} indices.

Condition on all the list choices and the shifts on the path. For an earlier sibling with $j$ levels remaining, each particular output of its internal list hits the specified final cell with probability at most $1/H_j$, by its independent offset, even after fixing all shifts strictly inside that sibling. There are at most $m$ earlier siblings and $m^j$ outputs per sibling at that level. Thus the probability of a collision at the level is at most $1/(2d)$. Every earlier output belongs to one of these sibling subtrees. With probability at least half the target survives. This event and its new prefix are functions of the unfiltered prefix. Sum the common restricted masses as in the substitution rule, using uniqueness of the preimage occurrence of each retained output index. The sum of products of the smaller joint masses is $U(n,m)^d$. This proves \eqref{eq:T5}.

For fixed $n\ge2$ and $m=\lfloor n^a\rfloor\le n$, use the largest $d$ with $n^d(1+2d^2m)\le N$. Then $m^d\le\lfloor N^a\rfloor$ and $d\log n/\log N\to1$. Equations \eqref{eq:1}, the shape limit and \eqref{eq:T5} yield
\begin{equation}
 \lim_{N\to\infty}\log_N O(N,\lfloor N^a\rfloor)=b(a)
 \qquad(0\le a\le1).\label{eq:T6}
\end{equation}
For $a>1$ distinct lists have at most $N$ entries, so their rate is $b(1)$. The oblivious transfer still uses the full value $S$ in that regime.

\subsection{Interval trees with two input modes}\label{sec:trees}

Here we construct distributions on lists with the strict-side count of Section~\ref{sec:counts}. Repetitions in the auxiliary list are allowed. This is why an interval can be used again after its directional guarantee has been given up. The proof requires no response from the forecaster.

\subsubsection{Finite data}

Take a finite set $I$ of letters with an involution $i\mapsto\bar i$. Letter $i$ has a half-open relative interval $[t_i,t_i+s_i)\subseteq[0,1)$ of length $0<s_i\le1$. Its reflection has left endpoint $1-t_i-s_i$ and the same length. \textbf{Different letters may have intersecting intervals.} In each input mode $+$ or $-$ there is a probability law on rows, each an ordered list of distinct letters with a sign on every entry. A row in minus mode is distributed as the reflection of a plus row with every sign exchanged. Within a row the signs are the inputs to the child invocations, with order unchanged.

A row in plus mode carries $i$ if it visits $i$ with sign $+$ and the intervals of all later entries lie wholly to its right (left endpoints at least $t_i+s_i$). In minus mode require sign $-$ and all later intervals to its left (right endpoints at most $t_i$). One may count only specified subsets of these events, reflected between modes. Write $r_i,l_i$ for the respective probabilities conditional on the input mode. Require $r_i,l_i>0$ and the following prefix condition.

Conditional on the designated carry of $i$, the ordered list of \textbf{earlier} entries with their signs has the same distribution under either input.

This condition does not constrain later entries. Put $w_i=\sqrt{r_i l_i}$ and let $u_i$ be the average of the two visit probabilities. Reflection makes $s,u,w$ symmetric, and $w_i\le u_i$ by arithmetic-geometric means.

Take a positive rational frequency vector $p$ with $\sum_i p_i=1$, $p_i=p_{\bar i}$. Define
\begin{equation}
 \begin{aligned}
 \theta_i&=p_i/u_i,& H&=-\sum_i p_i\log p_i,\\
 N&=-\sum_i p_i\log s_i,& R&=-\sum_i p_i\log\theta_i,\qquad L=H+\sum_i p_i\log w_i .
 \end{aligned}\label{eq:T7}
\end{equation}
Logs are natural. Assume $N,L>0$. Then $0<L\le R$. Individual time factors may exceed one.

\begin{lemma}[Interval trees]\label{lem:tree}
For all sufficiently large multiples $d$ of a fixed denominator, there is a random list with board size and request budget
\[
 n_d=\lceil4e^{dN}\rceil,\qquad
 m_d=\lceil2(1+d|I|\max_i\theta_i)e^{dR}\rceil
\]
respectively, giving
\begin{equation}
 U(n_d,m_d)\ \ge\ \frac{e^{dL}}{4d(d+1)^{|I|}}.\label{eq:T8}
\end{equation}
Consequently every $f<(N+L)/(2N+R)$ is a lower power in the simultaneous calibration game against one oblivious law at each horizon.
\end{lemma}

\subsubsection{Retained addresses and the public list}

Consider length-$d$ words having exactly $dp_i$ copies of each letter. Retain such a word only when every prefix has product of its time factors at most one. There are at least
\[
 e^{dH}/[d(d+1)^{|I|}]
\]
retained words. Indeed in $d$ independent draws with probabilities $p_i$ the count vector $dp$ is a mode. A move from an overfull coordinate $i$ to an underfull $j$ multiplies the count-vector probability by $k_i p_j/((k_j+1)p_i)\ge1$ for current counts $k$. There are at most $(d+1)^{|I|}$ possible vectors and each word of the type has probability $e^{-dH}$. In each cyclic orbit choose a rotation just after a maximum of the partial sums of the log factors, including the initial zero. Before wrapping, every new partial sum is nonpositive. After wrapping it is the negative total $-dR$ plus a nonpositive difference. The orbit has size at most $d$. When all $\theta_i\le1$ the rotation loss is unnecessary.

Start at $[0,1)$ in a fair root mode. At each visited node of depth less than $d$, sample the row for its input mode and recursively execute the indicated children in order, using independent fresh randomness conditional on the inputs. Child $i$ occupies the relative interval obtained by the increasing affine map of $[0,1)$ onto the parent. Its address appends $i$. Every address is visited at most once, since letters are distinct within a row. At depth $d$ an invocation prints nothing unless its word was retained. For a retained word print $1+\lfloor n_d z\rfloor$, with $z$ the midpoint of its interval. Finally keep the first $m_d$ outputs or all if fewer.

All retained intervals have length $e^{-dN}$. For every point in an interval wholly to one side of a given retained interval, its distance to the midpoint of the latter is at least $e^{-dN}/2$. Thus the printed grid preserves every needed strict comparison. Two unrelated word addresses can print the same index. Their distinction matters only for the analysis.

\subsubsection{Common prefixes}

Fix a retained word $v$. In root mode $+$ require each path entry to be carried in plus mode. In root mode $-$ require the analogous minus event. Conditional on its respective root mode, either event has probability
\[
 P=\prod_i r_i^{dp_i}=\prod_i l_i^{dp_i}=\prod_i w_i^{dp_i}=e^{d(L-H)}.
\]
Independence along the path gives the products and reflection with symmetric frequencies gives equality. At the first differing child of any later printed address, the two intervals are separated in the required direction. The midpoint observation proves that all later printed indices are strictly on that side.

Under these two conditionings the entire printed prefix up to and including the output at $v$ has the same law. At successive ancestors, conditioning imposes only the local carry tests. The next path input is fixed in each case. By the prefix condition the preceding siblings with their inputs have identical joint laws in the two constructions, first at one ancestor and then independently at the others. Conditional on them the preceding subtrees use their original laws. Their ordered concatenation followed by the fixed final cell gives the assertion. Filtering by the predetermined word rule does not use a future realization of the row process.

\subsubsection{Expected cost before truncation}

Write $\Theta(z)$ for the time product up to any address $z$, with $\Theta(\varnothing)=1$. The expected sum of child factors in either input mode is one. Indeed these expectations agree by reflection, and their average is $\sum_i u_i\theta_i=1$. By induction the expected sum of time products of \textbf{all visited} depth-$d$ descendants of an invoked node $z$, given its input, is $\Theta(z)$. Each output has product $e^{-dR}$, so the expected number of outputs from that subtree is at most $e^{dR}\Theta(z)$.

On either carry event for $v$, each preceding sibling has product at most $\max_i\theta_i$, by the prefix restriction on its parent. Given the path rows its subtree is still fresh. There are at most $d|I|$ such siblings. Thus the expected untruncated position of $v$ given either event is at most
\[
 1+d|I|\max_i\theta_i\, e^{dR}\ \le\ m_d/2 .
\]
The common prefix law therefore retains at least half its probability after imposing the budget, by Markov's inequality. Truncation only shortens the suffix.

For a specified nonempty printed prefix $h$, let $\nu_v(h)$ be the common conditional probability that the untruncated prefix \textbf{ending at the output of $v$} is exactly $h$ and that $|h|\le m_d$. Both $r(h)$ and $l(h)$ dominate
\[
 \sum_{v\ \mathrm{retained}}\tfrac12 P\,\nu_v(h).
\]
The half accounts for the root coin. For a fixed $h$ the summands on each side come from disjoint events. In any realization there is exactly one emitting address at position $|h|$ if that position exists. Thus equal grid values or indistinguishable prefixes cause no double counting. Taking minima and summing over $h$ yields \eqref{eq:T8}.

\subsubsection{All integer horizons}

For large $T$ take the largest allowed multiple $d$ with $16n_d^2m_d\le T$. It tends to infinity. With $q_{\rm den}$ a common denominator, the next multiple fails, so
\[
 T < 16 n_{d+q_{\rm den}}^2m_{d+q_{\rm den}}
 \le C_0(d+q_{\rm den}+1)e^{(d+q_{\rm den})(2N+R)}
\]
for a table-dependent constant. The count eventually exceeds one. The repeated-visit bound \eqref{eq:14} yields at least $c_0 e^{d(N+L)}/(d+1)^{|I|+2}$ in expectation, using $\log(4m_d)=O(d+1)$. Strict slack in $N+L>f(2N+R)$ absorbs all polynomial factors. At the finitely many smaller horizons use independent fair bits. Conditional on the history and final forecast, the two possible final residuals of its bin differ by one, hence their average magnitude is at least $1/2$. Reducing the constant proves the statement for all $T\ge1$.

For the diagonal conclusion, use the enlarged board of size $\max(n_d,m_d)$ with its diagonal budget. The shape limit and \eqref{eq:T8} give $b(1)\ge L/\max(N,R)$, in particular $b(1)\ge L/N$ when $R\le N$. Equation \eqref{eq:T6} in Appendix~\ref{sec:original} then gives the corresponding distinct-list powers with arbitrarily small slack.

\subsection{A variational converse for interval trees}\label{sec:converse}

This section identifies the supremum over \emph{all finite tables} of the kind defined in Appendix~\ref{sec:trees}. There is no prescribed bound on the number of intervals or rows. The answer is a variational identity with a sign-game exponent. We do not evaluate that exponent exactly.

\subsubsection{One fixed table}

Fix $1/2<f<2/3$ and write $\lambda=2f-1$. Assume some $s_i<1$. With the carry and prefix hypotheses of the tree theorem define
\[
 Z_f=\sum_i\left(\frac{w_i s_i^\lambda}{u_i^f}\right)^{1/(1-f)}.
\]
Then a symmetric positive rational frequency vector and positive symmetric time factors of expected sum at most one give
\begin{equation}
 N+L>f(2N+R_\theta),\qquad R_\theta=-\sum_i p_i\log\theta_i,\qquad R_\theta>0
\label{eq:T9}
\end{equation}
\textbf{if and only if} $Z_f>1$. Here frequencies, interval lengths and time factors are separate choices. In particular no constraint $\sum_i s_i=1$ is imposed.

Indeed by concavity,
\[
 \sum_i p_i\log(u_i\theta_i/p_i)\le\log\sum_i u_i\theta_i\le0.
\]
The smallest time rate is $R$ of \eqref{eq:T7}, attained at $\theta_i=p_i/u_i$. For $z_i=(w_i s_i^\lambda/u_i^f)^{1/(1-f)}$ the maximum gap in \eqref{eq:T9} for fixed frequencies is
\[
 L-\lambda N-fR=(1-f)\sum_i p_i\log(z_i/p_i)
 \le(1-f)\log Z_f .
\]
Equality holds at $p_i=z_i/Z_f$, a symmetric vector. With strict slack one may approximate by positive symmetric rational frequencies. Positivity of the gap implies $L>fR+\lambda N$ and $L\le R$, forcing $R,L>0$. The tree theorem applies. For disjoint intervals optimized subject to a common sum-one space budget, maximizing the displayed $Z_f$ over widths recovers the different exponent $1/(2-3f)$ for disjoint tables. Indeed the width power $\lambda/(1-f)$ is in $(0,1)$ and the maximizing widths are proportional to $(w_i/u_i^f)^{1/(2-3f)}$, by differentiation under the linear constraint. Overlap changes the space budget itself.

\subsubsection{Optimality relative to SPR}

Let $F_{\rm tree}$ be the supremum of $(N+L)/(2N+R)$ over the finite tables and rational types of the tree theorem. With $U,S,b,E$ as in Section~\ref{sec:counts},
\begin{equation}
 \boxed{\displaystyle
 F_{\rm tree}=E
 =\sup_{\substack{n\ge2\\m\ge1}}
   \frac{\log n+\log U(n,m)}{2\log n+\log m}.}\label{eq:T10}
\end{equation}
The integers in the last supremum have no order restriction. Equivalently $E$ is the smallest $f$ for which $U(n,m)\le n^{2f-1}m^f$ at every such pair. In particular the best unrestricted finite-table threshold equals the limiting threshold of the adaptive SPR lower reduction.

First, for each $n,m$ take $a=\log_n m$. The shape limit and its supremum formula give $b(a)\ge\log_n U(n,m)$. Conversely for fixed $a$ take $m=\lfloor n^a\rfloor$ and let $n$ tend to infinity, proving the second equality. Equation \eqref{eq:T8} with $\log n_d=dN+O(1)$, $\log m_d=dR+O(\log d)$ gives $F_{\rm tree}\le E$.

Here is a converse construction. Fix $n\ge2,m\ge1$ and a maximizing list law of count $C=U(n,m)$. The following is used for $C>2$. For every positive-mass prefix $h$ set $v_h=\min(r(h),l(h))$. Omit prefixes with $v_h=0$ from the alphabet. Make two letters $(h,0),(h,1)$ for each remaining prefix, with the first assigned the interval of width $1/n$ at its last cell and the second the reflected interval. Swapping the copies defines reflection. To sample a row, independently of its input mode, draw an original list and a fair copy bit. In that copy visit its nonomitted prefixes in increasing length, assigning each a fresh independent fair child mode. No letter repeats, even when cell indices repeat. The last prefix of any positive-probability nonempty list has positive mass on both strict sides, so the last selected letter still specifies the entire list and its copy. This makes the original suffix tests observable from the row when defining designated events. The law respects reflection.

For a designated plus carry in copy zero require a plus child and the original strict right event at $h$, and analogously for minus and left. Exchange sides in copy one. The intervals satisfy the required order, and omitted letters cause no obstruction. Conditional on either carry at a given letter the previous prefix letters are determined, with independent fair signs. For either copy
\[
 s_i=1/n,\qquad u_i=P(h)/2,\qquad
 w_i=\sqrt{r(h)l(h)}/4\ge v_h/4.
\]
Choose $p_i=v_h/(2C)$. Then
\[
 N=\log n,\qquad L=\sum_i p_i\log(w_i/p_i)\ge\log(C/2),
 \qquad R=\sum_i p_i\log(u_i/p_i)\le\log\sum_i u_i\le\log m .
\]
The last step uses the expected number of nonomitted prefixes. Positive real frequencies can be approximated by rational ones with arbitrarily small changes in these rates. For any $a$ with $b(a)>0$, take $m=\lfloor n^a\rfloor$ and let $n\to\infty$. Then $C$ tends to infinity by the shape limit and the lost $\log 2$ is negligible. Taking the supremum gives the first equality since the three-cell example already beats $1/2$ and zero-rate shapes contribute at most $1/2$.

The same reasoning gives, at \textbf{every} $a>0$,
\[
 b(a)=\sup_{\text{tables and types of \eqref{eq:T7}}}\frac{L}{\max\{N,R/a\}} .
\]
For one direction enlarge the board in \eqref{eq:T8} to $\max(n_d,\lceil m_d^{1/a}\rceil)$ and apply the shape limit. For the other take $m=\lfloor n^a\rfloor$ in the converse. The numerator is at least $\log(C/2)$ before rational approximation, and the denominator is $\log n$. Positive growth at every $a>0$ follows from the three-cell example, concavity and monotonicity. Equation \eqref{eq:T6} then gives the distinct-list interpretation for $a\le1$. None of these supremum identities requires a maximizing finite table.

\subsection{An implementable forecasting rule}\label{sec:transfer}

The reduction uses observed residuals as in Chen~\cite{chen} and Zheng~\cite{zheng}. The time exponent $2/(4-d)$ matches Chen~\cite[Corollary~4]{chen}. Our bound $S(n,m)\le 2n^{47/1750}m^{6/7}-1$ gives $d=221/250$ and hence $500/779$. The two geometric rates make the threshold costs and the noise costs summable in opposite directions.

\subsubsection{Transfer theorem}

\begin{lemma}[Two rates]\label{lem:forecast}
Assume a deterministic SPR labeler on every board of $n\ge1$ cells, from empty, with at most $C n^\alpha m^\beta$ signs after any $m\ge1$ legal requests. Suppose $0<\alpha<\beta<1$, $d=\alpha+\beta<1$. It is enough here to take rational fixed exponents with
\[
             1<(\beta-\alpha)/(1-\beta)<12 .
\]
For each integer $T\ge1$ a randomized forecaster using a finite grid chosen in advance achieves
\[
 C_T=O\left(T^{2/(4-d)}\log^{(2-d)/(4-d)}(2T)\right)
\]
in expectation and also with probability at least $1-T^{-3}$ against every nonanticipating adaptive opponent. Polynomial bit complexity in $T$ follows if the labeler is polynomial in its board and request sizes. We never ask the opponent to reveal an outcome probability.
\end{lemma}

An anytime labeler up to a constant factor also follows from the value bound. Play successive budget-$1,2,4,\ldots$ strategies, starting each on a new virtual empty board, ignoring old signs in the strategy. Erase all eligible old signs physically. New requests at physically empty cells are legal on the current virtual board, whose signs are included physically. Old signs can only disappear. The labeler optimal for each budget controls every prefix by the pointer's right to stop. The sum of the geometric budget powers through the current block is $O(m^\beta)$ after $m\ge1$ requests.
\subsubsection{Scales and accounts}

Write $L=\lceil\log_2(2T)\rceil$. Let $N$ be the smallest power of two at least $(T/L)^{1/(4-d)}$ and $\Theta=T/N^2$. Thus
\[
  2^{d-4} N^{1-d}<\Theta/(NL)\le N^{1-d}.
\]
Let $H,J$ be the largest nonnegative integers with, respectively,
\[
 2^{-11H}\Theta/N\ge1024L,\qquad 2^{-J}\Theta/N\ge1024L.
\]
Use stages $j=-H,\ldots,J$ in order, with width $w_j=2^{-j}/N$ and saturation threshold
\[
 \theta_j=\Theta 2^{12j}\quad(j\le0),\qquad
 \theta_j=\Theta 2^j\quad(j\ge0).
\]

If either index does not exist or $w_{-H}>1/4$, always report $1/2$. These exceptions are finite since $N\to\infty$ and $2^H\le N^{(1-d)/11}$. Otherwise $1/w_j$ is integral. We use coarse exponent 12 in place of 11, retaining fine exponent 1. The number 11 in the condition for $H$ is $12-1$, from the product of width and threshold. Consequently
\[
 w_j\theta_j\ge1024L,\quad w_{-H}\theta_{-H}<2^{11}1024L,
 \qquad \Theta w_J<2048L .
\]

At width $w$, partition $[0,1]$ into slots $[iw,(i+1)w)$, including 1 in the last. Parent slots have width $2w$. Four boards per stage order the slots of each residue class of $i$ modulo 4. A slot holds at most one sign. It has two permanent real counters $z_+,z_-$, at reports
\[
 p_+=\max(0,(i-1/2)w),\qquad p_-=\min(1,(i+3/2)w).
\]
The sign held selects the active counter. A slot with active value at least $\theta_j$ is saturated. Also give each finest slot a permanent midpoint account at $(i+1/2)w_J$. All accounts start at zero and all boards empty. The finite forecast grid is the union of these reports.

\subsubsection{A response map}

For an input $q\in[0,1]$ use the first applicable rule, with a fixed total order for ties.

\par\smallskip\noindent\textbf{1.} \textbf{Correct.} If any active counter of sign $\sigma=\pm1$ exceeds 1 and satisfies $\sigma(q-p_\sigma)\le-w/2$, select that account.
\par\smallskip\noindent\textbf{2.} \textbf{Place.} Visit the earliest stage where the slot containing $q$ is unsaturated. If empty, assign a sign by the board procedure below. Select its active account.
\par\smallskip\noindent\textbf{3.} \textbf{Finish.} If all those slots are saturated, select the midpoint account of the finest slot containing $q$.

Report the selected $p$. On observing $y$ add $\sigma(y-p)$ to the account, taking $\sigma=1$ at a midpoint. Counters are never reset. Each exact report's true residual is the sum of the signed account values $\sigma z$ at that report. Consequently $C_T$ is at most the sum of absolute account values. This triangle inequality only acts within one value of $p$.

If the input lies in a different slot of the same board to the left of slot $i$, then $q\le(i-3)w$. The plus reports of $i$ and its parent are at least $(i-1/2)w$ and $(i-2)w$. Thus either active plus counter would qualify for correction if above 1. To the right, $q\ge(i+4)w$ and the minus reports are at most $(i+3/2)w$ and $(i+3)w$. These give the reflected tests. Only the slot test is needed when no parent exists. In particular every eligible erasure when placing a sign leaves its counter at most 1. Every inactive counter is therefore at most 1 by induction.

\subsubsection{Each board uses a stack}

Maintain the physical signs in the slots and a stack of requests, initially empty. Replaying the deterministic labeler on that stack from empty defines a simulated board. To assign an empty physical slot $c$ in step 2, erase all physically eligible signs. Pop while the sign written by the last request of the stack is eligible for erasure by $c$, replaying the shortened stack. If the simulation contains a sign at $c$, copy it to the physical board. Otherwise push $c$, simulate its answer, and copy that sign.

Physical signs remain a signed subset of simulated signs. Indeed, after the physical erasure each old survivor has a writing request still on the stack, which cannot be popped since its sign is ineligible. Removing later requests cannot change an earlier answer or delete that survivor. A push is legal and can erase no surviving physical sign. Copying also preserves inclusion. Replaying only affects the simulation, with no changes to account values.

In any current stack a plus entry is immediately followed, if at all, by an entry strictly to its right. The corresponding direction after a minus is left. This held when that successor was pushed since the top entry was then ineligible and the new cell empty. Hence consecutive occurrences of any cell have intervening entries on \textbf{both} sides. The first successor lies on its safe side, and one on the other side was required to free the cell in the simulation. Original push dates increase along the stack.

\subsubsection{Generating the input privately}

For every chronological interval of dates, every account, and each $\eta\in\{-1,1\}$, initialize a weight of one. On a date in that interval when that account is used, multiply its weight by
\[
                    1+\eta(w/8)\sigma(y-q).
\]
Else leave it unchanged, even after the interval ends. There are $O(2^JN)=O(T)$ accounts and at most $T^2$ intervals. Thus the sum $M$ of these positive weights starts at $O(T^3)$.

With state fixed just before the date, preview the response to a trial $q$ on a copy of the state, through the selection of the account. The change in $M$ would be $a(q)(y-q)$, where $a(q)$ is the sum of $\eta(w/8)\sigma$ times each affected weight. Always $|a(q)|\le M/8$.

If $a(0)\le0$ take 0, and otherwise if $a(1)\ge0$ take 1. This gives nonpositive change for either bit. In the remaining case bisect with positive coefficient on the left and negative on the right. Use any midpoint with coefficient zero immediately. Otherwise replace the endpoint whose sign matches. No continuity is needed. After $2L$ bisections the endpoints $l,r$ have gap $\Delta=2^{-2L}$. Write $\pi=-a(r)/(a(l)-a(r))$. Use fresh private bits to take $l$ with probability $\Delta\lfloor\pi/\Delta\rfloor$ and $r$ otherwise. In all cases commit only the chosen preview and update it with the observed bit.

Exact mixing at $\pi$ would give expected change $\pi a(l)(r-l)\le M\Delta/8$ for either bit. Rounding changes this expectation by at most $M\Delta/4$. Conditional on the entire past and the current bit, the fresh draw retains its specified law, so
\[
                \mathbb E M_T\le(1+2\Delta)^T M_0=O(T^3).
\]
This argument permits knowledge of the forecaster's policy, history and current distribution. The opponent cannot see or correlate with its fresh private coins.

By Markov's inequality, $M_T\le T^8$ except with probability $O(T^{-5})\le T^{-3}$ eventually. On this event apply $\log(1+v)\ge v-v^2$ for $|v|\le1/2$ to either final product of an account and interval. For the $u$ updates of that account in the interval we get
\begin{equation}
 \left|\sum\sigma(y-q)\right|\le wu/8+B_w,
 \qquad B_w=64 L/w .\label{eq:M1}
\end{equation}
Indeed the log bound gives $(w/8)|\sum\sigma(y-q)|-(w/8)^2u\le8\log T$. Simultaneous validity for all deterministic intervals covers all realized excursions and stack segments. There is no conditional mean assumption on $q$.

\subsubsection{Charging placements}

Work on \eqref{eq:M1}. The drift $\sigma(q-p)$ at an unclipped placement lies in $[w/2,3w/2]$. At a clipped placement it lies in $[0,w]$ and the actual counter increment is nonnegative. Clipped accounts cannot be corrected. Correction drift is at most $-w/2$. All actual increments have magnitude at most 1.

\par\smallskip\noindent\textbullet\enspace An excursion below zero must start with placement, since corrections require value above 1. While negative only placements can update this account. Applying \eqref{eq:M1} from the last nonnegative value, every counter is at least $-B_w$.
\par\smallskip\noindent\textbullet\enspace At a crossing of $\theta$ from below, the value is at most $\theta+1$. Until the next drop below $\theta$ only corrections can update it. Equation \eqref{eq:M1} therefore gives an upper bound $\theta+1+B_w$.
\par\smallskip\noindent\textbullet\enspace An increase from at most 1 to at least $\theta$ costs at least $\theta/(3w)$ updates in that interval. Indeed the increase is at most $(3/2+1/8)wu+B_w$, with $B_w\le\theta/16$ and $\theta\ge10$. In particular at most $3Tw/\theta$ different slots ever saturate at this stage.

At a stage with parent width $w'$ and threshold $\theta'$, consider a current stack. Immediately before the original push of each entry its parent slot was saturated. For each push consider whichever parent counter was active just before that push. It need not be the same one on different visits. For the first occurrence of the child in this stack charge its growth from zero to saturation. For a repeat, if that counter is plus use an intervening left push, and if minus use an intervening right push. Just before that push the chosen parent counter was at most 1 by the geometric tests and failure of correction, or by inactivity. Charge its updates since that point. Charges are disjoint between successive occurrences. Distinct slots on the board have different parents, and only one account is updated on any date. Thus the length of \textbf{any} such stack is at most $3Tw'/\theta'$.

\subsubsection{Terminal sum}

For the two signed accounts per slot, pay $1+B_w$ for each ever used and an additional $\theta$ for each occupied slot. The first stage's additional cost is
$\theta_{-H}/w_{-H}=O(L/w_{-H}^2)=O(N^2L)$.
At each later stage the four stacks have length $O(Tw_j/\theta_j)$ by the constant ratios between successive widths and thresholds. Physical inclusion and the labeler's bound, with zero signs on empty stacks, bound the additional cost by
\[
 O\big(\theta_j w_j^{-\alpha}(Tw_j/\theta_j)^\beta\big)
 =O\big(\Theta N^d 2^{j(\alpha-\beta+\delta(1-\beta))}\big),
 \qquad \delta=12\text{ for }j\le0,\quad\delta=1\text{ for }j>0.
\]
Here $T/(N\Theta)=N$. The exponent multiplying $j$ is positive on the coarse side and negative on the fine side. The total is $O(\Theta N^d)$.

For $j\le0$ the remaining signed account cost is $O(\sum L/w_j^2)=O(N^2 L)$. For $j>0$ a first use requires a saturated parent. There are at most $4\cdot3Tw_{j-1}/\theta_{j-1}$ used counters because each parent has two children with two counters each. Their total cost over these stages is $O(\sum_{j=1}^J TL/\theta_{j-1})=O(TL/\Theta)$. At most $3Tw_J/\theta_J$ midpoints are used. Their absolute drift sum is at most $Tw_J/2$ and \eqref{eq:M1} charges at most $Tw_J/8+192TL/\theta_J$ in absolute noise. Since $\theta_J\ge\Theta$ and $w_J<2048L/\Theta$, this is also $O(TL/\Theta)$.

Finally $T/\Theta=N^2$, $\Theta N^d=T N^{d-2}\le N^2L$ and
\[
          N^2L=O(T^{2/(4-d)} L^{(2-d)/(4-d)}).
\]
Use $C_T\le T$ on the exceptional event. For all finitely many remaining horizons, including both fallback horizons and those preceding the Markov cutoff, enlarge $K_U$ so that the threshold is at least $T$. This bounds the expectation and makes exceedance impossible, giving failure probability at most $T^{-3}$ throughout.

\subsubsection{Bit implementation}

All scale choices reduce to integer comparisons by clearing fixed rational exponents. The reports, inputs and weight factors are dyadics with $O(L)$ bits, and thresholds are rational with $O(L)$ bits. Each counter has $O(L)$ bits by a common dyadic denominator and at most $T$ bounded updates. Each weight has $O(TL)$ bits, as do sums of polynomially many weights on a common power-of-two denominator. The mixing probability is rounded by integer division and sampled with $2L$ fresh bits. A preview can replay every needed board from scratch. There are at most $T$ pops, each replay has length at most $T$, and this holds even on exceptional paths. There are $O(L)$ previews per date. Thus a polynomial bit bound for the labeler suffices for the entire forecaster.

\paragraph{Substitution and the general transfer.}
For the retained child, $d=47/1750+6/7=221/250$ and $(\beta-\alpha)/(1-\beta)=1453/250$. Thus $2/(4-d)=500/779$ and $(2-d)/(4-d)=279/779$. The first power matches Chen~\cite[Corollary~4]{chen} applied to $S(n,m)\le 2n^{47/1750}m^{6/7}-1$. The grid size is $O(1/w_J)=O(\Theta/L)=O(T)$ by the defining inequality for $J$. Lemma~\ref{lem:retained} therefore supplies the first assertion of Theorem~\ref{thm:explicit}. The separate-child parameters give $d=91/100$, ratio $168/25$ and powers $200/309,109/309$.

For existence the extra restriction on the ratio in Lemma~\ref{lem:forecast} can be removed. For any $0<\alpha<\beta<1$ with $d<1$ choose
\[
 \lambda>\max\{2-d,(\beta-\alpha)/(1-\beta)\},\qquad
 0<\gamma<(\beta-\alpha)/(1-\beta).
\]
Replace the coarse and fine threshold exponents by $\lambda,\gamma$ and use $\lambda-1$ in place of 11 in the definition of $H$, leaving $J$ unchanged. Then $2^H\le N^{(1-d)/(\lambda-1)}=o(N)$, and $w_{-H}\theta_{-H}<1024\cdot2^{\lambda-1}L$. On the fine side $w_j\theta_j\ge w_J\Theta\ge1024L$. Every stack and concentration estimate above uses only these lower bounds on the products and fixed adjacent threshold ratios. The sign exponent $\alpha-\beta+\delta(1-\beta)$ is positive for $\delta=\lambda$ and negative for $\delta=\gamma$. The fine noise sum is bounded by $(TL/\Theta)\sum_{j\ge0}2^{-j\gamma}$. Both geometric sums converge. The midpoint and initial costs are unchanged up to constants, proving the stated rate under the general product hypothesis even with real parameters.

\subsection{Binary trees suffice for slope tests}\label{sec:binary}

Here we show that, for a range of slopes including the one needed to determine $E$, the branch structure used in the lower search suffices in principle. The statement is a characterization by \textbf{all finite depths}. The numerical searches cover only a finite selection of trees.

\subsubsection{Criterion}

Fix $\alpha\ge0$ and $1/2\le\beta<1$. Let $P=1/(1-\beta)$ and $k=P/2$. Use a finite full binary tree with at least one internal node. Each internal node queries a positive-width half-open interval inside $[0,1)$, and its edges are labeled $+$ and $-$. Give the leaves a probability law. Write $U_v$ for the probability of reaching internal node $v$, and $s_v$ for its interval width. Define two unconditional masses as follows.

\par\smallskip\noindent\textbullet\enspace $C_v^+$ counts trajectories through $v$ that take edge $+$ there, end with edge $+$, and have every later query entirely to its right.
\par\smallskip\noindent\textbullet\enspace $C_v^-$ counts the reflected condition, with left in place of right.

Require both masses positive at every internal node. No condition on the overall probability of ending in plus is imposed. Set
\begin{equation}
 Z=\sum_v s_v^{\alpha P}\,
            (4 C_v^+ C_v^-)^{k} U_v^{1-P}.\label{eq:H2}
\end{equation}

\begin{lemma}[Slope test]\label{lem:slope}
The inequality $b(a)\le\alpha+\beta a$ for all $a\ge0$ holds if and only if $Z\le1$ for every such tree. In particular, for $1/2\le f<1$ use $\alpha=2f-1,\ \beta=f$ to test $E\le f$.
\end{lemma}

By the variational identity for $b(a)$ in Appendix~\ref{sec:converse}, the proposed upper inequality fails exactly when a table and type with $N,L>0$ satisfy $L>\alpha N+\beta R$. Indeed the forward implication uses the shape $R/N$. In the other direction a strict violation at $a>0$ yields
\[
 L>(\alpha+\beta a)\max\{N,R/a\}\ge\alpha N+\beta R .
\]
The case $a=0$ cannot violate the bound. The entropy calculation for a fixed table applies unchanged with these coefficients. For each table with visit masses $u_i$ and geometric means $w_i$ of the two conditional carry probabilities, the gap optimized over types is
\[
 (1-\beta)\log\sum_i s_i^{\alpha P}w_i^P u_i^{1-P}.
\]
In fact the gap for a probability vector $p$ equals $(1-\beta)\sum_i p_i\log(z_i/p_i)$ with $z_i$ the summands, maximized at $p_i=z_i/\sum_jz_j$ by concavity of the logarithm. This vector respects reflection and can be approximated by positive symmetric rational types. Since $w_i\le u_i$, a positive gap implies $R,L>0$. If needed shrink every interval around its midpoint by a common factor just below one, preserving designated orderings and strict slack while making $N>0$.

To turn a tree into a table, use a fair coin to take the tree or its reflected copy with separate letters. Take the terminal edge sign as the input mode. Its distribution is fair, so conditioning on it gives the two required row laws. The earlier signed prefix at any node is fixed. Each copy has visit masses $U_v/2$ and geometric means $\sqrt{C_v^+ C_v^-}$. Thus the sum over both copies is exactly \eqref{eq:H2}.

\subsubsection{From a general table to one binary tree}

Use the unconditional law of the given table under a fair input $X$. In intermediate constructions a terminal mode $X$ may be assigned arbitrarily. It need not equal the final sign. We allow choices of the initial query, sign, next query, stopping and terminal mode to be random. Use a separate query node for each history through the choice of its current letter. At such a node $v$ use the masses in \eqref{eq:H2} with the requirement on the final edge replaced by $X=+$ or $X=-$, respectively. Nodes with zero visit mass contribute zero.

First separate the occurrences of each original letter $i$ according to the entire preceding signed prefix $h$. Each row has distinct letters. Denote its two conditional carry probabilities by $r_i,l_i$, and the common law of $h$ given either designated carry by $\nu_h$. The unconditional designated carry masses at occurrence $h$ are $r_i\nu_h/2,l_i\nu_h/2$. If $U_h$ are the visit masses for this letter, then $\sum_h U_h=u_i$. The total score of these separated nodes using the designated events satisfies
\[
 s_i^{\alpha P}w_i^P\sum_{h:U_h>0} U_h(\nu_h/U_h)^P
 \ \ge\ s_i^{\alpha P}w_i^P u_i^{1-P}
\]
by Jensen's inequality. Use all valid carries for $X$ in the intermediate tree, which can only increase the score. The result is a finite stochastic tree with score at least the original sum. Each query first chooses its sign, then either chooses the next query or stops with a value of $X$. These kernels exist by factoring the finite joint law in chronological order, treating $X$ as the last variable. All subtrees are separate copies even if some displayed intervals agree.

Two operations suffice.

\par\smallskip\noindent\textbf{1.} Delete a query node of zero score. At its incoming choice point, replace the option to execute it by the mixture of its outgoing continuations under the original conditional law, including any terminal outcomes. The removed sign is no longer needed. Give separate names to any distinct successor options. All retained descendant masses are unchanged, and the set of suffix orderings required at each ancestor has only decreased. Thus the score cannot go down.
\par\smallskip\noindent\textbf{2.} Eliminate a random choice \textbf{after} an edge sign, keeping all other conditional laws fixed. This choice is among separate successor subtrees and terminal outcomes with specified $X$. As a function of its probability vector the sum of scores strictly below the choice is linear, since each node's expression is homogeneous of degree one in its masses. At its parent query and all earlier queries on its path, visit mass is unchanged. Only one of the two carry masses can depend on this vector since the edge sign there is fixed along the path to the choice. This one mass is affine. The score is convex in the choice probabilities because $k\ge1$. Hence one deterministic option obtains at least the current score by Jensen. An initial choice before the first query is linear and can also be eliminated.

These operations leave random probabilities on the two signs at a query. Whenever a node has zero score, remove it, and whenever all nodes have positive score but a random initial or post-sign choice remains, eliminate one such choice. Drop zero-probability options throughout. The number of query nodes decreases under deletion. Between deletions, the number of nondeterministic choice points other than sign choices strictly decreases. Consequently the procedure terminates. If the starting score exceeded one, the final tree must contain a query. Positive score at each query requires both signs to have positive probability. Every terminal edge now has its own sign as terminal mode, since a mismatch would zero that sign's carry mass at its parent. This proves the converse and Lemma~\ref{lem:slope}.

The convexity argument above does not cover $\beta<1/2$. The posterior table \textbf{lower} certificates do not use that argument and their validity is independent of the slope.

\subsubsection{Active interval constraints}

An equivalent way to search the binary trees is to maintain lists of active bounds in each trajectory. A plus adds its interval's right endpoint as a lower bound on later left endpoints, and a minus adds its left endpoint as an upper bound on later right endpoints. If a later query violates a bound, that ancestor can never again count on this trajectory. Active lower bounds increase in their order of creation and active upper bounds decrease. This follows by considering the instant a new bound is added, since older active constraints must hold at the new interval.

In a positive-score tree, the child query following a plus must be wholly right of its parent interval, or else all plus carries of that parent would fail. The analogous statement holds on the minus side. Thus this child preserves the new bound and every older active bound of the same kind. Any newly violated opposite bounds form a suffix of that list, possibly empty. This gives the two active lists and suffix deletions used in the C++ search. The optimizer may voluntarily discard some additional opposite constraints. The rigorous checker always evaluates the actual intervals against every later query in each row.

\subsubsection{A recursion for the full test}

There is an exact bottom-up recursion for \eqref{eq:H2} that does not retain earlier walls. It keeps two finite measures as well as the score of a subtree. Measure $H^+$ places the mass of each trajectory ending in plus at its minimum queried left endpoint. Measure $H^-$ places the mass of each trajectory ending in minus at its maximum queried right endpoint. A child that stops on an incoming plus has score zero and $(H^+,H^-)=(\delta_1,0)$, and one stopping on an incoming minus has $(0,\delta_0)$.

For a new query $[l,r)$, let $q$ be the probability of taking plus. Index the two child triples by subscripts $+$ and $-$. Write
\[
 A=H_+^+([r,1]),\qquad B=H_-^-([0,l]).
\]
Keep $0<q<1$, $l<r$ and $AB>0$. The new score is
\[
 Z=qZ_++(1-q)Z_-+(r-l)^{\alpha P}\big(4q(1-q)AB\big)^k.
\]
For each sign take the mixture $q H_+^\sigma+(1-q)H_-^\sigma$. Push the plus mixture through $x\mapsto\min(x,l)$ and the minus mixture through $x\mapsto\max(x,r)$. These are the new measures. Indeed the minimum or maximum is obtained by adding the current interval to the child's tested trajectory, and $qA,(1-q)B$ are exactly the root carry masses. Child contributions scale linearly in their visit probabilities.

Thus for finite grids of both positions and probabilities, iterating over all available pairs of child triples and queries, also allowing the corresponding stop options, gives a finite list of inequalities up to each finite depth. For rational slopes and rational grids the comparisons are algebraic. A strict violation anywhere persists on some rational grid. Approximate the sorted distinct endpoints by rationals in the same order, mapping every tie to a common value, and approximate all branch probabilities by rationals in $(0,1)$. The tests of interval order are unchanged and the score varies continuously. No finite universal grid or depth bound follows from this argument.

\clearpage
\section{Retained-child SPR, explicit forecasting and weighted equivalence}\label{app:weighted}
The retained-child strategy supplies two bounds. Tensorization removes its leading constant for the game value. Applying Appendix~\ref{sec:transfer} to the strategy itself gives the explicit forecaster with exponent $500/779$. We then characterize feasible products, optimize the multiscale estimates and verify the two strategies' continuous inequalities.
\subsection{Retaining a child across a change of prices}\label{sec:labeler}

\subsubsection{Statement and approach}

\begin{lemma}[Two deterministic labelers]\label{lem:retained}
In sign preservation with reuse (SPR), a deterministic labeler keeps at most
\[
                    2^{2+\alpha} K n^\alpha m^\beta
\]
signs after every $m\ge0$ legal requests on each board of $n\ge1$ cells. It does not need $m$ in advance. Either row below works with $K=10^{12}$.
\end{lemma}

\begin{center}\small\setlength{\tabcolsep}{4pt}\begin{tabular}{lrrrrr}\toprule
Construction & $q$ & $\beta=1-1/q$ & $\alpha$ & $\kappa$ & $k$ \\
\midrule
One child retained across a price change & 7 & $6/7$ & $47/1750$ & 1.01878 & .004 \\
Fresh child after each change & 8 & $7/8$ & $7/200$ & 1.02455 & .005 \\
\bottomrule\end{tabular}\end{center}

All decimals in the proof are exact. The only computer-assisted hypotheses are the finite data properties stated below and proved in Appendix~\ref{sec:cert} using the two rational certificates. In particular $1<\kappa<2^\alpha$. Both labelers have polynomial bit complexity in $n+m$.

Here is the difficulty with a dyadic strategy. After play switches halves, some earlier signs may remain indefinitely. A fresh recursive strategy can favor a sign that is currently scarce. But the useful bias soon changes if the pointer stays in one half. Restarting the child at each change loses the concavity saving that a single bound over the entire time interval would give.

We combine several possible change times, running all corresponding strategies online. One phase of each cycle uses both halves for a prescribed block. The next phase lasts as long as the pointer stays in a single half. At the start of this run the strategy commits to a mixture of schedules valid for \textbf{every} run length. In the first row of the table each schedule keeps the same child throughout the run. An auxiliary statement with weighted requests lets the child use different prices before and after the change. A positive amount of the earlier time then enters the later estimate. Equation \eqref{eq:R7} gives the exact saving.

\subsubsection{Strong induction statement}

Each of $n$ ordered cells is initially empty. In SPR the pointer may stop or choose an empty cell. The labeler may erase minuses strictly to its left and pluses strictly to its right, then writes one sign there. Freed cells may be requested again. We use full erasure.

For the recursion only, permit any list of requested indices, including repetitions. For each request the strategy observes a positive duration $t$ and two positive prices $w_+,w_-$ such that
\[
                          w_+ w_-\le t^{2\beta}.
\]
It returns two nonnegative fractions summing to one. Erase as in full erasure and also clear the requested cell before writing its new fractions. For sign $\sigma$, charge each surviving fraction of that sign at \textbf{its price when written}. The charge is fraction times price. A direct answer puts the entire unit on the cheaper sign, breaking ties toward plus. This costs at most $t^\beta$ for either sign.

On every power-of-two board we prove a bound for each of the two total charges, at every prefix of total duration $s$,
\begin{equation}
                            K n^\alpha s^\beta .\label{eq:R1}
\end{equation}
It holds for arbitrary online sequences of these inputs, with rational inputs sufficient for the algorithm. At a singleton use the direct answer every time. Only the last answer survives, proving \eqref{eq:R1}.

For physical play pad to the next power of two, set all durations and prices to one, and run the auxiliary strategy on the actual requests. Write the sign receiving at least half the answer, breaking ties toward plus. A physical survivor cannot have a later request at its cell while it remains occupied. Nor has there been a later erasure of that sign. Hence its writing request still contributes at least $1/2$ to the corresponding auxiliary charge. Summing \eqref{eq:R1} and allowing for rounding and padding proves Lemma~\ref{lem:retained}. The physical responses can be seen by the pointer. The argument is pathwise and uses no independence of the sequence.

\paragraph{Conventions for recursion}

Fix a nonsingleton copy and assume \eqref{eq:R1} at half its size. Measure charges in units
\[
                         U=K(n/2)^\alpha .
\]
It suffices to bound each total in these units by $\kappa s^\beta$. A direct answer on a request of duration $t$ contributes at most $t^\beta/K$ in these units.

Children start from empty on one half. Only requests routed to a child count toward its time. Every child's output consists of fractions, which can be averaged with fixed weights over a stretch of requests. Each component receives the entire request with the duration and prices specified for that component. The parent stores the averaged fractions at the parent's prices. Contributions from a child that survive at the parent are a subset of the contributions still present in the child. This follows because every subsequent request routed there also caused its erasures at the parent. Additional requests at the parent can only remove more. A retired child's earlier contributions can only decrease. No retirement, clock change or initiation of a new strategy erases old mass.

A sign persistent under requests to the opposite half is plus in the left half, minus in the right. A request in one half clears every nonpersistent sign in the other. We call the two signs $+1,-1$ for indexing.

\subsubsection{Starting a block and controlling its prefixes}

Handle the first request of this copy directly. Repeatedly execute a block followed by a run as below, stopping whenever the requests cease. The block starts with elapsed time $M>0$ and upper bounds on the two old totals, normalized by $U M^\beta$. Write them in decreasing order $X\ge Y$, and let $\rho$ denote the sign for $X$, taking plus at a tie. The bounds must belong to
\begin{equation}
 \mathcal P=\{(X,Y)\ge0:\ X+\lambda Y\le f_\lambda,\quad
                 Y+\lambda X\le f_\lambda\text{ for all listed }\lambda\}.\label{eq:R2}
\end{equation}
Use the slopes and supports in the corresponding rational certificate. The slopes go from 0 to 1 and $1\le\min f_\lambda$, $f_0\le \kappa-10^{-7}$. The sorted upper boundary is
\[
       X=g(Y)=\min_\lambda(f_\lambda-\lambda Y),
       \qquad 0\le Y\le f_1/2 .
\]
Indeed the first inequality in \eqref{eq:R2} dominates its reflection for $X\ge Y$, and the checker verifies $\min f_\lambda/(1+\lambda)=f_1/2$. For the very first block take the diagonal endpoint, which dominates the first direct answer in both coordinates since $1/K<1/2$. Subsequent block starts are justified at the close of the induction.

Increase $X$ to $g(Y)$ and express this point as a convex combination of the adjacent listed boundary vertices, by linear interpolation in $Y$. At a vertex use that vertex alone. These weights remain fixed during the block. Denote the half with persistent sign $\rho$ by the first half and the other by the second.

Each vertex $(x,y)$ in the combination has two positive numbers $A,B$. Run its two fresh children, one per half. On a request in the first half multiply the prices of $\rho,-\rho$ by $A,1/A$, respectively. In the second half use $B,1/B$. Durations are unchanged, so the input condition holds. Return the vertex-weighted average of the answers.

The block aims to use duration $kM$. Route each request that fits, ending the block immediately at exact equality. If a request would strictly cross the target, answer that entire request directly in the parent instead and end the block. Include its entire duration in the new elapsed time. For accounting only, count just the portion up to $kM$ in its half when computing the final split. This never requires splitting a request between strategies.

Before any crossing, let $r_1 M,r_2 M$ be the durations routed in the respective halves, $r=r_1+r_2\le k$. In units $U M^\beta$, vertex-wise upper bounds for the two totals are
\begin{equation}
                  x+r_1^\beta/A+r_2^\beta/B,
          \qquad y+A r_1^\beta+B r_2^\beta.\label{eq:R3}
\end{equation}
Here and below a vertex-wise bound means its weighted average is an upper bound. Individual vertices need not dominate the actual old charges. Equation \eqref{eq:R3} follows from \eqref{eq:R1} by undoing the price multipliers.

For either pair
\[
             (b,j)=(x,A^{-q}+B^{-q}),\qquad (y,A^q+B^q)
\]
the maximum in \eqref{eq:R3} over splits of $r$ equals $b+j^{1/q}r^\beta$ by H\"older, with equality at the split proportional to the $q$th powers of the coefficients. The certificate checks
\begin{equation}
                 b^q+j\le \kappa^q\quad\text{or}\quad j\ge \kappa^q k/(1+k).\label{eq:R4}
\end{equation}
The first case gives the desired $\kappa(1+r)^\beta$ by H\"older. In the second, $\kappa(1+r)^\beta-j^{1/q}r^\beta$ is nonincreasing for $0\le r\le k$ since $r/(1+r)\le j/\kappa^q$. Thus it suffices to check the endpoint $r=k$, which we do next.

\subsubsection{Information at the end of the block}

Let $N$ be the new actual time, $N\ge(1+k)M$. Write $v$ for the fraction of the nominal $kM$ in the first half, including the truncated portion in case of crossing. Put
\[
   W=(1-10^{-8})(1+k)^\beta,\qquad H=(kv)^\beta,\quad L=(k(1-v))^\beta,
   \qquad p_0=x+H/A,\quad c_0=y+LB .
\]
The denominator $W$ is conservative. The two actual routed times are at most $kvM,k(1-v)M$. Thus the two persistent charges are bounded using $p_0,c_0$, and the totals using $p_0+L/B,c_0+AH$, in old normalized units excluding any direct crossing answer.

If play continues, the next request selects a half and starts a run there. Call its persistent sign $\sigma$. It clears all nonpersistent signs of the other half. To bound the old charges at this point, track three numbers in units $U N^\beta$. They bound the persistent charge in the selected half, the persistent charge in the other half, and the \textbf{total} charge of $-\sigma$. The vertex triples are
\begin{equation}
 (a,c,u)=
 \begin{cases}
 (p_0,c_0,c_0+AH)/W&\sigma=\rho,\\
 (c_0,p_0,p_0+L/B)/W&\sigma=-\rho .
 \end{cases}\label{eq:R5}
\end{equation}
Add at most $1/K$ per coordinate for the direct answer if the block crossed. The old $\sigma$ total just after these erasures is bounded by the persistent charge in the selected half.

For both alternatives the file partitions $v\in[0,1]$ into closed intervals. On the containing interval use linear interpolation in $v$ between its two endpoint policies, choosing the earlier interval at a tie. Combine these weights with the vertex weights. For the analysis, replace $H,L$ on each interval by upper tangents at its midpoint. The resulting triples are affine, so they equal the same interpolation of the corresponding endpoint triples. The actual triples are bounded coordinatewise by these. This specifies the run policy as soon as the half is known, before its first answer.

At every such tangent endpoint, \eqref{eq:R9} below at $z=1$ implies $u\le \kappa-10^{-7}$ in both alternatives. By interpolation this applies to \eqref{eq:R5} for all $v$. The two $u$ entries are exactly the two total envelopes from \eqref{eq:R3} at $r=k$ divided by $W$, in reverse order. This proves the missing endpoint step for \eqref{eq:R4} and bounds each normalized total after a crossing by $\kappa-10^{-7}+1/K<\kappa$. Thus \eqref{eq:R1} holds even if play ends inside or exactly after a block.

\subsubsection{A run in one half}

The run includes its first request and continues until the other half is requested. For every endpoint policy from the preceding block, with its fixed upper triple $(a,c,u)$, there is an additional mixture. Its entries, called atoms, have parameters
\[
          (\tau,\delta,m,p,n_-,r,s_-),\qquad \epsilon=\delta^\beta .
\]
Here $\tau>0$ is a relative time threshold and $m>0$ is the atom's mixture weight. These symbols are local to this section. The weights sum to 1 within each policy. Write
\[
      (b_1,b_2)=(p,r)\ \text{for sign }\sigma,\qquad
      (b_1,b_2)=(n_-,s_-)\ \text{for sign }-\sigma .
\]
The data obey
\begin{equation}
   p n_-\ge m^2,\qquad r s_-\ge m^2,\qquad
   b_1\ge\epsilon b_2,\qquad m/32\le b_i\le32m.\label{eq:R6}
\end{equation}
The first construction has $0<\delta\le1$, the second uses a separate rule with $\delta=0$.

Each atom sees the same run of parent requests. The early segment lasts up to time $\tau N$ measured from the beginning of the run. A request ending exactly at the threshold belongs to the early segment and one starting there belongs to the late segment. If a request strictly straddles the threshold, answer it directly for this atom at parent prices and omit it from the child input. Count its entire duration in the parent run. After total run duration $h$, the routed durations $h_1,h_2$ in the two segments obey
\[
                 h_1\le\min(h,\tau N),\qquad h_2\le(h-\tau N)_+ .
\]

\textbf{Retained child.} Use a single fresh child throughout both segments, keeping its state, time and earlier charges. On early requests multiply duration by $\delta$ and each sign's price by $\epsilon m/b_1$ for its pair. On late requests keep the duration and multiply the price by $m/b_2$. By \eqref{eq:R6} these price products are at most $\delta^{2\beta}$ and 1 times the original price products, respectively. Hence \eqref{eq:R1} applies to the child.

Fix one sign. Let $I$ be the child's current charge from earlier-segment writes and $J$ from later ones, in units $U$. Then
\[
                  I\le(\delta h_1)^\beta,\qquad I+J\le(\delta h_1+h_2)^\beta .
\]
The first bound holds at the end of the routed early prefix by \eqref{eq:R1} and these writes can only disappear thereafter. The second is \eqref{eq:R1} at the current prefix. Child charges refer throughout to the original prices \textbf{in that child}. Undoing the two price multipliers and already including the mixture weight $m$ bounds this atom's contribution at parent prices by
\begin{equation}
  \frac{b_1}{\epsilon} I+b_2 J
   =\left(\frac{b_1}{\epsilon}-b_2\right)I+b_2(I+J)
   \le (b_1-\epsilon b_2)h_1^\beta+b_2(\delta h_1+h_2)^\beta.\label{eq:R7}
\end{equation}
The nonnegative difference in \eqref{eq:R6} is crucial. The parent may have erased still more signs. This bound excludes the direct crossing answer, which costs at most $m h^\beta/K$ in units $U$.

\textbf{Separate children.} When $\delta=0$, use two fresh children, one per segment. Both keep durations unchanged. Multiply the sign's price by $m/b_i$ on segment $i$. The product conditions again suffice. Applying \eqref{eq:R1} separately gives $b_1 h_1^\beta+b_2 h_2^\beta$, exactly the right side of \eqref{eq:R7} at $\delta=0$. No zero-duration requests are used.

For fixed coefficients the saving from retaining a child in \eqref{eq:R7} is
$b_2[(\delta h_1)^\beta+h_2^\beta-(\delta h_1+h_2)^\beta]$, strictly positive when $\delta h_1,h_2>0$. In fact \eqref{eq:R7} is the exact maximum given just the two displayed inequalities on nonnegative $I,J$ since both may be saturated in that two-variable optimization. This sharpness concerns the accounting step alone.

\subsubsection{Closing the induction}

For $z=N/(N+h)$ put $e=\min(1-z,\tau z)$ and $l=(1-(1+\tau)z)_+$ separately for each atom. The right side of \eqref{eq:R7} is coordinatewise nondecreasing. Substituting the bounds on $h_1,h_2$ and dividing by $(N+h)^\beta$ gives
\[
 G(b_1,b_2)=(b_1-\epsilon b_2)e^\beta+b_2(\delta e+l)^\beta .
\]
Define the following envelopes for a fixed tangent endpoint and its policy,
\begin{equation}
 \begin{aligned}
 P&=a z^\beta+\sum G(p,r),\qquad C=c z^\beta,\\
 Q&=u z^\beta+\sum G(n_-,s_-).
 \end{aligned}\label{eq:R8}
\end{equation}
The sums already incorporate the atom weights. The uniform certificate conditions for $0\le z\le1$ are
\begin{equation}
 Q\le \kappa-10^{-7},\quad
 P+\lambda C\le f_\lambda-10^{-7},\quad
 C+\lambda P\le f_\lambda-10^{-7}
                  \quad\text{for every listed }\lambda.\label{eq:R9}
\end{equation}
They are linear in the envelopes and thus preserved under the two outer interpolations. The unvisited half's persistent charge is bounded by the resulting average of $C$ plus at most $1/K$ from the block crossing. The total $\sigma$ charge after the run starts is bounded by the average of $P$ plus $2/K$ and the total $-\sigma$ charge by that of $Q$ plus $2/K$, in units $U(N+h)^\beta$. Indeed the old block crossing costs at most $1/K$ after further normalization and the possible threshold crossing in each atom costs at most $m/K$, with weights summing to one. At $\lambda=0$ the bounds therefore give \eqref{eq:R1} throughout the run.

If a request in the other half arrives, perform its erasures before its answer. The run contained at least one request, so the unvisited half lost all nonpersistent signs. The new request clears all nonpersistent signs in the run half. In the auxiliary game a repeated request also clears its own cell before writing, which can only decrease the surviving persistent charge. Only the two persistent charges remain, bounded by the averages of $P,C$ with the errors just given. Normalize the two actual surviving charges by $U(N+h)^\beta$, round each upward to a multiple of $10^{-9}$, and sort. Since $\lambda\in[0,1]$, the added error in either support is at most $3/K+2\cdot10^{-9}<10^{-7}$. Thus the resulting pair lies in \eqref{eq:R2}. Begin a new block with $M=N+h$ and use the triggering request as its first answer. Its duration has not yet been counted.

This proves the block-start invariant by induction. Direct first answers establish the base and every completed cycle uses at least one new request. Together with induction on the dyadic size, this proves \eqref{eq:R1} without a future-dependent choice or an assumption about the times of switches.

\subsubsection{Exact bit implementation}

In physical use all input durations and prices at the root are one. The input multipliers for each child are from fixed finite sets of positive rationals. In particular the nonzero $\delta$ are $q$th powers of rationals, making $\epsilon$ rational as well. Along a path of depth $\log_2 n$ each resulting price and duration needs $O(\log(2n))$ bits with constants depending on the certificate. In fact all denominators divide $B^{\log_2 n}$ for a fixed common multiple $B$ of the multiplier denominators, using $n$ here for the padded size. Magnitudes are at most a constant to this depth. Thus time sums over at most $m$ requests, truncated nominal splits and the interpolation weights in $v$ all have $O(\log(2nm))$ bits.

The only normalized numbers that the algorithm needs to compare with a mesh are at switches. Both the old charges and time there are rational. Comparing a normalized charge to a nonnegative rational reduces to an integer comparison after clearing factors and raising to power 1750 in the first construction or 200 in the second. These powers clear both $\alpha$ and $\beta$. Binary search on the bounded mesh gives exact upward rounding including equality. Hence the vertex interpolation weights take values in a fixed finite rational set. No tangent or optimization has to be computed online.

For each request in one copy there are at most two adjacent block vertices. For each vertex at most two endpoint policies are active in the run, each with at most 21 atoms as checked from the data. Each atom routes a given request to at most one child. In the block itself only one half receives this request. Thus there are at most 84 immediate recursive calls per request and $O(n^7)$ calls including descendants since $84<2^7$. Stored data can be limited to all visited copies and their histories, using at most $O(mn^7)$ such records.

Each output fraction expands as a sum over these leaves of products of mixture weights along a single path. Split weights depend on durations, vertex weights come from a fixed finite set, and atom weights are fixed. A path product has $O(\log^2(2nm))$ bits. Computing a switch total by summing all surviving leaf contributions with original prices therefore needs at most $O(mn^7\log^2(2nm))$ bits even if all denominators are multiplied. Reduced rational arithmetic or explicit path expansion suffices. The switch mesh prevents past charge denominators from entering new vertex weights. Even scanning all past writes within each copy at each update uses polynomially many operations of polynomial bit length. This proves the stated bit bound, with no claim of practical efficiency.

\subsection{Removing the constant and bounding the exponent}\label{sec:rates}
For integers $n,m\ge1$ iterate the substitution rule, apply \eqref{eq:1} and the preceding product bound on $n^j,m^j$, take $j$th roots and send $j\to\infty$. This gives
\begin{equation}
 U(n,m)\le n^{47/1750}m^{6/7},\qquad
 S(n,m)\le 2n^{47/1750}m^{6/7}-1 .\label{eq:G3}
\end{equation}
The same argument applies to the separate-child product. The constant in \eqref{eq:G3} bounds the game value. The actual prefix count of our polynomial-bit strategy is controlled by Lemma~\ref{lem:retained}, with its larger constant.

\paragraph{The explicit policy.}
Use the retained strategy of Lemma~\ref{lem:retained} on four residue boards per scale. The policy corrects a large observed residual whenever possible. Otherwise it places a forecast at the first unsaturated scale, replaying the board on a stack of requests. A private draw between two inputs controls noise on all time intervals simultaneously. Appendix~\ref{sec:transfer} gives the rule, its analysis and its exact implementation. Applying Lemma~\ref{lem:forecast} with $d=221/250$ gives powers $500/779$ and $279/779$ for time and the logarithm, respectively. The time exponent $2/(4-d)=500/779$ matches Chen~\cite[Corollary~4]{chen} applied to the bound on $S(n,m)$ in \eqref{eq:G3}.

\paragraph{Comparison of reductions.}
Define
\[
 t=\max_{0\le a\le1}\frac{b(a)}{1+a},\qquad
 E_{\rm up}=\frac1{2-t},\qquad
 E=\sup_{a\ge0}\frac{1+b(a)}{2+a}.
\]
The maximum exists by the Lipschitz property of $b$. For $1\le m\le n$ the bound $S(n,m)\le2(nm)^t$ follows from \eqref{eq:1} and the definition at $a=\log_n m$, handling $n=1$ separately. No smaller exponent on $nm$ can work with a uniform constant by the profile limit. Hence $E_{\rm up}$ is Chen's upper index and the infimum of the threshold estimates for this profile. Likewise any $0<b'<b(a)$ gives $S(n,\lfloor n^a\rfloor)\ge c n^{b'}$ at every size after reducing $c>0$, and any such bound implies $b'\le b(a)$.

Here is an elementary lower check that also provides the range of $t$ needed below. On $3^j$ cells in $2^j$ requests the pointer guarantees at least $(3/2)^j$ signs. The base $j=0$ is one request. Play the middle third recursively. Keep its majority sign by playing the same strategy in the right third for a plus majority, the left for a minus majority. Those majority signs cannot be erased by the later play. The new third was empty, so induction proves the claim even with optional erasure. Using $a=\log_3 2$ gives $t\ge\log_6(3/2)>9/40$ by $3^{40}>2^{40}6^9$. Also $2\log_3(3/2)>\log_3 2$, so $E>1/2$. Shapes with $b(a)=0$ are consequently immaterial. This identifies $E$ with the supremum over the all-sizes hypotheses of the adaptive lower reduction.

\subsubsection{A quantitative gap}

Put $\alpha=47/1750$, $\beta=6/7$ and $A=(1-\alpha)/\beta=1703/1500$. We have
\begin{equation}
    E\le\frac{3000}{4703},\qquad
    E_{\rm up}\le\frac{500}{779},\qquad
    E_{\rm up}-E\ge\frac{83787032}{25361684683}>.003303.\label{eq:G4}
\end{equation}
By Theorem~\ref{thm:equivalence}, $3000/4703$ bounds the actual minimax exponents of $V_o$ and $V_a$. The gap in \eqref{eq:G4} compares two optimized reductions and requires a joint argument.

By \eqref{eq:G3}, $b(a)\le\min(1,\alpha+\beta a)$ and $t\le(\alpha+\beta)/2=221/500$. The upper envelope for $(1+b(a))/(2+a)$ increases up to $a=A$ and decreases thereafter since $2\beta>1+\alpha$. Its maximum is $2/(2+A)$. These are the first two bounds in \eqref{eq:G4}.

\textbf{Shapes at or below the diagonal.} For $0\le a\le1$, use $b(a)\le\min(\alpha+\beta a,t(1+a))$. In the ratio the first line gives an increasing function and the other a decreasing one. They meet at $(t-\alpha)/(\beta-t)\in[0,1]$. Substitution gives a gap of at least
\[
 g_L(t)=\frac{(1-t)[(1+\alpha-\beta)t-\alpha]}
 {(2-t)(2\beta-\alpha-t)}
 \ge g_L(9/40)=\frac{24583}{7268270}>\frac{83787032}{25361684683}.
\]
The numerator is positive with derivative $(1+\alpha-\beta)(1-2t)+\alpha>0$, and the positive denominator decreases.

\textbf{Shapes above the diagonal.} We use one explicit list law at a small aspect ratio. On $2^r-1$ cells make $r$ requests. Take the middle cell and, unless finished, choose either subinterval with equal probability and recurse inside it. All later entries are on the side chosen. The prefix minima total $(r-1)/2+1$ because at each nonfinal depth the next side is still fair conditional on the prefix, and both suffix tests hold at the end. Pad to $2^r$ cells. Taking $r=1024$ and $1025/2>2^9$ gives
\[
       b(x)\ge y,\qquad x=10/1024,\qquad y=9/1024 .
\]
Concavity and $b(1)\le2t$ imply, for $a\ge1$,
\[
 b(a)\le L_t(a)=2t+(a-1)\frac{2t-y}{1-x}.
\]
Let
\[
 t_0=\frac{1-x+(A-1)y}{2(A-x)}=\frac{1522827}{3457744}.
\]
Then $L_{t_0}(A)=1$. If $t\ge t_0$, the first bound in \eqref{eq:G4} gives gap at least $1/(2-t_0)-2/(2+A)=83787032/25361684683$.

If $9/40\le t\le t_0$, use $\min(1,L_t(a))$. The ratio on the affine part is monotone or constant and on the capped part it decreases. Thus it suffices to consider 1, already handled, and $a_t=1+(1-2t)(1-x)/(2t-y)$, where the line reaches 1. At $a_t$ the gap is at least
\[
 \frac{1}{2-t}-\frac{2}{2+a_t}
 =\frac{(1-2t)(1-x+y-2t)}
 {(2-t)\big[3(2t-y)+(1-2t)(1-x)\big]}.
\]
The positive numerator decreases. The denominator has derivative $(2-2t)(4+2x)-(1-x-3y)>0$. At $t_0$ we have $a_{t_0}=A$, which completes the proof of \eqref{eq:G4}.

\subsection{Four equivalent forms of a product bound}\label{sec:weighted}

The auxiliary game of Appendix~\ref{sec:labeler} permits arbitrary repetitions, request durations and two prices per sign decision. Its induction looks stronger than a bound in the usual game. At the level of \textbf{existence of a product bound}, both games admit exactly the same exponents. We prove this along with a criterion using a geometric mean of strict-side probabilities.

Passing from a maximum length to a mean length lets us keep every word in the type argument. The converse uses tagged prefixes to encode both prices and past durations.

\subsubsection{Two finite tests}

For a finite probability law on finite lists of indices in $\{1,\ldots,n\}$, allow each occurrence to include an arbitrary tag from a finite alphabet. Lists may be empty and cells may recur. Only indices matter for order. For every nonempty \textbf{tagged} prefix $h$ of positive probability $P_h$, let $r_h,l_h$ be the probabilities of that prefix together with a strictly right, respectively strictly left, suffix relative to the last index of $h$. Both tests hold for the empty suffix. Define, for $0<\beta<1$ and $q=1/(1-\beta)$,
\[
       F_q=\sum_h P_h\left(\frac{\sqrt{r_h l_h}}{P_h}\right)^q .
\]

An interval table has a nonempty finite alphabet of letters $i$ with a reflection involution $i\mapsto\bar i$. Each carries an interval $[t_i,t_i+s_i)\subseteq[0,1)$ with $s_i>0$. Its reflection has left endpoint $1-t_i-s_i$ and length $s_i$. Arbitrary overlap is allowed. There are two input modes. In either mode sample a row, an ordered list of distinct letters with a child mode at each visit. The minus law is obtained from the plus law by reflecting every letter and exchanging child modes without changing the order.

In plus mode a designated carry of $i$ must visit it with plus child mode and put every subsequent interval wholly to its right. In minus mode require minus and wholly to its left. Touching endpoints are allowed. One may use all such events or designated subsets exchanged by reflection, so that $r_i=l_{\bar i}$ in the notation below. Require that, given either designated carry at $i$, the \textbf{earlier} letters and child modes have the same joint law under the two inputs. Let $r_i,l_i>0$ be the probabilities of the two carries in their respective modes, $w_i=\sqrt{r_i l_i}$, and $u_i$ the average of the two visit probabilities. Reflection gives symmetric $s_i,w_i,u_i$, and $w_i\le u_i$ by arithmetic-geometric means.

\subsubsection{The four tests}

\begin{lemma}[Product equivalence]\label{lem:four}
Fix $\alpha\ge0$ and $0<\beta<1$. The following are equivalent. Constants in the strategy assertions are uniform in board size and time.

\par\smallskip\noindent\textbf{1.} \textbf{Ordinary SPR.} For some $C$, $S(n,m)\le C n^\alpha m^\beta$ for all positive integers $n,m$.
\par\smallskip\noindent\textbf{2.} \textbf{Tables.} For every interval table,
\begin{equation}
                 \sum_i \left(\frac{w_i s_i^\alpha}{u_i^\beta}\right)^q\le1.\label{eq:W1}
\end{equation}
\par\smallskip\noindent\textbf{3.} \textbf{Tagged lists.} For every finite tagged list law on every board of $n\ge1$ cells,
\begin{equation}
                            F_q\le n^{q\alpha}.\label{eq:W2}
\end{equation}
\par\smallskip\noindent\textbf{4.} \textbf{Weighted strategy.} On every board size there is a deterministic online fractional strategy as in Appendix~\ref{sec:labeler} whose \textbf{sum} of both surviving sign charges is at most $C' n^\alpha s^\beta$ at every prefix of positive total duration $s$. It works for all durations and prices with $w_+w_-\le t^{2\beta}$ on each request, including arbitrary repetitions of indices.
\end{lemma}

No implementation claim is attached to these equivalences. The two explicit strategies in Lemma~\ref{lem:retained} are polynomial-bit realizations of item 4 after changing the constant for padding and adding the two charge bounds.

\subsubsection{1 implies 2. Expected length and fixed frequencies}

First extend the unweighted bound to all prefixes using groups of $1,2,4,\ldots$ legal requests. Start an optimal strategy from empty in each group and keep signs from previous groups untouched. The physically empty cells requested by the pointer are empty for that group's strategy. Early stopping bounds every partial group as well. At request count $m\ge1$ the last group has budget at most $m$, so the total is at most $C n^\alpha m^\beta/(1-2^{-\beta})$.

On any random list of length $M$, request empty cells and read the existing sign at an occupied one. A plus with a strict right suffix, or minus with a strict left suffix, survives. Two such successful reads cannot have the same index. For each prefix the sign is determined by the prefix, and the success probability contributed is at least the smaller of its two strict-side masses. Thus, with zero cost when $M=0$,
\begin{equation}
 \sum_h\min(r_h,l_h)\le C_1 n^\alpha\mathbb E M^\beta
                 \le C_1 n^\alpha(\mathbb E M)^\beta.\label{eq:W3}
\end{equation}
The last step is Jensen's inequality. The simulated labeler needs no information about $M$.

Fix a table and a symmetric positive rational frequency vector $(p_i)$ of sum one. With natural logarithms put
\[
 H=-\sum p_i\log p_i,\qquad N=-\sum p_i\log s_i,\qquad
 L=\sum p_i\log(w_i/p_i),\qquad R=\sum p_i\log(u_i/p_i).
\]
Use depth $d$ a multiple of the denominators. Begin on $[0,1)$ with fair input mode. Sample a row at each reached node and visit its children in order by depth-first recursion. The child interval is mapped by the increasing affine rescaling into its parent. Conditional on their modes, child invocations use fresh independent randomness. An address is a word in the table letters. Each is reached at most once, since letters in a row are distinct.

At depth $d$ print only addresses with exactly $dp_i$ copies of every letter. For each such address visited print the index $1+\lfloor n_d z\rfloor$ of its midpoint $z$, with $n_d=\lceil4e^{dN}\rceil$. Every printed interval has length $e^{-dN}$, so a point in a disjoint ordered interval has distance at least $e^{-dN}/2$ from the midpoint. Thus all strict order comparisons needed for carries survive the discretization. No truncation is made.

There are at least $e^{dH}/(d+1)^{|I|}$ words of the required counts, where $I$ is the alphabet. In independent draws from $p$, this count vector maximizes multinomial probability. Moving a unit from a count $k_i>dp_i$ to $k_j<dp_j$ increases probability by the factor $k_i p_j/((k_j+1)p_i)>1$. There are at most $(d+1)^{|I|}$ vectors and each specified word has probability $e^{-dH}$.

For a fixed such word, condition in plus mode on carrying each of its letters along the path, and in minus mode on the analogous event. The two conditional-on-root probabilities are equal to
\[
             \prod_i r_i^{dp_i}=\prod_i l_i^{dp_i}=e^{d(L-H)}
\]
by reflection and the frequencies. Later printed cells are all on the required strict side by the carry at the first differing letter. The law of the printed prefix ending at this particular word agrees in the two cases. At each ancestor the earlier siblings and their input modes have the same law by the prefix condition. The path modes are fixed and the descendant carry tests use fresh randomness, so the earlier subtrees keep their laws given the earlier siblings. Concatenating those subtrees followed by the fixed midpoint proves the assertion. At a fixed prefix length only one address produced its last output in each realization. We may therefore sum the common contributions on both sides before taking the minimum. With the fair root this yields
\[
             \sum_h\min(r_h,l_h)\ \ge\ e^{dL}/(2(d+1)^{|I|}).
\]

Assign a factor $p_i/u_i$ to each edge labeled $i$. In either input mode the expected sum of the factors of visited children equals one. Indeed the expectations coincide by symmetry and their average is $\sum_i p_i$. Iteration shows that the expected sum over reached depth-$d$ addresses of their path products is one. Every printed address has product $e^{-dR}$, hence $\mathbb E M\le e^{dR}$. This also works for negative $R$.

Applying \eqref{eq:W3}, taking logarithms and dividing by $d$ gives
\begin{equation}
                            L\le\alpha N+\beta R\label{eq:W4}
\end{equation}
in the limit. Let $z_i=(w_i s_i^\alpha/u_i^\beta)^q$. Then
\[
 L-\alpha N-\beta R=(1-\beta)\sum_i p_i\log(z_i/p_i)
                  \le (1-\beta)\log\sum_i z_i .
\]
Equality holds at $p_i=z_i/\sum_j z_j$, which is symmetric. Approximate this choice by symmetric positive rational vectors and use continuity in \eqref{eq:W4}. This proves \eqref{eq:W1}.

\subsubsection{2 implies 3. Encoding histories and removing the constant}

Take a tagged law. Omit prefixes with $r_h l_h=0$ from the following alphabet, retaining the full tagged names of all other prefixes. If none remain then \eqref{eq:W2} holds. For each remaining $h$ make two letters, one with the interval of length $1/n$ at its last cell and one with the reflected interval. Reflection exchanges the two copies. In either mode draw a list and a fair choice of copy. Visit its nonomitted prefixes in order in that copy, giving each an independent fair child mode. These rows have the required symmetry and no repeated letter.

Designate all carries allowed by interval order and child mode. Earlier letter names at a given letter are determined by its prefix name and copy, and their child modes stay independent and fair under either conditioning. In copy zero a right suffix and a plus child suffice for the plus carry. The reflected conditions give the other bounds. Thus in either copy
\[
      s_i=1/n,\qquad u_i=P_h/2,\qquad w_i\ge\sqrt{r_hl_h}/4 .
\]
Consequently \eqref{eq:W1} implies $2^{-q}n^{-q\alpha}F_q\le1$ since $q(1-\beta)=1$.

The quantity $F_q$ is supermultiplicative under the following operation. Draw an outer list and independently replace each occurrence by a fresh inner list on a second board. Output pairs of indices in lexicographic board order. As a tag on each emitted pair include the full outer prefix through this occurrence, all completed earlier inner lists including empty ones, and the current inner prefix through this output. The alphabet is finite. For fixed outer prefix $h$, current inner prefix $g$, and fixed earlier inner lists of joint probability $c$, these data specify exactly one printed tagged prefix, distinguishable by its last tag. Its mass is $P_hP'_g c$. Its two strict-side masses are at least $r_h r'_g c,l_h l'_g c$ by the separate outer and inner tests. Thus the contribution to $F_q$ is at least the product of the contributions of $h,g$ times $c$. Summing also over previous lists uses $\sum c=1$.

Iterate this operation $j$ times. On $n^j$ cells the previous inequality gives $F_q^j\le2^q n^{jq\alpha}$. Taking $j$th roots and sending $j$ to infinity proves \eqref{eq:W2}. The power of $n$ in \eqref{eq:W2} has no prefactor.

\subsubsection{3 implies 4. Finite minimax and time budgets}

Fix $n$ and any budget $B>0$. First consider an arbitrary finite collection of weighted request lists each of total duration at most $B$. A policy is one fraction in $[0,1]$ for plus at each distinct nonempty input prefix, with the complement for minus. Full erasure and clearing the requested cell imply that the contribution of a plus fraction survives exactly for a strict right suffix, and a minus fraction exactly for a strict left suffix. Thus each list's terminal total charge is affine in the policy.

For any distribution on these lists use the durations and prices as tags, so all three are determined at a prefix. Minimization of expected cost separates across prefixes. Its value is bounded by
\[
 \begin{aligned}
 \sum_h\min(w_{+,h}r_h,w_{-,h}l_h)
 &\le \sum_h t_h^\beta\sqrt{r_hl_h} \\
 &\le F_q^{1/q}\left(\sum_h t_hP_h\right)^\beta
 \le n^\alpha B^\beta .
 \end{aligned}
\]
Here the first step uses the price product, the second is H\"older with exponents $q,1/\beta$, and the last uses \eqref{eq:W2} and the expected duration bound.

It follows that one policy works on all lists in the collection. Indeed the vectors of list costs of policies form a compact convex set. If no vector has all coordinates at most $\xi=n^\alpha B^\beta$, minimize $\sum_i(v_i-\xi)_+^2$ over that set. The derivative toward every vector $w$ gives $\sum_i(v_i-\xi)_+(w_i-v_i)\ge0$. The normalized excesses give a distribution under which every policy costs strictly more than $\xi$, a contradiction.

For rational inputs enumerate all admissible lists of total duration at most $B$, choose a policy for each initial finite collection and extend it arbitrarily to other prefixes. Successively take convergent subsequences at each of the countably many prefixes and use the diagonal subsequence. Every list uses finitely many coordinates, so its limiting cost is at most $n^\alpha B^\beta$. This produces a single deterministic policy, valid also if inputs depend on past answers.

Now group requests by \textbf{ending} cumulative time in $(2^{j-1},2^j]$ for integer $j$. Within a group the total assigned duration is at most $2^j$, even when one request skips many groups. Use the preceding construction separately for each $B=2^j$ and run its policy from empty within that group. Each group costs at most $n^\alpha 2^{j\beta}$ and retired writes can only decrease. Through ending time $s$ the sum is at most $2^\beta n^\alpha s^\beta/(1-2^{-\beta})$ by the geometric series.

For real inputs replace each duration $t$ by a rational in $[2t,4t]$ and each price $w$ by a rational in $[w,2^\beta w]$, using a fixed enumeration to resolve choices. These enlarged inputs obey the price condition and the original cost of each fraction is no larger. This loses at most another factor $4^\beta$ and proves item 4. The argument is existential, including for rational inputs.

\paragraph{Sharpness of the expected-cost calculation}

For a fixed tagged law with the tags visible to the policy, the supremum of the minimum expected total charge over positive prefix durations and prices subject to $w_{+,h}w_{-,h}\le t_h^{2\beta}$ and \textbf{expected} duration at most one is exactly $F_q^{1/q}$. The upper bound is the preceding H\"older step. Put $f_h=P_h(\sqrt{r_hl_h}/P_h)^q$. On positive terms take
\[
 t_h=\frac{f_h}{P_h F_q},\qquad
 w_{+,h}=t_h^\beta\sqrt{l_h/r_h},\qquad
 w_{-,h}=t_h^\beta\sqrt{r_h/l_h}.
\]
These choices make the two prefix costs equal and attain equality in H\"older. If some terms vanish, use an arbitrarily small positive part of the expected budget for those terms and rescale the rest, taking a limit. If $F_q=0$ the claim is immediate. This fixed-law optimization allows realized duration to exceed one. Only the upper bound was used to produce the hard-budget online policy.

\subsubsection{4 implies 1 and consequences}

Use unit prices and durations, write a majority sign and erase every eligible sign. As in Lemma~\ref{lem:retained} each physical survivor contributes at least half a unit to the fractional bound. This proves item 1.

For the first explicit certificate, \eqref{eq:W1} now reads
\[
                  \sum_i s_i^{47/250} w_i^7/u_i^6\le1 .
\]
It holds for every such table, including those with overlapping intervals. For the second certificate the corresponding powers are $7/25,8,7$.

Finally let $F_{\rm tree}$ be the supremum of $(N+L)/(2N+R)$ over these tables and symmetric positive rational frequencies with $N,L>0$. Then $R\ge L>0$. For $1/2<f<2/3$ take $\alpha=2f-1$, $\beta=f$. By the log-sum optimization above, \eqref{eq:W1} is equivalent to $F_{\rm tree}\le f$. Indeed a violation of \eqref{eq:W4} forces $L>0$ even if $R<0$. For $L\le0$, $R\ge L$ gives $(1-2f)N+L-fR\le(1-2f)N+(1-f)L\le0$. If $N=0$ all intervals have length one, so only last letters can carry and $\sum w_i\le1$ by Cauchy-Schwarz, giving $L\le0$. Thus a violating vector has $N>0$ as well.

By the list comparison and profile limit in Section~\ref{sec:counts}, item 1 at these exponents is equivalent to $E\le f$. Necessity follows by taking limits at each aspect $a$, and sufficiency uses $U(n,m)\le n^{b(\log_n m)}$ and $S\le2U$ for $n\ge2$, with $n=1$ immediate. As $1/2<E<2/3$, this recovers the interval-tree identity and gives the improved upper limit
\[
                    F_{\rm tree}=E\le 3000/4703.
\]
Theorem~\ref{thm:equivalence} identifies this same supremum with the exponent of both calibration games.

\subsection{The optimum of the multiscale estimates}\label{sec:schedule}

We optimize the upper estimates that charge noise separately on every activated counter. This calculation limits the method, and imposes no lower bound on forecasting error.

\subsubsection{An arbitrary game profile}

Write $x=\log_T n$ for the cell-count exponent and $u=\log_T m$ for the
request exponent. Let $\phi(x,u)$ be a homogeneous degree-one upper
exponent for $S(n,m)$, nondecreasing and 1-Lipschitz in each argument
on the nonnegative quadrant, with $0\le\phi(x,u)\le\min(x,u)$. Define
\[
 b_\phi(a)=\phi(1,a),\qquad
 d_*=2\max_{0\le a\le1}\frac{b_\phi(a)}{1+a}.
\]
These assumptions permit nonlinear curves, including nonconcave ones.
They hold for the actual limsup profile
\[
 \phi(x,u)=\limsup_{t\to\infty}\log_t S(\lceil t^x\rceil,\lceil t^u\rceil)
\]
with real $t$. Indeed, changing the base parameter proves homogeneity.
Monotonicity follows by ignoring cells or stopping early. To see the
slope bounds, partition a larger board into groups of the original
size, with a possibly shorter last group, and run one labeler per
group, never erasing across groups. This gives the multiplier
$\lceil n'/n\rceil$ for enlarging $n$ to $n'$. To enlarge $m$ to $m'$,
partition the requests into blocks and pay a multiplier
$\lceil m'/m\rceil$. On each block the labeler ignores earlier signs and
uses its own virtual board from empty. It may leave earlier signs
untouched, so actual requests at empty cells are always legal on that
virtual board. Taking logs proves both slope bounds. The limsup profile
by itself can hide subpower factors. Product certificates with explicit
constants give stronger quantitative estimates.

\subsubsection{A schedule optimization}

A stage $j$ has width exponent $x_j$ and threshold exponent $y_j$, so
the width is $T^{-x_j}$ and its threshold is $T^{y_j}$ up to subpower
factors. Write $s_j=x_j+y_j$. Require $0\le x_j\le y_j$ as in the
usual threshold condition $w\theta\gtrsim\log T$. Allow any finite
number of stages, including jumps and changes of direction. For the
purpose of optimizing the estimates, charge the following exponents.

\par\smallskip\noindent\textbullet\enspace The first stage costs $s_0$ for all its cells at their threshold.
\par\smallskip\noindent\textbullet\enspace At every subsequent stage put $u_j=(1-s_{j-1})_+$. Charge
  $y_j+\phi(x_j,u_j)$ for surviving signs and
  $\min(2x_j,x_j+u_j)$ for counter noise.
\par\smallskip\noindent\textbullet\enspace At the final stage $k$, charge $1-x_k$ for midpoint drift and
  $(1+(1-s_k)_+)/2$ for root-mean-square noise.

The cost is the maximum of these entries. Here $T^{s_{j-1}}$ is the
power in the time charge for saturating a parent. The count for noise
uses the smaller of all cells and the parent saturation budget,
multiplied by the per-counter allowance $T^{x_j}$. These are the powers
of the estimates in the bounded-ratio schedules of Chen~\cite{chen} and Appendix~\ref{sec:transfer}.
Charging just these expressions even for large jumps grants the
schedule the benefit of ignoring any extra child multiplicity or
separation costs there. This is a numerical optimization of the
displayed estimates. No forecasting guarantee for such jumps is needed.

\begin{lemma}[Schedule optimum]\label{lem:optimum}
The infimum of these costs is
\[
                         p_* = \frac{2}{4-d_*}.
\]
\end{lemma}

\textbf{Lower bound.} A cost $p$ is at least $1/2$ by the terminal entry,
and $p\ge2/3$ suffices for this direction since $d_*\le1$. Fix
$1/2\le p<2/3$ and any $x\in[p/2,1-p]$. Let $j$ be the first stage
with $s_j\ge x+1-p$. It exists since $s_k\ge 2x_k\ge2(1-p)$. It is
positive since $s_0\le p<1-p/2$. Thus $u_j>p-x$. If $x_j>x$, both
$2x_j$ and $x_j+u_j$ exceed $p$, contradicting the noise bound. Hence
$x_j\le x$, and the sign cost implies
\[
 p\ge y_j+\phi(x_j,u_j)
   \ge x+1-p-x_j+\phi(x,p-x)-(x-x_j)
   =1-p+\phi(x,p-x).
\]
For $0\le a\le1$ substitute $x=p/(1+a)$. If $x>1-p$, then
$\phi(x,p-x)\le p-x<2p-1$ already. Otherwise use the displayed bound.
Homogeneity gives $p\,d_*/2\le2p-1$, proving $p\ge p_*$.

\textbf{Upper bound.} For $p=p_*$, homogeneity gives
$\phi(x,p-x)\le2p-1$ at every $x\in[p/2,1-p]$. Start at
$x_0=y_0=p/2$. First raise $y$ to $1-p$ at fixed $x=p/2$, then
raise $x$ to $1-p$ at fixed $y=1-p$. Take steps of size at most
$\delta>0$ in these coordinates. Ignoring the lag of one stage,
$u=1-x-y$. On the first segment $u\ge x$, so
\[
 y+\phi(x,u)\le y+\phi(x,x)+(u-x)
             \le y+2p-1+1-p-y=p .
\]
On the second segment $u=p-x$ and $y=1-p$, also giving at most $p$.
The noise term is at most $2x=p$ on the first segment and at most
$x+u=p$ on the second. The lag can add at most $\delta$ by the
slope bounds. Both final terms equal $p$. Letting $\delta\downarrow0$
proves the infimum. For $p=2/3$ one stage suffices.

Thus a variable curve enters these estimates through exactly the
index in Chen's hypothesis (H2). For the diagonal-only estimate
$\phi(x,u)=\min(x,u,d\max(x,u))$, one obtains $b_\phi(a)=\min(a,d)$
on $[0,1]$, $d_*=2d/(1+d)$, and $p_*=(1+d)/(2+d)$, as in Chen~\cite[Corollary 4(c)]{chen}. For the minimum of finitely many product bounds with
$0\le\alpha\le\beta\le1$, together with the trivial caps, each candidate
$(\alpha+\beta a)/(1+a)$ and $a/(1+a)$ increases weakly on $[0,1]$.
Hence $d_*=\min(1,\min(\alpha+\beta))$. For the two explicit products this
gives $d_*=221/250$ and $p_*=500/779$. This evaluates the available
envelope. The exact game profile might be smaller.

This proves the optimization assertion of Theorem~\ref{thm:explicit}. The remaining assertions follow from Lemma~\ref{lem:four} and the implementation in Appendix~\ref{sec:transfer}.

\subsection{Continuous inequalities from rational data}\label{sec:cert}

We describe two independent enclosures of the inequalities needed for the two labelers. Each uses only rational arithmetic.

\subsubsection{Encoding}

Both rational certificates encode their entries as integers. Divide numeric coefficients by ${\mathsf{s}}=10^{10}$. Exceptions are the scale field itself, $q$, the zero-based index $i$ and speed code $h$.

\begin{center}\small\setlength{\tabcolsep}{4pt}\begin{tabular}{lp{.65\linewidth}}\toprule
Field & Interpretation \\
\midrule
$q,d,\kappa,k$ & $\beta=1-1/q$, $\alpha=d-\beta$, board factor and nominal block length ratio \\
\texttt{slopes,supports} & Paired $\lambda,f_\lambda$ of \eqref{eq:R2}, in increasing order of $\lambda$ \\
\texttt{thresholds} & Strictly increasing positive times $\tau_i$ relative to elapsed time at the run start \\
\texttt{splits} & Partition of the unit interval for the block split $v$ \\
\texttt{slices} & Relative partition of each time interval between successive sorted knots $0,1/(1+\tau_i),1$ in the $z$ variable \\
\texttt{vertices} & One $[A,B,\text{policies}]$ for each boundary vertex in increasing $Y$ order \\
\bottomrule\end{tabular}\end{center}

The sorted boundary is the lower envelope of $f_\lambda-\lambda Y$ from $Y=0$ to $Y=f_1/2$. Include its two endpoints and each change of active line. For each consecutive split interval, in increasing order, the policies are stored in this order

\par\smallskip\noindent\textbf{1.} lower endpoint, $\sigma=\rho$
\par\smallskip\noindent\textbf{2.} lower endpoint, $\sigma=-\rho$
\par\smallskip\noindent\textbf{3.} upper endpoint, $\sigma=\rho$
\par\smallskip\noindent\textbf{4.} upper endpoint, $\sigma=-\rho$.

An endpoint shared by consecutive intervals has its own policies in each. Use the earlier interval at equality. A policy is a list of atoms. The retained-child certificate uses $[i,h,m,p,n_-,r,s_-]$ with $500\le h\le1000$, $\delta=(h/1000)^q$ and $\epsilon=(h/1000)^{q-1}$. The restart certificate omits $h$ and sets $\delta=\epsilon=0$, using fresh children. The coefficients in each atom already include its mass. Each policy has total mass exactly one and at most 21 atoms.

Both checks validate the parameter choices of Lemma~\ref{lem:retained}, the grids and caps, the diagonal endpoint, positive biases in $[1/32,32]$, and \eqref{eq:R6} including nonnegativity of the differences in \eqref{eq:R7}. To check $\kappa<2^\alpha$ for $\alpha=u/v$ in lowest terms compare $\kappa^v$ with $2^u$. The first checker finds all pairwise line intersections on the lower envelope. The second processes lines in increasing slope order, deleting a previous line whenever its intersection with the new one precedes or equals its own start of activity. Indeed the newer line stays below it thereafter. Both use exact rational coordinates.

\subsubsection{Check 1. Tangent bounds}

For each strategy the first verifier checks the disjunction \eqref{eq:R4} by rational arithmetic. It remains to justify \eqref{eq:R9} over all splits and all elapsed run times. In particular \eqref{eq:R9} at $z=1$ supplies the full block endpoint used after \eqref{eq:R4}.

For $x=a/b\ge0$ and $R=10^{15}$, the floor $j$ of $Rx^\beta$ is certified by
\[
 j^q b^{q-1}\le R^q a^{q-1}<(j+1)^q b^{q-1}.
\]
The primary routines use a floating-point guess and integer bisection if needed. They accept only after exact comparisons. Zero has the exact enclosure $[0,0]$. For $m>0$ the tangent upper bound for $x^\beta$ is
\[
                 m^\beta\frac{1+(q-1)x/m}{q}.
\]
Its second factor is nonnegative. Use the upper endpoint of the enclosure of $m^\beta$, then round the result up to a multiple of $1/R$. All bases below are nonnegative affine functions on each specified interval. If their midpoint is zero they vanish on that interval.

\par\smallskip\noindent\textbullet\enspace For each vertex take tangents to $(kv)^\beta,(k(1-v))^\beta$ at the split interval midpoint. At both endpoints evaluate \eqref{eq:R5} with these bounds, using a lower enclosure of $(1+k)^\beta$ times $1-10^{-8}$ for $W$. Round each resulting triple coordinate upward. The interpolated endpoint values dominate the actual quantities everywhere on the interval by affinity and nonnegativity.
\par\smallskip\noindent\textbullet\enspace For a fixed such endpoint policy the bases $z,e,\delta e+l$ of \eqref{eq:R8} are affine between consecutive time knots. On each subinterval specified by \texttt{slices}, take tangents at the midpoint. Form the upper values at its endpoints with the nonnegative coefficients of \eqref{eq:R8}. Test all the inequalities \eqref{eq:R9}, including both orientations of every support, with slack at least $10^{-7}$.
\par\smallskip\noindent\textbullet\enspace For each fixed support the tangent majorant is affine in $z$. The two tests therefore suffice throughout each subinterval. For each $z$ the corresponding original constraints are linear in the run contributions and old charges. Thus the mixture interpolated in $v$ works, and the interpolation of the block vertices works as well. No policy depends on the unknown stopping time.

The two certificates give the following lower bounds on the smallest margin in \eqref{eq:R9}, rounded down to 12 decimal places. This margin is measured \textbf{before} subtracting the required $10^{-7}$. The partial-block tests are separate.

\begin{center}\small\setlength{\tabcolsep}{4pt}\begin{tabular}{lrrrrr}\toprule
Table & Vertices & Policies & Atoms & Time endpoint tests across policies & Margin at least \\
\midrule
Retained & 11 & 440 & 5,507 & 193,600 & .000010421287 \\
Separate & 9 & 360 & 5,205 & 126,720 & .000143230248 \\
\bottomrule\end{tabular}\end{center}

For example, the first row has 10 split intervals and 4 policies per interval at each vertex. It has 21 thresholds, hence 22 time intervals with 10 subdivisions apiece. Both ends are checked even where they coincide with neighboring endpoints.

\subsubsection{Check 2. Direct enclosure of the interpolated policy}

An independent verifier uses only integer and rational operations. It applies integer Newton iteration with a final integer bracket test for roots. It ignores the \texttt{slices} entries after format validation. This check proves the needed bounds on the \textbf{actual strategy} with different majorants. It need not prove the extra slack for artificial tangent triples of Check 1.

First, for each $(b,j)$ in \eqref{eq:R4}, maximize
\[
        \frac{b+j^{1/q}r^\beta}{(1+r)^\beta},\qquad 0\le r\le k.
\]
For $r>0$ the derivative has the sign of $j^{1/q}r^{-1/q}-b$. Thus check $r=\min(k,j/b^q)$, taking $k$ when $b=0$. Use an upper enclosure for the numerator and a lower enclosure for the denominator.

Second, on a split interval choose a positive rational slope $m$ by taking the slope of a chord of rounded values. For every $v\ge0$,
\[
            (kv)^\beta\le mv+\frac{(k\beta/m)^{q-1}}{q}.
\]
This follows by setting the derivative of $(kv)^\beta-mv$ equal to zero. Apply the same calculation in $1-v$. At the endpoints compute the resulting upper triples and the policy coefficients interpolated from the original split endpoints. The coefficients refer to the nonnegative basis $z^\beta,e^\beta,(\delta e+l)^\beta$, collecting atoms with identical threshold and speed. Since both the affine majorants and the policy interpolation are affine in $v$, checks of the two endpoint expressions suffice for the entire interval. If subdividing, retain the original policy interpolation.

Third, at fixed $v$ round each coefficient upward just once to a multiple of $1/R$. On every interval between time knots, each resulting support or total is a concave function $F$ of $z$ by the nonnegative coefficients. Work with this same upper surrogate throughout the interval. For any point, floor the basis powers at precision $1/R$ and combine them with the fixed coefficients. This gives a lower value for the surrogate with upper error at most the sum of its coefficients divided by $R$, denoted by $\varepsilon_{\rm rnd}$. The verifier scales both the values and errors by $\mathsf{s}R^2$ so that they are integers.

On $[l,h]$ write $a=(2l+h)/3$ and $b=(l+2h)/3$. Let $L,A,B,H$ be these lower evaluations at $l,a,b,h$. The chord of a concave function, extrapolated outside its defining segment, is an upper bound. Extrapolate the chord through $a,b$ to both outer thirds, and the chord through $l,a$ to the central third. Their endpoint maxima show
\[
           F(z)\le \max(2A-B,2B-A,2A-L,A,B)+2\varepsilon_{\rm rnd}
                 \quad(l\le z\le h).
\]
The negative terms here use lower evaluations of the very same surrogate. The verifier checks against the caps less $10^{-7}$ and subdivides unresolved intervals, failing if coverage is incomplete. It checked 220 split intervals including both sides for the retained strategy and 180 for the separate strategy. The corresponding time interval counts including internal subdivision nodes were 18,578 and 10,680, with maximum depths 3 and 2. No further split subdivision was necessary.

\subsubsection{Other arithmetic and integrity}

The rational rate calculation checks the switch error, transfer constants, geometric exponent signs, exact rates and the powers and two-copy factor in Theorem~\ref{thm:explicit}. It computes the line intersections in the schedule comparison exactly. It also checks the rational substitutions, monotonicity conditions and two gap identities in Appendix~\ref{sec:rates}. The gap identities are rational functions with cross-multiplied difference of degree at most four, tested at five distinct rational arguments with nonzero denominators. The proof of concavity and the interval covering arguments themselves are analytic.

\clearpage
\section{Tree lower bounds, viability envelopes and the 0.6395 obstruction}\label{app:curve}
\subsection{Posterior splitting and the lower certificates}\label{sec:posterior}

We apply the interval construction of Lemma~\ref{lem:tree} in Appendix~\ref{sec:trees}. Its input is a distribution of rows in each of two modes. A carry requires a matching child sign and a suffix strictly on the safe side of the current interval. Conditioning on either carry must give the same distribution of the earlier signed prefix. Split each child according to its posterior distribution of signs. A stationary distribution determines address frequencies, while the signs themselves follow the conditional law. We show that every fixed depth yields an admissible interval table.

\subsubsection{Local rules and conditional probabilities}

Use finitely many states $k$, with a reflection $k\mapsto\bar k$ and nominal input probabilities $\pi_k^+=\pi_k$, $\pi_k^-=1-\pi_k$, where $0<\pi_k<1$ and $\pi_{\bar k}=1-\pi_k$. All finite data are rational. At state $k$ there is a random finite nonempty string of signs, called a row. Its last sign has law $\pi_k^\pm$. At execution with input sign $\sigma$, sample the row conditional on last sign $\sigma$. A nonterminal prefix $v$ of the row selects a local letter with interval $[a_v,b_v)$, of width $s_v=b_v-a_v$, relative to the current interval. The sign at that letter is the next sign of the string. The local letters execute in increasing prefix length. Reflected states complement signs and reflect intervals.

For this paragraph use the unconditional row law at $k$. Write $M_v^\pm$ for the probabilities of reaching $v$ with the indicated next sign, $U_v=M_v^++M_v^-$ and $q_v^\pm=M_v^\pm/U_v$. We use only letters for which both masses are positive. Let $C_v^+$ be the mass of rows reaching $v$ with next sign and last sign both plus and every later interval starting at or beyond $b_v$. Define $C_v^-$ with both signs minus and every later interval ending at or before $a_v$. Omission of a letter from the final output does not exempt its interval from this test. A zero-width placeholder may occur among omitted letters.

At $v$ choose a probability vector $\mu_{vj}$ on child states such that
\[
                    \sum_j\mu_{vj}\pi_j^\pm=q_v^\pm.
\]
For this choice permit also dummy states of priors 0 and 1, which produce nothing. After seeing the next sign $\sigma$ the actual sampling probability of $j$ is
\[
                 \mu_{vj}\pi_j^\sigma/q_v^\sigma.
\]
It sums to one. For an edge $e=(k,v,j)$ to a nondummy child, use
\[
 u_e=\mu_{vj}U_v,\qquad
 w_e=\mu_{vj}\sqrt{C_v^+C_v^-/(q_v^+q_v^-)},\qquad s_e=s_v .
\]
Each subsequent invocation uses the parent's specified sign, with fresh randomization conditional on its state and sign. Choices in different children are independent given the row. For the unconditional parent law the joint mass of a visit to this child with sign $\sigma$ equals $u_e\pi_j^\sigma$. This identity is the reason for splitting by the sign probabilities.

Independently of these execution rules choose address probabilities $p_e$ summing to one out of each state, supported on edges with $s_e,w_e>0$. Let $\rho$ be stationary for the state transition $P_{kj}=\sum_v p_{kvj}$. The probabilities and stationarity are invariant under reflection, with the natural exchange of signs in the edge data. Discard states of zero stationary probability and edges of zero address probability from the output tree. Execution in a discarded branch may simply be skipped. By stationarity no positive-probability address from a retained state needs a discarded state.

\subsubsection{Rates}

Define
\[
 N=\sum_k\rho_k\sum_{e:k\to *}p_e\log(1/s_e),\quad
 R=\sum_k\rho_k\sum_{e:k\to *}p_e\log(u_e/p_e),\quad
 L=\sum_k\rho_k\sum_{e:k\to *}p_e\log(w_e/p_e).
\]
Suppose $N,L>0$. Then $R\ge L$ since $C_v^\sigma\le M_v^\sigma$. We claim
\begin{equation}
     b(R/N)\ge L/N,\qquad E\ge(N+L)/(2N+R).\label{eq:H1}
\end{equation}

To prove this, fix a positive integer depth $d$. A flattened letter is an edge path $\gamma=(k_0,e_1,\ldots,e_d)$ of positive address probability. Give it frequency
\[
                   f_\gamma=\rho_{k_0}\prod_{h=1}^d p_{e_h}
\]
and interval the successive affine restrictions along this path, of width $\prod_h s_{e_h}$. The frequencies are rational, sum to one and respect reflection. With input $\sigma$ to the flattened table choose state $k_0$ with probability $2\rho_{k_0}\pi_{k_0}^\sigma$, normalized by reflection. Execute the local rules for $d$ levels. On the last edge emit the flattened letter with the sign specified by that edge's parent row. Every emitted letter has a unique path, since each local prefix occurs at most once in a row and selects just one child state. Thus a flattened row has distinct letters.

Under a fair flattened input, the preceding visit identity gives unconditional visit probability
\[
                     u_\gamma=\rho_{k_0}\prod_h u_{e_h}.
\]
As a designated carry of sign $\sigma$ require the local $C_{v_h}^\sigma$ event and specified state selection at every edge. The input sign stays $\sigma$ along this path. Its conditional probability given the flattened input $\sigma$ is
\[
  2\rho_{k_0}\pi_{k_0}^\sigma\prod_{h=1}^d
   \left(\frac{C_{v_h}^\sigma}{\pi_{k_{h-1}}^\sigma}
         \frac{\mu_{v_h k_h}\pi_{k_h}^\sigma}{q_{v_h}^\sigma}\right)
  =2\rho_{k_0}\pi_{k_d}^\sigma\prod_h
       \frac{\mu_{v_h k_h} C_{v_h}^\sigma}{q_{v_h}^\sigma}.
\]
Consequently the geometric mean of the two carry probabilities is
\[
                w_\gamma=2\rho_{k_0}\sqrt{\pi_{k_d}^+\pi_{k_d}^-}
                               \prod_h w_{e_h}.
\]

At the first differing edge of a later emission the local carry orders the entire later interval to the required side. Earlier sibling letters and their signs are fixed by each path prefix $v_h$ under either carry conditioning. Their random state choices and executions have unchanged laws, since no such choices enter the carry tests. Concatenating these earlier executions gives identical laws of the earlier flattened letters with signs under both conditionings. This proves the prefix condition of Lemma~\ref{lem:tree}. If omitted branches make a carry mark unobservable from the emitted row, keep the underlying row choices as auxiliary random marks. The proof of the tree theorem requires only the joint mass and this conditional prefix identity. Equivalently draw the row and then draw the marks conditional on it. The public list never uses the marks. Empty rows, if any, produce zero outputs.

Stationarity under the \textbf{address} probabilities implies that the three rates of the flattened table, with time factors $f_\gamma/u_\gamma$ as in \eqref{eq:T7} of Appendix~\ref{sec:trees}, are exactly
\[
       dN,\qquad dR,\qquad dL+\sum_k\rho_k\log(2\sqrt{\pi_k^+\pi_k^-}).
\]
Indeed take frequency averages of the logarithms of the three products. Each position has state distribution $\rho$, including the endpoint. The last correction is a fixed finite number. For every sufficiently large fixed $d$ the tree theorem therefore gives positive count rate. Apply the variational bound at shape $R/N$ and then take $d\to\infty$ to prove \eqref{eq:H1}. Only finite tables have been used. In particular the constants in Lemma~\ref{lem:tree} may depend arbitrarily on $d$. For an oblivious lower power strictly below the right side of \eqref{eq:H1}, one first fixes a sufficiently large $d$ with strict slack, then uses the all-horizons conclusion with that table.

\subsubsection{Encoding and verification}

Each certificate starts with integers $Q_{\rm prob},B,n$, the common probability and coordinate denominator, address denominator and number of printed states. A line \texttt{state x m} gives $\pi=x/Q_{\rm prob}$ and $m$ local letters. Priors are strictly increasing up to $1/2$. Every printed state has a separate reflected copy, even at $1/2$. Within a state each line has the form
\begingroup\footnotesize\begin{verbatim}
v  left  right  end_plus  end_minus  [j1 weight1 j2 weight2 ...]
\end{verbatim}\endgroup
Here \texttt{M} denotes the empty prefix. Endpoints and unconditional terminal masses have denominator $Q_{\rm prob}$. The two masses give the probabilities of the exact terminal strings $v+$ and $v-$. All unspecified strings have probability zero. A pair $j,z$ assigns $p_{kvj}=z/B$, using one-based printed indices. Omitting a pair means zero address probability. In particular the terminal law and the address law are different.

For each letter with positive address weight, form $q=\min(q_v^+,q_v^-)$ from the terminal law and linearly interpolate it on the printed priors with the additional left endpoint zero. Thus at consecutive priors $x\le q\le y$ use probabilities $(y-q)/(y-x)$ and $(q-x)/(y-x)$. At a knot use just that knot. These probabilities define $\mu$ uniquely on the printed indices. When $q_v^+>1/2$ send both choices to their reflected states, including the dummy endpoint if needed. In the opposite case use the printed copies. The rules of a reflected parent are always reflected from these rules, including ties. Stationarity on printed indices lifts to stationarity on all states by placing half the mass on each copy. All three rates are unchanged, since paired edges have identical widths, visit masses and geometric means.

The interval verifier for the lower certificates reads the terminal law, reconstructs every strict-suffix event, computes the interpolation and verifies flow support and normalizations. It solves the rational stationarity equations on printed indices by elimination, checks them directly, and verifies all rates using integer bounds. The logarithm calculation reduces a positive rational to $2^k y$ for $1\le y<2$. Split $y$ further as $(i/64)(64y/i)$ with $i=\lfloor64y\rfloor$. For each factor $x$, with $z=(x-1)/(x+1)$, the first $J$ terms of $2\sum_{j\ge0} z^{2j+1}/(2j+1)$ give a lower bound on $\log x$, with tail at most $2z^{2J+1}/((2J+1)(1-z^2))$ by geometric summation. Powers start at $z$ and successively multiply by the exact $z^2$, rounding both endpoints outward to multiples of $10^{-138}$. Use $J=160$ for the first factor and for $\log 2$, and $J=35$ for the second factor where $z\le 1/129$. The square root contributes half a logarithm. All weights and interval combinations use rational arithmetic. Each final rate enclosure has width below $10^{-125}$.

\begin{center}\footnotesize\setlength{\tabcolsep}{4pt}\begin{tabular}{lrrrrr}\toprule
Certificate & $N$ & $R$ & $L$ & $R/N$ & $L/N$ \\
\midrule
Calibration & 1.17298373928280 & 1.02565462384176 & .75270750941024 & .87439798992344 & .64170327703815 \\
Left knot & 1.08928529914954 & 1.08902119237290 & .77246984136285 & .99975754122739 & .70915291151543 \\
Right knot & 1.08964708749629 & 1.09000995943247 & .77303962301606 & 1.00033301785536 & .70944036090832 \\
\bottomrule\end{tabular}\end{center}

Each displayed number is a lower endpoint to 14 decimal places. Adding $10^{-14}$ bounds it from above. The certified lower endpoints for the ratio and the diagonal chord, rounded down to fourteen places, are $0.57114682197571$ and $0.70927401917401$, respectively. The calibration row gives $E>0.5711468219$ and hence an oblivious lower power $0.5711468219$. For the last two rows write $(a,u)$ and $(c,v)$ for their last columns, with $a<1<c$ and $u<v$. By concavity the diagonal satisfies
\[
             b(1)\ \ge\ u+(1-a)(v-u)/(c-a)>0.7092740191.
\]
The checker uses upper endpoints for both abscissas and lower endpoints for both ordinates. The expression is increasing in each ordinate and decreasing in each abscissa on this range. All three knots may likewise be joined by chords, also using the origin, and extended to the right by monotonicity. The right knot alone is at a shape strictly greater than one.

\subsection{Concave budgets and universal viability}\label{sec:profiles}

\subsubsection{A sufficient inequality in two dimensions}

Let $0<p<1$, $s=1+p$, $\beta=s/2$ and $\alpha>0$. Choose $1<c\le 2^{2\alpha}$ and put $\kappa_{\rm v}=\sqrt c$. For $0\le w\le1$ consider the maps
\begin{equation}
 \begin{split}
 L_w(X,Y)&=\left(w^p X+\frac{(1-w)^s}{c(1-wY)},\ wY\right),\\
 R_w(X,Y)&=\left(w X+\frac{(1-w)^s}{c(1-w^p Y)},\ w^p Y\right).
 \end{split}\label{eq:V1}
\end{equation}

\begin{lemma}[Paired budgets]\label{lem:profile}
Suppose a convex set $P\subset[0,1)^2$ contains $(0,0)$, is invariant under coordinate exchange, and both maps in \eqref{eq:V1} send $P$ into itself for all $w\in[0,1]$. Then
\[
 S(n,m)\le 2^{1+\alpha}n^\alpha m^\beta
 \qquad(n\ge1,\ m\ge0).
\]
More precisely, one deterministic labeler, chosen without knowing $m$, keeps its actual sign count below or equal to the displayed right side at every prefix. Minimizing over labelers gives the stated bound on the game value.
\end{lemma}

We use full legal erasure. In the left half of an interval the pluses are \textbf{persistent} in the sense that a request in its right half cannot erase them. The minuses in the left half are \textbf{transient} since the first request in the right half erases all of them. In the right half the roles are reversed. A run consists of consecutive requests in the same half, measured in the order seen by a copy working on the interval. We will open a fresh child at each change of half. The key is to choose different time-dependent bounds for its persistent and transient counts. The length of the run is unknown when those bounds are chosen.

\subsubsection{The abstract update}

A pair $F,G$ of time bounds consists of nonnegative, continuous, nondecreasing, concave functions on $[0,\infty)$ with
\begin{equation}
 F(t)G(t)\ge t^s \quad(t>0).\label{eq:V2}
\end{equation}
Both functions are strictly increasing. Indeed each grows at most linearly for $t\ge1$ by concavity and nonnegativity at zero. Thus both are unbounded by \eqref{eq:V2}, as $s>1$. Equality at two different times for a nondecreasing concave function would make it constant thereafter.

For this pair, start with elapsed time $t=0$ and two persistent counts $x=y=0$. In this auxiliary calculation any real duration $u>0$ is allowed. A step of the first kind has the update
\begin{equation}
 (t,x,y)\longmapsto
 \left(t+u,\ x+\frac{u^s}{c(G(t+u)-y)},\ y\right).\label{eq:V3}
\end{equation}
The second kind exchanges $x,y$ and $F,G$ in the rule. The aim is always to have $x\le F(t)$ and $y\le G(t)$, ensuring positive denominators for any next duration. Steps of the same kind may be repeated.

\begin{lemma}[Abstract updates]\label{lem:invariant}
Under \eqref{eq:V1}, every finite sequence of these updates starting at the origin satisfies the two bounds.
\end{lemma}

First we construct smaller comparison functions for $t>0$ by
\[
 f(t)=t\sup_{v\ge t}\frac{v^p}{G(v)},\qquad
 g(t)=t^s/f(t).
\]
They are positive and finite. Indeed, \eqref{eq:V2} and concavity give $v^p/G(v)\le F(v)/v\le F(t)/t$. Taking $v=t$ in the supremum gives $f(t)\ge t^s/G(t)$. Hence $f\le F$ and $g\le G$. The ratio $f(t)/t$ is nonincreasing, while
\[
 \frac{f(t)}{t^p}=\sup_{k\ge1}\frac{k^p t}{G(kt)}
\]
is nondecreasing because $G(v)/v$ is nonincreasing. The identity $fg=t^s$ gives the same ratio monotonicities for $g$. In particular, for $0<t<t'$ and $w=t/t'$, each of $f(t)/f(t')$ and $g(t)/g(t')$ lies in $[w,w^p]$ and their product is $w^s$.

It suffices to establish the claim for \eqref{eq:V3} using $f,g$ in place of $F,G$. With the same sequence of durations and choices, larger bounding functions only decrease the charges when starting from smaller or equal counts. This comparison follows by induction in \eqref{eq:V3}, including positivity of its denominators. The comparison functions need no concavity for this step.

For the updates with $f,g$, normalize to $X=x/f(t)$, $Y=y/g(t)$ when $t>0$. The first step gives $(1/c,0)$ or its exchange, in $P$ by \eqref{eq:V1} at $w=0$. In a step of the first kind write $t'=t+u$, $w=t/t'$ and $h=g(t)/g(t')$. Then
\begin{equation}
 (X',Y')=\left(\frac{w^s}{h}X+
          \frac{(1-w)^s}{c(1-hY)},\ hY\right).\label{eq:V4}
\end{equation}
At the endpoints $h=w,w^p$ this gives \eqref{eq:V1}. For intermediate $h$, the second coordinate is affine and the first coordinate is convex in $h$, by convexity of the reciprocal on the positive axis.

We may always replace $P$ by its downward closure in the nonnegative quadrant, since \eqref{eq:V1} is coordinatewise nondecreasing in $(X,Y)$ and the closure under coordinatewise decreases of a convex symmetric set is convex and symmetric. This set still lies in $[0,1)^2$. Thus \eqref{eq:V4} is dominated coordinatewise by a convex combination of points of the set and belongs to it. Exchanging coordinates handles the second kind of step. In particular all denominators are positive and the normalized coordinates stay below one. This proves Lemma~\ref{lem:invariant}.

\subsubsection{Allowing concave bounds on entire runs}

Call a state $(t,x,y)\in[0,\infty)^3$ \textbf{viable} for $F,G$ if the two bounds hold now and after every finite sequence of updates \eqref{eq:V3} of either kind, with arbitrary positive durations. Denote this set by $V$. It contains $(0,0,0)$ by Lemma~\ref{lem:invariant}.

\begin{lemma}[Geometry of viability]\label{lem:viability}
The set $V$ is closed and convex. It remains invariant under increases of $t$ and coordinatewise decreases of $x,y$ in the nonnegative orthant.
\end{lemma}

To prove this, let $V_j$ require the bounds for at most $j$ steps. At $j=0$ the assertions follow from continuity, concavity and monotonicity of the functions. Form $V_{j+1}$ by requiring membership in $V_0$ and that every first step enter $V_j$. For fixed $u>0$ the denominator in \eqref{eq:V3} is strictly positive throughout $V_0$, since $G(t+u)>G(t)\ge y$. The update is continuous there. It is nondecreasing in the two input counts, and increasing the elapsed time only reduces the charge. These facts give closedness and the order properties by induction. For convexity, $G(t+u)-y$ is concave in $(t,y)$, so its reciprocal is convex. The updated first count at a mixture of states is therefore at most the mixture of the two updated counts. Time and the other count transform affinely. Convexity and downward closure of $V_j$ give membership. The second kind of step obeys the same argument. Intersection over all $j$ proves the lemma.

For a viable state, prepare for a run of the first kind. For $u\ge0$ define
\begin{equation}
 A(u)=\max\{d\ge0:(t+u,x+d,y)\in V\},
 \qquad B(u)=G(t+u)-y.\label{eq:V5}
\end{equation}
The maximum exists by Lemma~\ref{lem:viability} and the bound $d\le F(t+u)-x$. The set is nonempty since $d=0$ is feasible. Both functions are nonnegative and nondecreasing. The convexity of $V$ makes $A$ concave by mixing maximizing states for different $u$, and $B$ is concave directly. Finite concave functions are continuous in the interior. At zero, the right limit of $A$ is finite by the upper bound, is at least $A(0)$ by monotonicity, and is at most $A(0)$ by closedness of $V$.

For every $u>0$, the single step \eqref{eq:V3} from a viable state enters $V$ by definition, because an arbitrary continuation can be appended. Therefore
\[
 A(u)\ge\frac{u^s}{c B(u)}.
\]
Consequently $\kappa_{\rm v} A,\kappa_{\rm v} B$ satisfy \textbf{all} requirements in \eqref{eq:V2}. The same two functions work for every duration of this run. The maximum in \eqref{eq:V5} allows the active bound to be concave even though the particular charge in \eqref{eq:V3} need not be concave in $u$.

\subsubsection{Realizing the bounds with legal signs}

We prove by induction on a dyadic size $n$ that for \textbf{any} pair \eqref{eq:V2} a copy working on $n$ ordered cells can keep its surviving plus and minus counts, after $t$ local requests, at most
\begin{equation}
 n^\alpha F(t),\qquad n^\alpha G(t),\label{eq:V6}
\end{equation}
respectively. Count only signs originating from the copy and its descendants. Requests seen by the copy must be at empty physical cells. Any outside erasures or extra occupied cells only decrease its counts or restrict the available requests. A singleton chooses a sign with the larger of $F(1),G(1)$, which is at least one by \eqref{eq:V2}, and always uses that sign. At most one survives, so the assertion holds.

For the induction step use counts in units $n^\alpha$. At the start of each run let $t$ be the number of earlier requests and $x,y$ the surviving persistent plus count in the left half and persistent minus count in the right half in these units. Initially the state is viable. Suppose the next request is in the left half. Begin a fresh child there with bounds $\kappa_{\rm v} A,\kappa_{\rm v} B$ from \eqref{eq:V5}, using the same child until the half changes. The first request of the run erases every old transient plus in the right half. Any old transient minus in the left half was already erased by the preceding right run, or there was no preceding run. Thus after any positive number $u$ of requests in the run, pre-existing signs can contribute at most $x,y$ respectively. By \eqref{eq:V6} for the child and $\kappa_{\rm v}\le 2^\alpha$, its own normalized plus count is at most $A(u)$ and its own normalized minus count is at most $B(u)$. Hence the total counts satisfy
\[
 x+A(u)\le F(t+u),\qquad y+B(u)=G(t+u).
\]
The new persistent counts are bounded by $x+A(u),y$, which give a viable state at time $t+u$ by \eqref{eq:V5}. Decreases preserve viability. The argument for a right run exchanges the roles of the signs, bounds and halves. This proves the induction at every prefix, including one at which the pointer stops.

All erasures occur through the full legal erasure rule on the physical board before writing the requested sign. Retiring a child does not erase any sign. Even a child sharing its interval with older signs can accept every request routed to it, since the requested physical cell is empty. The rule uses only elapsed time and observed counts. The definition via $V$ is an existence argument with no efficiency guarantee.

Finally take $F(t)=G(t)=t^\beta$ and pad the board to the next power of two, strictly less than $2n$. Each sign count satisfies \eqref{eq:V6}. Their sum gives Lemma~\ref{lem:profile}, and the case of no requests is immediate.

\subsubsection{Polygonal tests}

A useful choice of $P$ is the intersection of the nonnegative quadrant with finitely many half-planes $a X+b Y\le d$ with nonnegative coefficients, including each exchanged constraint. For fixed $w$, both left sides after \eqref{eq:V1} are convex in $(X,Y)$ by the reciprocal formula. Thus it suffices to test all vertices of $P$.

For rational $p=k/l$ with $0<k<l$ put $w=r^l$ and let $q$ be either $l$ or $k$. For each vertex and half-plane the test is precisely
\begin{equation}
 \big[c(1-Yr^q)(d-aX r^{l+k-q}-bY r^q)\big]^l
       -a^l(1-r^l)^{l+k}\ge0\qquad(0\le r\le1).\label{eq:V7}
\end{equation}
Indeed $1-Yr^q>0$ and the remaining bracket is nonnegative since $aX+bY\le d$. Clearing denominators and raising to the $l$th power preserves the comparison. This gives a finite list of univariate polynomial inequalities with rational coefficients whenever the polygon and $c$ are rational.

\subsection{Tracking the derivative of a budget}\label{sec:polygons}

We sharpen the paired-profile theorem in Appendix~\ref{sec:profiles} by allowing the polygon in its Lemma~\ref{lem:invariant} to vary with the logarithmic derivative of a concave comparison function.

\begin{lemma}[Derivative-dependent bound]\label{lem:poly}
With $\alpha=17/500$ and $\beta=6/7$,
\[
 S(n,m)\le 2^{1+\alpha} n^\alpha m^\beta
 \qquad (n\ge1,\ m\ge0).
\]
Consequently $b(a)\le 17/500+(6/7)a$ for every $a\ge0$, $b(1)\le3119/3500$, and
\[
 E\le\frac{2\beta}{2\beta+1-\alpha}=\frac{2000}{3127}.
\]
\end{lemma}
For the last inequality the quotient $(1+\alpha+\beta a)/(2+a)$ increases since $2\beta>1+\alpha$. Intersect it with the decreasing board bound $2/(2+a)$ at $a=(1-\alpha)/\beta$.

\subsubsection{An exact product of concave functions}

Use $p=5/7$, $s=1+p=2\beta$, $c=4193/4000$ in the paired-profile proof. Its Lemma~\ref{lem:viability} and dyadic induction use only the conclusion of Lemma~\ref{lem:invariant}. We prove that conclusion here for these parameters without assuming the fixed polygon condition. In fact the following comparison works for any $0<p<1$.

Given any pair $F,G$ in \eqref{eq:V2} there, we claim that there exist positive concave $f,g$ on $(0,\infty)$ satisfying
\[
 f\le F,\quad g\le G,\quad f(t)g(t)=t^{1+p}.
\]
Define $f_0(t)=t^{1+p}/G(t)$ and let $f(t)$ be the supremum of $\sum_i\lambda_i f_0(t_i)$ over finite convex combinations with $t_i>0$ and $\sum_i\lambda_i t_i=t$. This supremum lies between $f_0$ and $F$, using $f_0\le F$ and concavity of $F$. Mixing combinations proves concavity. Since any concave majorant of $f_0$ dominates all those averages, $f$ is its least concave majorant. Also, $f_0(t)/t^p=t/G(t)$ is nondecreasing. Scaling each $t_i$ by the same factor $k\ge1$ in the supremum gives $f(kt)\ge k^p f(t)$. Positivity and concavity on $(0,\infty)$ give $f(kt)\le k f(t)$ by applying concavity between a point tending to zero and $kt$.

Put $g=t^{1+p}/f$. We have $g\le G$, with equality on the contact set $\{t:f(t)=f_0(t)\}$. On its complement, $f$ is locally affine. Indeed at any point of strict gap one can choose a small closed interval around it on which the chord of $f$ lies above $f_0$, by continuity. Replacing $f$ by this chord on that interval preserves concavity, by the ordering of secant slopes. Minimality forces agreement with the chord. Thus $f$ is affine on each component of the complement. There $q=tf'(t)/f(t)$ is in $[p,1]$ by the scaling bounds, and
\[
 \frac{t^2 g''(t)}{g(t)}=s(s-1)-2sq+2q^2\le0.
\]
Indeed this convex quadratic has value $-p(1-p)$ at both endpoints. Hence $g$ is concave on each component. For any chord joining two points of $g$, the chord lies below $G$ and therefore below $g$ at all intervening contact points. Between contacts, or between an endpoint of the chord and a contact, concavity on the component and continuity give the same conclusion. This also covers an interval with no contact. Thus $g$ is concave everywhere on $(0,\infty)$.

Both $f$ and $g$ are differentiable there. Their one-sided derivatives exist at every interior point and each can only jump downwards. The difference of the left and right derivatives of $fg$ is the sum of the two downward jumps weighted by $g$ and $f$, both positive. Since $fg=t^s$ is differentiable, both jumps vanish.

\subsubsection{Transition information}

Write $\delta=1-p=2/7$ and define the parameter
\[
 \vartheta(t)=\frac{t f'(t)/f(t)-p}{\delta}\in[0,1].
\]
Here $\vartheta$ denotes a parameter of the sign-game proof. Swapping $f,g$ replaces $\vartheta$ by $1-\vartheta$, by logarithmic differentiation of the product. At two times $0<t<t'$ abbreviate $\vartheta=\vartheta(t)$, $\vartheta'=\vartheta(t')$, $w=t/t'$, $z=1-w$, $h=g(t)/g(t')$ and $j=f(t)/f(t')=w^s/h$. Concavity bounds the new value by the old tangent line. Applied to $g$ and $f$ this gives
\begin{equation}
 \frac{w}{1-\delta z \vartheta}\le h\le w^p(1-\delta z(1-\vartheta)).\label{eq:V8}
\end{equation}
For example, $g(t')\le g(t)+(t'-t)g'(t)$ with $t g'(t)/g(t)=1-\delta \vartheta$ gives the lower bound. The upper follows by exchanging the functions.

Concavity at the \emph{later} time yields the additional constraint
\begin{equation}
 \frac{h-w}{\delta z}\le \vartheta'\le 1-\frac{j-w}{\delta z}.\label{eq:V9}
\end{equation}
Indeed the tangent bound $f(t)\le f(t')-(t'-t) f'(t')$ gives
$j\le 1-z(p+\delta \vartheta')=w+\delta z(1-\vartheta')$. Applying it to $g$ gives $h\le w+\delta z \vartheta'$.

As in the proof of Lemma~\ref{lem:invariant} of the paired-profile theorem, it suffices to control the abstract steps using these smaller $f,g$. Their exact product gives the normalized update
\begin{equation}
 (X',Y')=\left(jX+\frac{z^s}{c(1-hY)},\ hY\right).\label{eq:V10}
\end{equation}
Every actual transition satisfies \eqref{eq:V8}--\eqref{eq:V9}, even though arbitrary choices of endpoints need not be jointly realizable.

\subsubsection{Piecewise affine polygons}

Set $N=15$, $S_0=10^{10}$. Use the following two ordered integer lists, the first indexed from $0$ through $30$ and the second from $0$ through $15$.

\begingroup\footnotesize\begin{verbatim}
v
9999404453 10021482951 10050489494 10097176361 10170994232 10287407697
10452723959 10666008569 10937194969 11256931357 11617656351 12014839725
12478357110 12969383529 13460409979 13951436457 13512367199 13128350664
12762638243 12416199630 12095032948 11793469057 11511742444 11250510110
11009761929 10789817953 10590582215 10413284152 10256545918 10118720149
9999400220

u
9999406336 10151741025 10306696488 10466923471 10637177363 10822833390
11026544915 11251785996 11511742444 11793469057 12095032948 12416199630
12762638243 13130328282 13528311373 13951440457
\end{verbatim}\endgroup

For $0\le i\le N$ set $(a_i,b_i)=(N,i)$. For $N<i\le2N$ use $(a_i,b_i)=(2N-i,N)$. Define
\[
 d_i^0=N v_i,\qquad d_i^m=N u_{\min(i,2N-i)},\qquad d_i^1=N v_{2N-i}.
\]
The function $\Phi_i(\vartheta)$ interpolates these three values linearly at knots $0,1/2,1$. The polygon $P_\vartheta$ in the nonnegative quadrant has inequalities
\[
 a_i X+b_i Y\le \Phi_i(\vartheta)/S_0 \qquad(0\le i\le 2N).
\]
Each polygon lies in $[0,1)^2$ by the two axis bounds. Exchanging coordinates takes $P_\vartheta$ to $P_{1-\vartheta}$. Both $(1/c,0)$ and $(0,1/c)$ lie in every $P_\vartheta$ since all three knot values are at least $N S_0/c$.

Use scaled coordinates $x=S_0 X$, $y=S_0 Y$. Besides the origin, list the initial axis vertex $(\Phi_0(\vartheta)/N,0)$, the intersections of consecutive constraint lines in order, and the final axis vertex $(0,\Phi_{2N}(\vartheta)/N)$. The checker verifies integrality and feasibility of all these scaled points at $\vartheta=0$ and $1/2$. At $\vartheta=1$ the list is obtained from that at $0$ by reversing the order and exchanging coordinates. Every listed intersection at intermediate $\vartheta$ is affine between the corresponding points on the two neighboring knots and remains feasible. The list suffices since any direction lies in the cone spanned by two consecutive outward normals, including the two nonnegativity constraints in cyclic order. The associated intersection maximizes that linear functional on the polygon. Thus the convex hull of the listed vertices and origin gives the polygon.

We verify $2d_i^m\ge d_i^0+d_i^1$ for all $i$. Thus $\Phi_i(\vartheta')$ is the minimum of the two affine functions $(1-\vartheta')e+\vartheta' k$ with
\[
 (e,k)=(d_i^0,2d_i^m-d_i^0),\qquad
 (e,k)=(2d_i^m-d_i^1,d_i^1).
\]
Check both functions. For each put $\Delta=k-e$ and consider the violation
\[
 a_i X'+b_iY'-\frac{e+\Delta \vartheta'}{S_0}
\]
under \eqref{eq:V10}. For an upper bound, replace $\vartheta'$ by $(h-w)/(\delta z)$ if $\Delta\ge0$ and by $1-(j-w)/(\delta z)$ otherwise, using \eqref{eq:V9}. Extrapolating either affine function in this argument is valid because the bound on each violation is one-sided.

For fixed $\vartheta,w,X,Y$ with $0<w<1$, it suffices to test both endpoints of \eqref{eq:V8}. Indeed if $\Delta\ge0$, the bound on the violation is convex in $h$ by convexity of both reciprocals and affinity of the subtracted term in $h$. If $\Delta<0$, express the bound instead in $j$, with $h=w^s/j$. The terms $hY$ and $1/(1-hY)=1+w^sY/(j-w^sY)$ are convex in $j$ and all other terms affine. The denominators are positive throughout \eqref{eq:V8} since $h\le w^p<1$. The endpoints for $j$ are precisely those from the endpoints for $h$. At fixed $h$ the violation is convex and nondecreasing in $(X,Y)$, so testing the listed vertices suffices. The origin is dominated by an axis vertex.

The polynomial checks below establish these inclusions. Coordinate exchange gives the other kind of step. Starting at either possible first normalized state and using \eqref{eq:V8}--\eqref{eq:V10} on every subsequent step proves Lemma~\ref{lem:invariant} for these parameters. Applying the convex viability argument and dyadic induction in Appendix~\ref{sec:profiles} proves Lemma~\ref{lem:poly}.

\subsubsection{Exact bivariate certificate}

The integer verifier for the derivative-dependent polygons uses integer arithmetic and checks $1<c<2^{2\alpha}$ by raising both sides to the denominator of $2\alpha$. Set $w=r^7$, $z=1-r^7$, $\vartheta=(l+R)/2$ with $l\in\{0,1\}$ and $0\le r,R\le1$. Writing $h=H/L$, $j=M/L$ gives these substitutions.

\begin{center}\small\setlength{\tabcolsep}{4pt}\begin{tabular}{lrrrr}\toprule
Endpoint & $K$ & $L$ & $H$ & $M$ \\
\midrule
Lower & $7-z(l+R)$ & $7K$ & $49w$ & $r^5 K^2$ \\
Upper & $7-z(2-l-R)$ & $7K$ & $r^5 K^2$ & $49w$ \\
\bottomrule\end{tabular}\end{center}

For each scaled vertex $(x,y)$, each target constraint and each of its two affine functions, put $J=H$ when $\Delta\ge0$ and $J=M$ otherwise. Define
\[
 A=z\left[\min(e,k)L-a_i M x-b_i H y\right]
         +\tfrac72|\Delta|(J-wL),\qquad B=S_0L-H y.
\]
The quantity $A$ is $zL$ times the difference between the chosen right-side numerator $e+\Delta \vartheta'$ at the bound from \eqref{eq:V9} and $a_i j x+b_i h y$. Here $B>0$ as $h\le1$ and $y<S_0$. Write $c=c_n/c_d$. Clearing denominators, it suffices to verify
\[
 P=c_n B A \ \ge\ a_i Q z^{5/7},
 \qquad Q=c_d S_0^2 L^2 z^2.
\]
In fact $1-hY=B/(S_0L)$ and the added term in \eqref{eq:V10} uses $z^{1+5/7}$, with an extra $z$ already in $A$. Only $0<w<1$ is needed since initial states were checked directly and durations are strictly positive.

On each tested rectangle in $(r,R)$ choose an integer $t$ between $1$ and $b_*=2^{20}$. By concavity, the tangent at $(t/b_*)^7$ yields
\[
 z^{5/7}\le \frac{2t^7+5b_*^7 z}{7t^2 b_*^5}.
\]
The verifier uses the least positive $t$ with $(t/b_*)^7\ge 1-r_*^7$ for the midpoint $r_*$ of the current $r$ interval. As $Q\ge0$, it suffices to certify that
\[
 7t^2 b_*^5 P - a_i(2t^7 Q +5 b_*^7 Qz)\ge0
\]
on the rectangle. The checker stores the three polynomials $P,Q,Qz$ separately to allow a fresh tangent on each subrectangle. The degrees are at most $45$ in $r$ and $6$ in $R$ since $H,M$ have degrees at most $(19,2)$, $x,y$ at most $(0,1)$, and $A$ at most $(26,3)$.

For a polynomial $P(u)$ of degree at most $d$, form its homogeneous polynomial $(X+Y)^d P(X/(X+Y))$. Coefficient $i$ of $P$ contributes to coefficient $j\ge i$ of $X^jY^{d-j}$ by multiplication by $\binom{d-i}{j-i}$. Apply this independently to the two variables. Nonnegative coefficients prove nonnegativity on the square. If the test is inconclusive, split one interval at its midpoint by substituting $(X,X+2Y)$ on the left and $(2X+Y,Y)$ on the right. In the first case the weight for $i\le j$ is $2^{d-j}\binom{d-i}{j-i}$, and the second case reverses both indices. These operations preserve the sign question on the corresponding halves. The checker requires successful tests on both children and fails if it cannot establish all inequalities within the depth limit. All matrices use Python integers through NumPy object arrays.

The exact run checks 7,936 inequalities. The count covers two source intervals, two choices of $h$, 32 nonzero listed vertices, 31 target constraints and two affine extensions. It accepts 18,974 rectangles with maximum subdivision depth 25.

\subsection{A second bound for intermediate budgets}\label{sec:interpolation}

We sharpen the paired-profile theorem in Appendix~\ref{sec:profiles} by allowing the polygon in its Lemma~\ref{lem:invariant} to vary with the logarithmic derivative of a concave comparison function.

\begin{lemma}[Interpolated bound]\label{lem:second}
With $\alpha=99/5000$ and $\beta=7/8$,
\[
 S(n,m)\le 2^{1+\alpha} n^\alpha m^\beta
 \qquad (n\ge1,\ m\ge0).
\]
Consequently $b(a)\le 99/5000+(7/8)a$ for every $a\ge0$, $b(1)\le2237/2500$, and
\[
 E\le\frac{2\beta}{2\beta+1-\alpha}=\frac{8750}{13651}.
\]
\end{lemma}
For the last inequality the quotient $(1+\alpha+\beta a)/(2+a)$ increases since $2\beta>1+\alpha$. Intersect it with the decreasing board bound $2/(2+a)$ at $a=(1-\alpha)/\beta$.

\subsubsection{Parameters}

Apply the transition inequalities of the derivative proof in Appendix~\ref{sec:polygons} with $p=3/4$, $s=7/4$, $\delta=1/4$ and $c=5139/5000$. Those sections prove \eqref{eq:V8}--\eqref{eq:V10} there for all $0<p<1$. We retain their notation, including $\vartheta$ for the derivative parameter. The polygon now varies affinely over the whole parameter interval.

\subsubsection{Explicit family of polygons}

Set $N=8$, $S_0=10^{10}$, and take the following ordered integer vector indexed from $0$ through $16$.

\begingroup\footnotesize\begin{verbatim}
9998314676 10047433749 10120728611 10286217453 10589723975 11341416148
12178752390 13016088653 13960540733 13334122811 12762633597 12236640704
11761171256 11285701829 10847165242 10421797398 9998314676
\end{verbatim}\endgroup

Call these entries $v_i$. For $0\le i\le8$ set $(a_i,b_i)=(8,i)$. For $9\le i\le16$ set $(a_i,b_i)=(16-i,8)$. Write $d_i=8v_i$ and
\[
 \Phi_i(\vartheta)=(1-\vartheta)d_i+\vartheta d_{16-i}.
\]
The polygon $P_\vartheta$ in the nonnegative quadrant has inequalities
\[
 a_i X+b_iY\le \Phi_i(\vartheta)/S_0 \qquad(0\le i\le16).
\]
Each lies in $[0,1)^2$ by the two axis bounds. Exchanging coordinates takes $P_\vartheta$ to $P_{1-\vartheta}$. Both $(1/c,0)$ and $(0,1/c)$ lie in every $P_\vartheta$ since $\min_i d_i\ge8 S_0/c$.

Use scaled coordinates $x=S_0 X$, $y=S_0Y$ to enumerate vertices. Besides the origin, start with $(v_0,0)$, list the intersections of consecutive constraint lines in order, and end with $(0,v_{16})$. The checker verifies integrality and feasibility of these scaled points at $\vartheta=0$. At $\vartheta=1$ the list is obtained by reversing the order and exchanging coordinates. Every listed intersection at intermediate $\vartheta$ is the affine interpolation between the corresponding endpoint points. It remains feasible by linearity. This list suffices, since successive outward normals are in angular order and every neighboring pair intersects feasibly. More explicitly, any direction lies in the cone spanned by two consecutive outward normals, including the two nonnegativity constraints in cyclic order. The listed intersection maximizes that linear functional on the polygon. Thus its convex hull together with the other listed points and the origin is the polygon.

To check that \eqref{eq:V10} maps $P_\vartheta$ into $P_{\vartheta'}$, for each target constraint $aX'+bY'\le \Phi_i(\vartheta')/S_0$ use the smaller right side at the two bounds in \eqref{eq:V9}. Precisely, if $\Delta=d_{16-i}-d_i\ge0$ subtract the right side using $(h-w)/(\delta z)$, and if $\Delta<0$ use $1-(j-w)/(\delta z)$. This bounds the violation from above for any actual transition.

In either case it suffices to check the two endpoints of \eqref{eq:V8}. To see this for $0<w<1$, regard the violation as a function of $h$, with $j=w^s/h$. If $\Delta\ge0$ it is convex by convexity of both reciprocals and affinity of the subtracted term in $h$. If $\Delta<0$ its nonconstant terms are
\[
 \left(aX-\frac{|\Delta|}{S_0\delta z}\right)\frac{w^s}{h}
     + b hY+ \frac{a z^s}{c(1-hY)}.
\]
With a nonnegative first coefficient this is convex. Otherwise each term is nondecreasing. Throughout \eqref{eq:V8}, $h\le w^p<1$. At fixed $h$ the violation is convex and nondecreasing in $(X,Y)$, so testing the listed vertices suffices. The origin is dominated by an axis vertex.

The polynomial checks below establish these inclusions. Coordinate exchange gives the other kind of step. Starting at either possible first normalized state and using \eqref{eq:V8}--\eqref{eq:V10} on every subsequent step proves Lemma~\ref{lem:invariant} for this pair of parameters. The abstract state remains within its bounds after every finite sequence. Applying the convex viability argument and dyadic induction in Appendix~\ref{sec:profiles} now proves Lemma~\ref{lem:second}.

\subsubsection{Exact certificate for the two real variables}

The verifier for this second family uses integer arithmetic and checks $1<c<2^{2\alpha}$ by raising both sides to the denominator of $2\alpha$. Put $w=r^4$ and $z=1-r^4$. Write $h=H/L$, $j=M/L$. The two endpoint substitutions are as follows.

\begin{center}\small\setlength{\tabcolsep}{4pt}\begin{tabular}{lrrrr}\toprule
Endpoint & $K$ & $L$ & $H$ & $M$ \\
\midrule
Lower & $4-z \vartheta$ & $4K$ & $16r^4$ & $r^3 K^2$ \\
Upper & $4-z(1-\vartheta)$ & $4K$ & $r^3 K^2$ & $16r^4$ \\
\bottomrule\end{tabular}\end{center}

For each scaled vertex $(x(\vartheta),y(\vartheta))$ and each target constraint put $J=H$ when $\Delta\ge0$ and $J=M$ otherwise. Define
\[
 A=z\left[\min(d_i,d_{16-i})L-a_iMx(\vartheta)-b_iHy(\vartheta)\right]
         +4|\Delta|(J-wL),\qquad B=S_0L-Hy(\vartheta).
\]
The quantity $A$ is $zL$ times the difference between the chosen right-side numerator $\Phi_i$ and $a_i j x(\vartheta)+b_i h y(\vartheta)$. Here $B>0$ as $h\le1$ and $y(\vartheta)<S_0$. Write $c=c_n/c_d$. The checker verifies $A\ge0$ and, when $a_i>0$,
\[
 (c_n BA)^4-(a_i c_d S_0^2 L^2)^4 z^{11}\ge0
 \qquad(0\le r,\vartheta\le1).
\]
These checks give the desired constraint for $0<w<1$ after clearing denominators and taking fourth powers. The exponent $11$ is $4(1+7/4)$ because $A$ includes the extra factor $z$. Initial states were checked directly and only strictly positive durations are used.

For a polynomial $P(u)$ of degree at most $d$, form its homogeneous polynomial $(X+Y)^d P(X/(X+Y))$. Coefficient $i$ of $P$ contributes to coefficient $j\ge i$ of $X^jY^{d-j}$ by multiplication by $\binom{d-i}{j-i}$. Apply this independently to the two variables. Nonnegative coefficients prove nonnegativity on the square. If the test is inconclusive, split one interval at its midpoint by substituting $(X,X+2Y)$ on the left and $(2X+Y,Y)$ on the right. In the first case the weight for $i\le j$ is $2^{d-j}\binom{d-i}{j-i}$, and the second case reverses both indices. These operations preserve the sign question on the corresponding halves. The checker requires successful tests on both children and fails at any negative corner or exhausted depth. All matrices use Python integers through NumPy object arrays.

\subsection{Saturation of the board}\label{sec:saturation}
For completeness we give the part of Chen's zigzag argument~\cite[Theorem 16]{chen} needed to show $b(2)=1$. It suffices to consider full erasure. Indeed, the value with $h$ moves left is increasing under inclusion of signed boards, by induction on $h$. A request on the smaller board that is also legal on the larger one can copy the larger board's minimizing answer and its erasures restricted to the smaller board. If the cell is already occupied on the larger board, copy its existing sign without erasing, and use monotonicity in the move budget. The stop option respects inclusion as well. Full erasure thus minimizes the continuation for either answer.

Use $2k+1$ cells. Begin at the center and after a plus go to the nearest empty cell on the right, after a minus to the nearest empty one on the left. Stop at $k+1$ signs. Just after erasing but before writing, index the $a$ pluses from the left and the $b$ minuses from the right. Mark each sign at birth by the number of opposite signs, calling the marks $\beta_i,\alpha_j$, respectively. The requested position and occupied positions are
\[
 x=k+1+a-b,\qquad p_i=k+i-\beta_i,\qquad q_j=k+2-j+\alpha_j.
\]
These identities start at the center. A plus followed by a jump over $\sigma$ minuses changes the counts to $a+1,b-\sigma$ and the position to $x+1+\sigma$, preserving the identities. There is an empty cell to the right whenever play must continue, since $2k+1-x-b=k-a\ge1$. The minus case follows by reflection. The marks decrease weakly with rank and satisfy $\beta_i\ge b$, $\alpha_j\ge a$ by the position formulas. Exactly the final minuses with $\alpha_j=a$ are jumped over after a plus.

Count lattice points in the union of the columns of heights $\beta_i$ and rows of lengths $\alpha_j$, starting indices at one. A plus adds column $a+1$ of height $b$. Removed rows have length $a$ and are already covered by the old columns. The retained rows cover the new column except at the removed row indices. The area therefore increases by exactly the number erased, also after reflection. Every point has coordinate sum at most $k$ by the stopping rule at birth. At most $k(k-1)/2$ erasures are possible, so $k(k+1)/2+1$ requests suffice. Ignoring one cell on even boards proves $S(n,n^2)\ge\lceil n/2\rceil$.

\subsection{The two envelopes}\label{sec:envelope}

Every decimal used to define the bounds is an exact rational.

\subsubsection{Lower envelope from finite data}

Read each pair $(x,y)$ in the next table in units of $10^{-12}$. The tree construction in Appendix~\ref{sec:posterior} and the interval calculation give $R/N\le x$ and $L/N\ge y$ in those units. Thus $b(x)\ge y$ by monotonicity. Moving a knot to the right is important when quoting an upper endpoint of its abscissa.

\begin{center}\small\setlength{\tabcolsep}{4pt}\begin{tabular}{lrr}\toprule
Data & $10^{12}x$ & $10^{12}y$ \\
\midrule
p01 & 11040995949 & 10076295689 \\
p02 & 54794916453 & 47868235852 \\
p03 & 209405787264 & 174641372765 \\
p04 & 273448731362 & 225017551045 \\
p05 & 368727663073 & 296994342541 \\
p06 & 449238949170 & 356608039982 \\
p07 & 552403338718 & 429626281247 \\
p08 & 576628730367 & 446689800778 \\
p09 & 612209086721 & 471093859505 \\
p10 & 698702701071 & 529088149401 \\
Calibration & 874397989924 & 641703277038 \\
Left & 999757541228 & 709152911515 \\
Right & 1000333017856 & 709440360908 \\
p11 & 1247053373485 & 796694583272 \\
\bottomrule\end{tabular}\end{center}

Add $(0,0)$ and $(2,1)$ in ordinary units. Indeed $S(n,1)=1$, and the zigzag argument of Appendix~\ref{sec:saturation} gives $\lceil n/2\rceil$ signs for $n=2k+1,2k+2$ at budget at least $k(k+1)/2+1$, in particular at $m=n^2$. This gives $b(2)=1$ and hence $b(a)=1$ for $a\ge2$. For $0\le a\le2$ let $b_L(a)$ be the largest interpolation among all pairs of the resulting points bracketing $a$. Each interpolation is a lower bound by concavity. Set $b_L=1$ thereafter.

\subsubsection{Upper envelope}

Let $b_{\rm via}(a)$ be the minimum of $a$, $1$ and every $\alpha+\beta a$ in the following table.

\begin{center}\small\setlength{\tabcolsep}{4pt}\begin{tabular}{lrr}\toprule
$\alpha$ & $\beta$ & Proof \\
\midrule
$17/500$ & $6/7$ & Derivative-dependent polygons in Appendix~\ref{sec:polygons} \\
$99/5000$ & $7/8$ & One interpolation interval in Appendix~\ref{sec:interpolation} \\
$.0099$ & $9/10$ & $k=5$ below \\
$.0035$ & $11/12$ & $k=6$ \\
$.00136$ & $13/14$ & $k=7$ \\
$.00056$ & $15/16$ & $k=8$ \\
$.000105$ & $19/20$ & $k=10$ \\
$.000021$ & $23/24$ & $k=12$ \\
$.00000096$ & $31/32$ & $k=16$ \\
\bottomrule\end{tabular}\end{center}

Here is the full certificate for the last seven lines. The family of rational support tables has rows $[k,\alpha,c,v]$ with $p=(k-1)/k$ and $\beta=(1+p)/2$. In the nonnegative quadrant impose $X+(i/8)Y\le v_i/10^{12}$ for $0\le i\le8$ and the reflected constraints. This gives the polygon for \eqref{eq:V1} of the profile theorem in Appendix~\ref{sec:profiles}. The verifier for the seven polygons verifies $1<c<2^{2\alpha}$ by interval logarithms. It enumerates both axis endpoints and all intersections of consecutive lines, checking all inequalities at each and that both coordinates are below one. For example, on the first side in scaled units, $y=8(v_{i+1}-v_i)$ and $x=v_i-iy/8$. Each direction in the nonnegative quadrant is a nonnegative combination of two adjacent normals and is maximized at the corresponding feasible point. Directions with a negative coefficient are maximized on an axis. The origin is dominated. Convexity in the starting point reduces each map to these vertices.

Use $z=1-w$, $(j,h)=(w^p,w)$ or $(w,w^p)$. For each vertex and plane $rX+sY\le d$, prove
\[
 c(d-rXj-sYh)(1-Yh)\ \ge\ r z z^p,\qquad 0\le w\le1 .
\]
The factor $1-Yh$ is positive. On each dyadic interval of $w$ use the tangent upper bound $t^p(1+p(x/t-1))$ for $x^p$, both for $x=w$ and $x=z$. Choose $t$ at the midpoint of the corresponding interval in $x$, except that $t=1$ on an interval ending at one. The multiplier is nonnegative. For $t=n/d'$ find the smallest integer $g$ with $g^k(d')^{k-1}\ge10^{125k}n^{k-1}$ and check its predecessor. This gives an upper endpoint for $t^p$ in units $10^{-125}$. Round the resulting tangent values upward at each endpoint in the same units and interpolate. The affine bounds on the two powers give affine lower bounds on the two left factors and an affine upper bound on $z^p$.

Let $A_i,H_i,\Upsilon_i,Z_i$ be the respective endpoint values of the two lower factors, upper power and exact $z$, $i=0,1$. Check $A_i,H_i\ge0$, $c A_i H_i\ge r Z_i \Upsilon_i$ and
\[
 c(A_0H_1+A_1H_0)\ge r(Z_0\Upsilon_1+Z_1\Upsilon_0).
\]
These are exactly the sufficient coefficient comparisons on expanding the products in the two nonnegative interpolation weights. Subdivide until certified, rejecting unresolved panels at the depth limit. Thus each row proves an anytime product bound and hence its stated shape inequality. The sparse asymptotic result in Appendix~\ref{sec:sparse} extends beyond any fixed finite table.

\paragraph{Combining the bounds.}
The first line in the table meets the board bound at $1127/1000$, giving $b(1)\le3119/3500$ and the independent ceiling $2000/3127$. Applying Lemma~\ref{lem:forecast} with this pair gives the existential rate $O(T^{7000/10881}\log^{3881/10881}(2T))$. The infinite viability test supplies no polynomial algorithm.

Write $\ell_S(a)=99/5000+7a/8$ and $\ell_R(a)=47/1750+6a/7$. The pointwise upper envelope in Theorem~\ref{thm:interval} is $b_U(a)=\min\{b_{\rm via}(a),\ell_R(a)\}$. The two lines satisfy
\[
 \ell_S(a)-\ell_R(a)=\frac{1}{56}\left(a-\frac{247}{625}\right).
\]
Thus their minimum takes $\ell_S$ below $247/625=0.3952$ and $\ell_R$ from that point onward. Other sparse lines still matter. At the crossing, both lines equal $0.3656$, while $0.0099+9a/10$ equals $0.36558$. This last line meets $\ell_R$ at $a=1187/3000$ with common value $183/500$. All other lines are at least this large there and have slope at least $6/7$, apart from the board cap. Hence $b_U$ takes $\ell_R$ from $1187/3000$ to $1703/1500$, then takes the cap $1$.

In particular $0.7092740191<b(1)\le221/250=0.884$. The ratio for $\ell_R$ increases up to the cap, where it attains $3000/4703$. Together with the calibration knot this gives $0.5711468219<E\le3000/4703\approx0.637891$. Figure~\ref{fig:bounds} shows both envelopes.

\subsection{Limits of universal viability}\label{sec:obstructions}

Consider \textbf{all} triples $(p,c,\alpha)$ satisfying the invariant-set hypothesis \eqref{eq:V1} of the paired-profile theorem in Appendix~\ref{sec:profiles}, with $0<p<1$, $1<c\le 2^{2\alpha}$ and $\beta=(1+p)/2$. Define the best pointwise bound from this test together with the time and board bounds by
\[
 B(a)=\min\{a,1,\inf(\alpha+\beta a)\}.
\]
The infimum runs over those triples. This section studies $B$, a pointwise upper bound for the actual exponent $b$. The following conclusions are limitations of a sufficient condition. They imply no lower bound on $b$.

\subsubsection{Exact sparse correction for the criterion}

Put $e=1-p$. The origin first reaches $(1/c,0)$ at $w=0$. After exchanging coordinates, the $R_w$ update has first coordinate
\[
 \frac{(1-w)^{2-e}}{c-w^{1-e}}<1.
\]
Thus for \textbf{every} $0<w<1$ we require $c>(1-w)^{2-e}+w^{1-e}$. Substituting $w=2^{-1/e}$ and bounding the first term by its tangent at zero gives
\[
 c>1+e\,2^{-1/e},\qquad
 \alpha>\frac{e\,2^{-1/e}}{4\log 2}.
\]
Here $\log(1+x)\ge x/2$ for $0\le x\le1$. When $a$ is small and the line gives a positive deficit $ae/2-\alpha$, we must have $2^{-1/e}<2a\log 2$. Hence
\[
 0\le a-B(a)\le\frac{a\log 2}{2\log(1/(2a\log 2))}.
\]
The polygon family in Appendix~\ref{sec:sparse} is admissible for this same test. Its estimate $a-B(a)\ge ae/2-\alpha$ with the choice of $e$ there gives the reverse asymptotic inequality. In particular
\[
 \lim_{a\downarrow0}\frac{(a-B(a))\log(1/a)}a=\frac{\log 2}{2}.
\]

This is half the exact value for $b$ proved by the weighted list argument in Appendix~\ref{sec:deficit}.

\subsubsection{Two finite obstructions}

We also have
\[
 B(1)\ge .9037355,\qquad
 \sup_{a\ge0}\frac{1+B(a)}{2+a}\ge .6432394.
\]
Both hold for arbitrary admissible invariant sets. Only the origin, exchange of coordinates, and specific updates are needed.

Use $(a,h)=(1,.9037355)$ or $(2/.6432394-2,1)$. Suppose a triple gives $\alpha+\beta a\le h$. Then $1/c\ge \rho_{\rm obs}(p):=2^{a(1+p)-2h}$. Start at $(X,Y)=(\rho_{\rm obs}(p),0)$ and repeatedly exchange coordinates and apply $R_w$ with $1/c$ replaced by $\rho_{\rm obs}(p)$. In other words update by
\[
 \xi_{\rm obs}=w^p X,\qquad J=\frac{\rho_{\rm obs}(p)(1-w)^{1+p}}{1-\xi_{\rm obs}},
 \qquad (X,Y)\gets (wY+J,\xi_{\rm obs}).
\]
As long as all coordinates stay below one, the true sequence with $1/c$ in place of $\rho_{\rm obs}(p)$ dominates the test sequence by monotonicity, including at initialization. Under the supposition, the true sequence belongs to the invariant set at every step, so all denominators stay positive and every test coordinate stays below one.

The following two strings specify the consecutive $w$ values in units of $10^{-5}$. They determine the two tests in the interval verifier.

\begin{center}\small\setlength{\tabcolsep}{4pt}\begin{tabular}{llp{.53\linewidth}}\toprule
$h$ & $p_0$ & Sequence \\
\midrule
.9037355 & .764731611999 & 12745 19241 22430 24213 25235 25849 26227 26465 26611 26704 26764 26802 26825 26841 26850 26856 26860 26862 26866 26850 26959 26274 30720 7422 \\
1 & .759510797740 & 12846 19752 23146 25031 26185 26958 27400 27709 27921 28053 28141 28203 28246 28272 28291 28302 28312 28317 28321 28323 28325 28326 28327 28327 28330 28311 28432 27687 32377 8283 \\
\bottomrule\end{tabular}\end{center}

To cover the entire range $0<p<1$ it suffices to evaluate each sequence at \textbf{one} parameter $p_0$. Indeed at each step the domain on which all denominators so far are positive is an open interval. On it both coordinates are log-convex functions of $p$, allowing the identically zero initial $Y$. Initially $\rho_{\rm obs}$ is log-affine. The product $\xi_{\rm obs}=w^p X$ remains log-convex, hence convex, so the added condition $\xi_{\rm obs}<1$ restricts the domain to an interval. The logarithm of $J$ is convex there since $-\log(1-\xi_{\rm obs})$ is an increasing convex function of the convex $\xi_{\rm obs}$. The sum of two nonnegative log-convex functions is log-convex by H\"older. This proves the assertion by induction.

Write $X_f$ for the final first coordinate. At the indicated $p_0$ the checker certifies denominator positivity, $X_f(p_0)>1+10^{-7}$ and $|X_f'(p_0)|<10^{-10}$ using 140-decimal interval arithmetic. It differentiates by
\[
 \rho_{\rm obs}'=a\log(2)\rho_{\rm obs},\qquad \xi_{\rm obs}'=w^p(X'+X\log w),\qquad
 J'=J\left(a\log 2+\log(1-w)+\frac{\xi_{\rm obs}'}{1-\xi_{\rm obs}}\right).
\]
Thus the tangent to the convex function $X_f$ at $p_0$ exceeds one throughout its domain in $(0,1)$. This contradicts the supposition. Consequently every admitted line exceeds the specified $h$ at the respective $a$. Taking infima proves the diagonal claim and gives $B(2/.6432394-2)=1$, proving the second claim. The argument concerns the two maps as stated. Additional restrictions on which normalized updates must be supported can change the obstruction.

\subsubsection{Near-matching certificates for the criterion}

The resulting numerical brackets are
\[
 \boxed{.9037355\le B(1)\le .90374,\qquad
 .6432394\le \sup_{a\ge0}\frac{1+B(a)}{2+a}\le .64324.}
\]
For the missing directions take $\beta=(1+p)/2$, $\alpha=h-a\beta$ in these two tests.

\begin{center}\small\setlength{\tabcolsep}{4pt}\begin{tabular}{lrrrr}\toprule
$a$ & $h$ & $p$ & $c$ & Intercepts \\
\midrule
$1$ & .90374 & .76473 & 1.03007542 & Diagonal \\
$2/.64324-2$ & 1 & .75951 & 1.03400776 & Ceiling \\
\bottomrule\end{tabular}\end{center}

The first row bounds the diagonal. For the second row $2\beta>1+\alpha$. The upper bound $(1+\alpha+\beta t)/(2+t)$ is increasing until its intersection with $2/(2+t)$ at $t=a$. The latter bound decreases thereafter. At the intersection the value is $.64324$.

The invariant-polygon certificate stores the slopes $L_i$ in units of $1/200$ and each row of intercepts $d_i$ in units of $10^{-12}$. In the nonnegative quadrant impose $X+L_iY\le d_i$ and all reflected constraints. The 67 normals are ordered by angle. The checker verifies that the intersections of consecutive lines and the two intercepts on the axes are feasible and have both coordinates below one. These are all the vertices apart from the origin. Indeed every normal between two consecutive ones is a nonnegative combination of those two and is maximized at their feasible intersection. Objectives with a negative coefficient are maximized on the axes. Each coordinate of each map is nondecreasing and jointly convex in $(X,Y)$, so these corners suffice by convexity and domination of the origin.

Here is the continuum check for a face $rX+sY\le d$ at a vertex $(X,Y)$. Put $(j,h_0)=(w,w^p)$ or $(w^p,w)$ and $z=(1-w)^{1+p}$. The required inequality is
\[
 c\underbrace{(d-rXj-sYh_0)}_{A}\underbrace{(1-Yh_0)}_{H}\ge r z.
\]
On a dyadic subinterval of $[0,1]$, bound $w^p$ from above by its tangent at the midpoint, using the tangent at one on pieces ending at one. This is $t^p(1+p(w/t-1))$ at tangency $t>0$. Bound $z$ from above by its chord by convexity. Round upper bounds on these functions at the two endpoints outward and interpolate, giving affine lower bounds on $A,H$ with endpoint values $A_i,H_i$, and an affine upper bound on $z$ with endpoint values $z_i$. Require $A_i\ge0$, $H_i>0$ and
\[
 c A_i H_i\ge r z_i\quad(i=0,1),\qquad
 c(A_0 H_1+A_1 H_0)\ge r(z_0+z_1).
\]
Expansion of the two affine factors in the interpolation weights proves sufficiency. If any test fails, bisect and repeat, rejecting unresolved pieces at depth 32. The checker uses 145-decimal intervals for the comparison $c<2^{2\alpha}$ and to certify enclosures of powers of positive rationals with endpoints scaled by $10^{120}$. Powers at zero and one are exact. The remaining computations use integers and rationals. The two rows require 32466 and 32698 accepted subintervals respectively, summed over vertices, faces and maps.

\subsubsection{A limitation even with derivative information}

Define $B_V$ like $B$, now replacing the invariant-set hypothesis by the conclusion of Lemma~\ref{lem:invariant} of the paired-profile theorem. Thus for every admissible $F,G$ and every finite sequence of positive real durations with either choice of update at each step, the abstract counts must stay within their bounds. This condition is enough for that theorem's viability argument. It includes the parameters justified in the derivative refinement in Appendix~\ref{sec:polygons} and the supplementary line in Appendix~\ref{sec:interpolation}. We have $b\le B_V\le B$, and
\[
 B_V(1)\ge .8907,\qquad \sup_{a\ge0}\frac{1+B_V(a)}{2+a}\ge .6395.
\]
Furthermore the sparse correction above holds unchanged for $B_V$. These are restrictions on any argument requiring that particular universal viability premise.

Use the single pair $F(t)=t$, $G(t)=t^p$, which is admissible and has exact product $t^{1+p}$. Normalize by dividing each count by its own bound at the current time. Begin with the second kind of update, for example with duration one. This gives $(X,Y)=(0,1/c)$. A first-kind update with old time divided by new time $w$ has first coordinate $(1-w)^{1+p}/(c-w^p)$ here. Any $0<w<1$ is attainable by taking duration $t(1/w-1)$ at old time $t$. Thus $c\ge (1-w)^{2-e}+w^{1-e}$, enough for the sparse proof, since at $w=2^{-1/e}$ the tangent inequality used there is strict.

For the finite bounds again replace $1/c$ by $\rho_{\rm obs}(p)$ under the supposition $\alpha+\beta a\le h$. Start at $(0,\rho_{\rm obs}(p))$. At each signed integer $k$ in the strings below, put $w=|k|/1000$. First scale simultaneously to $(wX,w^pY)$. Then add $\rho_{\rm obs}(p)(1-w)^{1+p}/(1-Y)$ to $X$ for $k>0$ or $\rho_{\rm obs}(p)(1-w)^{1+p}/(1-X)$ to $Y$ for $k<0$, using the \textbf{scaled} opposite coordinate in the denominator. This is exactly the normalized abstract update with the smaller reciprocal. The notation $(u,v,w)^j$ in the strings repeats a block $j$ times.

\begin{center}\small\setlength{\tabcolsep}{4pt}\begin{tabular}{llp{.53\linewidth}}\toprule
$(a,h)$ & $p_0$ & String \\
\midrule
$(1,.8907)$ & .72058659399854 & $-52,749,-101,759,-114,777,-114,838,$\newline $(-99,989,839)^8,$\newline $-100,986,793,-115,894,85$ \\
$(2/.6395-2,1)$ & .70957738520149 & $-56,739,-111,749,-127,768,-128,828,$\newline $(-112,988,836)^{18},$\newline $-114,985,788,-133,889,97$ \\
\bottomrule\end{tabular}\end{center}

All denominators must stay positive under the supposition, since the larger actual coordinates are at most one before scaling. Log-convexity holds on an interval by the same induction as above. The same interval checker applies the product and quotient rules, certifying $X_f(p_0)>1+10^{-7}$ and $|X_f'(p_0)|<10^{-10}$ for each string. The tangent argument therefore gives $X_f>1$ throughout the candidate domain, a contradiction. The abstract updates here may repeat the same kind. The claims concern the stated sufficient condition, with no assertion that a pointer can force the counts to saturate these bounds.

The same obstruction applies if one tests only strictly alternating kinds of updates with arbitrary positive real durations. For the power pair, insert an update of the opposite kind of duration $\eta$ between consecutive steps of the same kind. Under the alternating hypothesis, the counts throughout the interpolated run remain within their bounds. After the initial step all elapsed times lie in a fixed compact subinterval of $(0,\infty)$ for small $\eta$. Both derivatives have a positive lower bound there. Each inserted step therefore has denominator at least a constant times $\eta$, since the opposite count was at most its old bound. Its increment is $O(\eta^p)$. The original positive-duration steps have denominators bounded away from zero by the same derivative argument. Passing to the limit through the finite sequence gives the original updates and bounds, so repetition has no effect on these witnesses.

\paragraph{Why retain a child?}
The obstruction concerns a particular sufficient condition. A fresh child starts at each change of half with concave budgets $F,G$ satisfying $F(t)G(t)\ge t^{1+p}$. The argument must admit \emph{every} sequence of updates \eqref{eq:V3}. At $a_V=2/0.6395-2=1442/1279\approx1.12744$ the second string tests $h=1$. The interval evaluation at the listed $p_0$ gives $X_f(p_0)>1.0000575210$ and $|X_f'(p_0)|<10^{-10}$. Its tangent therefore forces $X_f(p)>1.0000575$ throughout the admissible domain under the supposition $\alpha+\beta a_V\le1$. Consequently $B_V(a_V)=1$ after the board cap, and the associated exponent cannot fall below $0.6395$.

In contrast, the construction of Appendix~\ref{sec:labeler} prices each request when written, begins with a block spanning both halves, and mixes schedules drawn from 21 thresholds. It retains a single child across a price switch, rescaling the early duration. The two prefix guarantees on that same child yield the saving in \eqref{eq:R7}, with no requirement to support every fresh-child update. Its line gives
\[
 b(a_V)\le \frac{47}{1750}+\frac67 a_V
 =\frac{2223113}{2238250}\approx0.993237<1.
\]
At the rounded argument $1.12744$ the same line gives $21727/21875\approx0.99323$. The obstruction calculation uses the exact $a_V$. The obstructed coordinate is a normalized budget usage, whereas this last estimate bounds the game exponent. This distinction permits the ceiling $3000/4703\approx0.637891$ for both calibration exponents, below the viability barrier.

Thus $0.8907\le B_V(1)\le3119/3500$ and $0.6395\le\sup_a (1+B_V(a))/(2+a)\le2000/3127$. Combining these bounds with Appendices~\ref{sec:posterior}, \ref{sec:rates} and \ref{sec:envelope} proves Theorem~\ref{thm:interval}.

\clearpage
\section{Sparse deficit and the \texorpdfstring{$2^{-k}$}{dyadic} staircase}\label{app:sparse}
\subsection{Information inequalities}\label{sec:information}
Here are the finite-alphabet facts used below. With natural logarithms, define $H(X)=-\sum p_x\log p_x$ and $\mathrm{KL}(P\Vert Q)=\sum p_x\log(p_x/q_x)$, taking zero terms by continuity and positive mass over zero as infinite. Jensen's inequality for $z\log z$ on each part of a partition proves that grouping can only decrease $\mathrm{KL}$. In particular $\mathrm{KL}\ge0$, and comparison with the uniform law gives $H(X)\le\log|\mathcal X|$. Grouping into $\{p_x>q_x\}$ and its complement and integrating the second derivative $1/[z(1-z)]\ge4$ of binary divergence in its first argument gives
$d_{\mathrm{TV}}(P,Q)^2\le \mathrm{KL}(P\Vert Q)/2$, where total variation is half the sum of absolute differences. Conditional versions average over the conditioning variable. Expanding the logarithm of a joint probability as a sum of conditional logarithms gives the entropy chain rule. Similarly
\[
 I(X;Y\mid Z)=\mathbb E_Z \mathrm{KL}(P_{XY\mid Z}\Vert P_{X\mid Z}P_{Y\mid Z})
 =H(X\mid Z)-H(X\mid Y,Z).
\]
Thus conditioning reduces entropy on average, mutual information telescopes along a revealed sequence, and processing either variable by a function cannot increase it. For entropies in bits divide by $\log 2$.

\subsection{Binary search and sparse product bounds}\label{sec:sparse}

This consequence of the concave profile theorem in Appendix~\ref{sec:profiles} bounds the first correction to the linear term. With natural logarithms,
\begin{equation}
 \frac{\log 2}{2}
 \ \le\ \liminf_{a\downarrow0}\frac{(a-b(a))\log(1/a)}a
 \ \le\ \limsup_{a\downarrow0}\frac{(a-b(a))\log(1/a)}a
 \ \le\ \log 2.\label{eq:B8}
\end{equation}
In particular $b'(0+)=1$, $b(a)<a$ for every $a>0$, and the order of the deficit as $a\downarrow0$ is sharp. The weighted argument in Appendix~\ref{sec:deficit} proves equality with the upper endpoint in the limit. We retain this weaker proof because it is sharp for the profile criterion in Appendix~\ref{sec:obstructions}.

\subsubsection{Binary search for the lower bound on the curve}

For an integer $k\ge2$, $k$ requests on $2^k-1$ cells can preserve all $k$ signs. Request the middle and use the safe half recursively. Both halves have $2^{k-1}-1$ cells. The comparison and product formula in Section~\ref{sec:counts} give $U(2^k-1,k)\ge(k+1)/2$ and
\[
 b(a_k)\ge \frac{\log((k+1)/2)}{\log(2^k-1)},\qquad
 a_k=\frac{\log k}{\log(2^k-1)} .
\]
For small $a>0$ use $k=\lfloor1/a\rfloor$. Since $ka\le1$ we have $a\le a_k$. By concavity from the origin,
\[
 a-b(a)\le a\frac{\log(2k/(k+1))}{\log k}.
\]
This proves the last inequality in \eqref{eq:B8}.

\subsubsection{A family of invariant polygons}

Fix any $1/2<\theta<1$. For $e>0$ tending to zero put
\[
 p=1-e,\qquad r=\theta^{1/e},\qquad m=1-r,\qquad c=(1-2r)^{-1}.
\]
Here $m$ denotes a polygon intercept, unrelated to the request budget. Choose $0<\delta<\min(1/20,\theta-1/2)$. Put $d=1+\delta$. The polygon is
\[
 0\le X,Y\le m,\qquad X+Y/2\le d,\qquad Y+X/2\le d .
\]
For all sufficiently small $e>0$ we claim this polygon satisfies \eqref{eq:V1} in the concave profile theorem. Write $z=1-w$, $h\in\{w,w^p\}$ and $j$ for the other value, so that the update is
\[
 X'=jX+Q,\qquad Y'=hY,\qquad Q=(1-2r)\frac{z^{1+p}}{1-hY}.
\]
Nonnegativity and $Y'\le m$ are immediate. We check the rest by separating the endpoints from the interior. All neighborhoods used below can be chosen independently of sufficiently small $e$.

\textbf{At the short-run endpoint $w\to1$.} For $z>0$ use $1-hY\ge\max(r,pz)$ by the tangent bound for $w^p$. Therefore
\[
 \frac Qz\le\frac{z^p}{\max(r,pz)}\le r^{p-1}p^{-p}=\theta^{-1}p^{-p}.
\]
The maximum of the middle expression over positive $z$ is at $r/p$. Since $1/(2\theta)<1$, for sufficiently small $e$ we have $Q/2\le d p z$. Thus $Y'+X'/2\le d w^p+d p z\le d$.

If $Y\le4/5$, then $Q/z\le5z^p$, which for sufficiently small $z$ and $e$ is at most $mp$. Hence $X'\le mw^p+mpz\le m$ and $X'+Y'/2\le dw^p+dpz\le d$. If $Y>4/5$, then $X\le2(d-Y)<1/2$ and $X+Y/2\le 2d-3Y/2<9/10$. Both required upper bounds follow for small $z,e$ from the uniform bound on $Q/z$. At $z=0$ the map is the identity.

\textbf{At the long-run endpoint $w\to0$.} The two oblique constraints hold for small $w,e$ since $X'\to1$, $Y'\to0$ uniformly as $(w,e)\to(0,0)$. For small $w,e$, uniformly for both choices of $h$,
\[
 X'\le 1-2r-(2-\eta)w + (jX+hY)(1+\eta').
\]
Here $\eta,\eta'>0$ can be arbitrary fixed small positive numbers. Indeed $(1-2r)(1-w)^{2-e}\le1-2r-(2-\eta)w$ by the mean value theorem and $1/(1-hY)=1+hY/(1-hY)$ with $1/(1-hY)\le1+\eta'$ near zero. Write $jX+hY=wU+w^{1-e}V$, where $(U,V)$ is an ordering of $(X,Y)$. Then $V+U/2\le d$ gives $V/(2-U)\le 1/2+\delta$ as $2-U\ge1$. By our choice, $1/2+\delta<\theta$. On this compact range choose $\eta,\eta'$ sufficiently small that
\[
 A=2-\eta-(1+\eta')U>0,\qquad B=(1+\eta')V\le\theta_0 A
\]
for some fixed $\theta_0<\theta$. The previous estimate is now $X'\le1-2r-Aw+Bw^{1-e}$. If the last two terms have positive sum, then $w<\theta_0^{1/e}$, so their sum is at most $(1+\eta')\theta_0^{1/e-1}=o(r)$. This proves $X'\le m$.

\textbf{Interior.} At $e=0$, taking $r=0$, $Q=z^2/(1-wY)\le z$. Thus each oblique left side is at most $wd+z<d$ for $0<w<1$. The bound $X'\le1$ is strict there, since equality would require both $X=1$ and $Y=1$, excluded by either oblique inequality. These strict estimates are uniform on closed subintervals of $(0,1)$ by compactness of the limiting polygon. Continuity there gives the same bounds with $X'\le m$ at small $e$. This proves the claim.

\subsubsection{Choice of exponent}

Use $\beta=1-e/2$ and $\alpha=\log(c)/(2\log 2)=O(\theta^{1/e})$. The concave profile theorem implies $a-b(a)\ge ae/2-\alpha$. With $L=\log(1/a)$ take $e=\log(1/\theta)/(L+2\log L)$, so $\theta^{1/e}=a/L^2$. The lower limit in \eqref{eq:B8} is at least $\log(1/\theta)/2$. Let $\theta$ decrease to $1/2$. For any fixed $a>0$, sufficiently small $e$ makes $ae/2-\alpha$ positive as well.

\subsection{The leading deficit by weighted prediction}\label{sec:deficit}

With natural logarithms,
\begin{equation}
 \boxed{\displaystyle \lim_{a\downarrow0}
       \frac{(a-b(a))\log(1/a)}{a}=\log 2 .}\label{eq:D1}
\end{equation}
The upper limit at most $\log 2$ follows from the binary searches in the sparse bounds in Appendix~\ref{sec:sparse}. Here we prove the reverse bound. We work with the strict-side list count $U$, using the positive-budget comparison $S\le 2U-1$ to obtain results for the original SPR game.

The key is to group the list by \textbf{time}. Any surviving signed entry of an earlier group must predict the side of a single later cell. Rewarding these predictions naively incurs a cost depending on the number of cells. We let the rewards vary with position, subject to a weighted constraint. This permits a partition with a controlled number of bins even when the number of cells is arbitrarily large.

\subsubsection{A finite threshold prediction bound}

Fix $n$ ordered cells, a strictly positive probability vector $u$ on these cells, and $0<\alpha<1$. Put $q=1/(1+\alpha)$ so that $1/2<q<1$. For each round the controller chooses two positive vectors $g_+,g_-$ satisfying
\begin{equation}
 \sum_x u_x\big(g_+(x)g_-(x)\big)^{-1/(2\alpha)}\le 1.\label{eq:D2}
\end{equation}
The revealed observation is a pair $(x,\sigma)$ of a cell and a sign. The cost against a comparator cell $y$ is
\[
 g_\sigma(x)J_\sigma(x,y),\qquad
 J_+(x,y)=\mathbf1_{\{x<y\}},\quad J_-(x,y)=\mathbf1_{\{x>y\}}.
\]
The controller sees previous observations but never needs $y$. We seek a worst-case guarantee for each sequence and each $y$ simultaneously.

Take integers $B,K\ge2$ and $0<\gamma<1$. Define
\[
 \eta_*=\left(\frac{\log(4K+1)}{2B}\right)^{1/4},\qquad
 M=\left(2^{-q}+2^{-q}K^{-(1-q)}
                     +(4\sqrt2\,\eta_*)^q\right)^{1/q}.
\]
We claim there is a deterministic controller on $B$ rounds satisfying \eqref{eq:D2}, with each gain in $[2^\alpha\gamma,2^\alpha/\gamma]$, and total cost at most
\begin{equation}
                           B\,2^\alpha(M+\gamma).\label{eq:D3}
\end{equation}

\textbf{Optimizing one observation in expectation.} For any nonnegative coefficients $c_\sigma(x)$ write $w_x=2\sqrt{c_+(x)c_-(x)}$. Subject to \eqref{eq:D2}, we can make $\sum_{x,\sigma}c_\sigma(x)g_\sigma(x)$ arbitrarily close from above to
\begin{equation}
                 \left(\sum_x u_x^{1-q} w_x^q\right)^{1/q}.\label{eq:D4}
\end{equation}
For positive coefficients let $p_x=u_x^{1-q}w_x^q/\sum_z u_z^{1-q}w_z^q$. Set the geometric mean of the gains at $x$ to $\lambda_x=(u_x/p_x)^\alpha$ and choose their ratio to equalize the two cost terms. Then \eqref{eq:D2} holds with equality and the cost is $\sum_x w_x\lambda_x$, exactly \eqref{eq:D4}. For zero coefficients add a common positive number to all coefficients and let it decrease to zero.

If $\sum c_\sigma(x)\le1$, we may ensure bounded gains by first raising each gain to at least $\gamma$, then clipping from above at $1/\gamma$. The first change adds at most $\gamma$ to the cost and the second cannot increase it. At every cell where the upper clipping was used the product is now at least one. The left side of \eqref{eq:D2} is therefore at most two, since before upper clipping it was at most one. Multiplying both vectors by $2^\alpha$ restores \eqref{eq:D2} and gives the claimed gain interval.

\textbf{Partition and conditional costs.} Separate each cell of mass $u_x>1/K$ as a singleton bin. In each remaining consecutive stretch, greedily group successive cells without exceeding mass $1/K$ in a bin. Each pair of consecutive bins in this stretch has combined mass greater than $1/K$ by maximality. Pairing disjoint neighbors bounds the number of bins in the stretch by twice $K$ times its mass plus one. There are at most $K$ heavy cells and $K+1$ stretches, so the total number of bins is at most $4K+1$. Call the bins of mass at most $1/K$ light.

Fix any joint distribution of $B$ observations and the comparator $Y$. Denote the comparator bin by $Z$. Condition at a given round on the entire preceding observation history. In this paragraph all probabilities refer to this conditional law. Let $P$ be the joint law of the present observation $(x,\sigma)$ and $Z$, and $Q$ the product of its two marginals. Write $d_{\mathrm{TV}}$ for their total variation distance. Define a relaxed success indicator $J^*_\sigma(x,Z)$ by using the relative bin order for distinct bins. For equal bins, declare both signs successful if the common bin is light and neither successful if it is heavy. Then $J_\sigma(x,Y)\le J^*_\sigma(x,Z)$ since a heavy bin consists of a single cell.

Let $c_\sigma(x)$ and $\tilde c_\sigma(x)$ denote the probabilities of the specified observation together with relaxed success under $P$ and $Q$ respectively. Each array has sum at most one and
\[
 \sum_{x,\sigma}|c_\sigma(x)-\tilde c_\sigma(x)|\le 2d_{\mathrm{TV}}.
\]
For $w_x=2\sqrt{c_+(x)c_-(x)}$ and its counterpart $\tilde w_x$ this gives
\[
 \sum_x|w_x-\tilde w_x|\le4\sqrt{2d_{\mathrm{TV}}}.
\]
Indeed split each difference of products of square roots into two terms, use Cauchy--Schwarz on each sum and $(\sqrt r-\sqrt s)^2\le|r-s|$.

Under $Q$ the success probabilities for the two signs at a given $x$ sum to at most $1+p_{j(x)}$, where $j(x)$ is its bin and $p_j=\Pr(Z=j)$ for light bins, zero otherwise. The sign-specific observation masses sum to $\mu_x=\Pr(\text{observed cell}=x)$. Applying the arithmetic-geometric mean inequality separately to these two pairs of numbers gives
\[
 \tilde w_x\le \tfrac12\mu_x(1+p_{j(x)}).
\]
For any nonnegative vector $v$ and set $I$ of cells, H\"older gives
\[
 \sum_{x\in I} u_x^{1-q}v_x^q
 \le \left(\sum_{x\in I} u_x\right)^{1-q}
           \left(\sum_{x\in I}v_x\right)^q.
\]
Thus $\sum_x u_x^{1-q}\mu_x^q\le1$. Applying the same inequality within light bins yields
\[
 \sum_x u_x^{1-q}(\mu_x p_{j(x)})^q
 \le K^{-(1-q)}\sum_j (\mu(j)p_j)^q\le K^{-(1-q)},
\]
where $\mu(j)$ is the observed cell mass of bin $j$. The last sum is at most one by Cauchy--Schwarz and $2q\ge1$. Using subadditivity of the $q$th power for these terms and the error gives
\begin{equation}
 \sum_x u_x^{1-q} w_x^q
 \le 2^{-q}+2^{-q}K^{-(1-q)}+(4\sqrt{2d_{\mathrm{TV}}})^q .\label{eq:D5}
\end{equation}

\textbf{Averaging and deterministic control.} Average over histories and a uniformly selected round. The average divergence $\mathrm{KL}(P\Vert Q)$ is at most $\log(4K+1)/B$. Indeed at each round the expected divergence is the conditional mutual information of the observation and $Z$ given the past. The sum is the entropy drop of $Z$ from the initial to the final history. As $2d_{\mathrm{TV}}^2\le\mathrm{KL}(P\Vert Q)$ by the binary grouping argument in Appendix~\ref{sec:information}, we have $\mathbb E\sqrt{d_{\mathrm{TV}}}\le \eta_*$. For nonnegative $A,C$ the function
\[
                 x\longmapsto (A+C x^q)^{1/q}
\]
is concave on $[0,\infty)$. On the positive axis its second derivative for $A,C>0$ is $-(1-q)AC x^{q-2}(A+C x^q)^{1/q-2}$, and the remaining cases are immediate. Thus by \eqref{eq:D4}, \eqref{eq:D5} and Jensen the average unbounded-gain cost can be made at most $M$ plus arbitrarily small slack. The clipping argument gives \eqref{eq:D3} in expectation for this distribution, with vanishing slack. Compactness of the bounded gain choices removes the slack.

To obtain the simultaneous guarantee, assign a gain pair to each possible history. The assignments form a compact convex set, since the negative power of the product in \eqref{eq:D2} is log-convex and therefore convex on positive arguments. For each deterministic observation sequence and comparator, the cost is linear in the assignments. The vector of all such costs ranges over a compact convex set. If no vector meets \eqref{eq:D3} coordinatewise, minimize the sum of squared positive excesses over \eqref{eq:D3}. The nonzero vector of positive excesses at a minimizer has nonnegative inner product with every feasible displacement by differentiation. Normalizing these excesses gives a distribution under which every assignment has mean cost strictly above \eqref{eq:D3}, a contradiction. This proves the claim.

\subsubsection{Weighted strict-side counts on lists}

Give each cell two positive weights $v_+(x),v_-(x)$ and put
\[
 H(v)=\left(\sum_x (v_+(x)v_-(x))^{1/(2\alpha)}\right)^\alpha,\qquad
 \Lambda=2^\alpha\left(B(M+\gamma)+1/\gamma\right).
\]
At each entry of an arbitrary list choose a sign deterministically using the prefix through that entry. Count its weight if all later entries are strictly right for plus, strictly left for minus. We prove that at every length at most $B^d$ one can keep total counted weight at most
\begin{equation}
                              H(v)\Lambda^d .\label{eq:D6}
\end{equation}
This is a bound for every list, including repeated cells. At depth zero the list has at most one entry and choosing the smaller weight gives the bound since each geometric mean is at most $H(v)$.

For the induction split the list in chronological order into at most $B$ groups of $B^{d-1}$ entries, allowing a shorter last group. Apply the threshold controller with
\[
 u_x=(v_+(x)v_-(x))^{1/(2\alpha)}/H(v)^{1/\alpha}.
\]
We use a distribution of virtual observation histories of this controller, initially concentrated on the empty history. At the start of a group take $g$ to be the average of its next gain vectors under the current distribution. By convexity it obeys \eqref{eq:D2} and the gain bounds. For this group apply the induction hypothesis with weights
\[
                  v'_\sigma(x)=v_\sigma(x)/g_\sigma(x).
\]
Condition \eqref{eq:D2} is exactly $H(v')\le H(v)$. Let $\mathcal B=H(v)\Lambda^{d-1}$. After the group, denote the number of its internally counted occurrences at $(x,\sigma)$ by $C_\sigma(x)$. Then
\[
 a_\sigma(x)=\frac{v_\sigma(x)C_\sigma(x)}{g_\sigma(x)\mathcal B}
 \quad\text{satisfies}\quad
                         \sum_{x,\sigma}a_\sigma(x)\le1.
\]
Add any missing mass to a fixed observation, and extend each virtual history by the same resulting distribution of observations. This is deterministic bookkeeping. Each full group's internal counts can be calculated before starting the next group. Thus signs are chosen without knowing future entries or the stopping time.

For any comparator cell $y$, the group's original weighted count restricted to internally counted entries satisfying $J_\sigma(x,y)=1$ equals
\[
 \mathcal B\sum_{x,\sigma} a_\sigma(x)g_\sigma(x)J_\sigma(x,y)
\]
before the missing mass is added. It is therefore at most $\mathcal B$ times the expected virtual cost for this round. Indeed the extending distribution is independent of the virtual history, so it multiplies exactly the average gain. Across any prefix of the groups, the total is at most $\mathcal B$ times \eqref{eq:D3}, since each virtual path obeys \eqref{eq:D3} for every comparator, even at a prefix by nonnegativity. This holds simultaneously for all $y$.

For a nonempty list choose $y$ to be the first cell of its last group. All globally counted occurrences from earlier groups were internally counted and satisfy the comparator test. For the last group use instead the gain bound $g_\sigma(x)\le2^\alpha/\gamma$, giving total weight at most $\mathcal B\,2^\alpha/\gamma$. The sum is at most $\mathcal B\Lambda$, proving \eqref{eq:D6}. The empty list has zero cost.

\subsubsection{Asymptotic parameters}

For unit weights $H(v)=n^\alpha$. For any law on lists of length at most $m$, the expected count of a deterministic prefix sign rule is at least the strict-side count of the law, since the rule obtains one of the two joint masses at each prefix. Using $d=\lceil\log_B m\rceil$ in \eqref{eq:D6} gives, whenever $\Lambda\ge1$,
\[
 U(n,m)\le n^\alpha\Lambda m^\beta,\qquad
                  \beta=\log_B\Lambda .
\]
Consequently $b(a)\le\alpha+\beta a$ at every fixed shape $a\ge0$.

Let $\alpha\downarrow0$, put $A=\log(1/\alpha)$ and choose
\[
 K=\left\lceil \exp(A/\alpha)\right\rceil,\qquad
 B=\left\lceil A^3/\alpha\right\rceil,\qquad
 \gamma=A^{-1/2}.
\]
Then $q\to1$, $K^{-(1-q)}\le\exp(-A/(1+\alpha))\to0$ and $\eta_*\to0$. Thus $M\to1/2$, $\Lambda/B\to1/2$ and $\log B\sim A$. In particular $\Lambda\ge1$ for sufficiently small $\alpha$, and
\[
               (1-\beta)\log(1/\alpha)\to\log 2 .
\]
Finally take $\alpha=a/(\log(1/a))^2$ in the family of fixed-shape bounds. Now $\log(1/\alpha)\sim\log(1/a)$ and $\alpha\log(1/a)/a\to0$. The inequality $a-b(a)\ge(1-\beta)a-\alpha$ proves the desired lower limit in \eqref{eq:D1}.

The rule in \eqref{eq:D6} also works directly against every adaptive pointer. Use full erasure. Each surviving sign is counted at its final writing, since every later request is on its strict safe side. Thus $S(n,m)\le n^\alpha\Lambda^d$ for unit weights, independently confirming the passage to $b$.

\subsubsection{Order and sign of the next term}

Set $L=\log(1/a)$ and
\[
 W(a)=\frac{b(a)-a+a\log 2/L}{a(\log 2)(\log L)/L^2}.
\]
Then
\begin{equation}
                 1\le\liminf_{a\downarrow0}W(a)
                    \le\limsup_{a\downarrow0}W(a)\le4.\label{eq:D7}
\end{equation}
In particular $b(a)$ lies strictly above $a-a\log2/L$ near zero. The exact second coefficient is open.

For the lower estimate take $k=\lfloor L/(a\log 2)\rfloor$ in the binary search lower bound of Appendix~\ref{sec:sparse}. We have $\log k=L+\log L-\log\log 2+o(1)$ and $a\log(2^k-1)\le L\le\log k$ for small $a$. The chord from zero gives $a-b(a)\le a\log 2/\log k$, proving the first inequality by subtraction.

For the upper estimate we reduce the error term of \eqref{eq:D5}. In the notation there write $e_x=\sum_\sigma|c_\sigma(x)-\tilde c_\sigma(x)|$ and $z_x=\mu_x(1+p_{j(x)})/2$. Since all sign coefficients at a cell are bounded by $\mu_x$,
\[
 w_x^2\le\tilde w_x^2+4\mu_x e_x\le z_x^2+4\mu_x e_x
 \le(z_x+4e_x)^2.
\]
The last step uses $2z_x\ge\mu_x$. Thus the last term of \eqref{eq:D5} can be replaced by $(8d_{\mathrm{TV}})^q$, by $\sum e_x\le 2d_{\mathrm{TV}}$, subadditivity and H\"older. Apply the same concavity and information arguments, now to $d_{\mathrm{TV}}$ with $\mathbb E d_{\mathrm{TV}}\le\sqrt{\log(4K+1)/(2B)}$. Throughout \eqref{eq:D3} and \eqref{eq:D6} we may replace $M$ by
\[
 \left[2^{-q}(1+K^{-(1-q)})
         +\left(8\sqrt{\frac{\log(4K+1)}{2B}}\right)^q\right]^{1/q}.
\]
For $\alpha=a/L^2$, $A=\log(1/\alpha)=L+2\log L$ take
\[
 K=\lceil\exp(2\log A/\alpha)\rceil,\qquad
 B=\lceil A^2\log A/\alpha\rceil,\qquad \gamma=1/A .
\]
The contribution $K^{-(1-q)}$ is at most $A^{-2/(1+\alpha)}$. The square-root term before taking the $q$th power is $O(1/A)$, and $A^{-q}=O(1/A)$ since $(1-q)\log A\to0$. The replacement for $M$ is therefore $1/2+O(1/A)$, using the bounded derivative of $x^{1/q}$ near $2^{-q}$. This gives
\[
 \log(B/\Lambda)=\log 2+O(1/L),\qquad
 \log B=L+4\log L+\log\log L+o(1).
\]
Indeed $2^\alpha=1+O(\alpha)$ and $1/(\gamma B)=o(1/A)$. Substitution in $a-b(a)\ge a\log(B/\Lambda)/\log B-\alpha$ gives
\[
 a-b(a)\ge \frac{a\log 2}{L}
          -(4+o(1))\frac{a(\log 2)\log L}{L^2},
\]
which proves \eqref{eq:D7}.

\subsection{The staircase between logarithmic scales}\label{sec:staircase}

Recall that for integers $n,m\ge1$,
\[
 O(n,m)\le U(n,m)\le S(n,m)\le 2U(n,m)-1
\]
by \eqref{eq:1}. At $m=0$ all three values are zero.

\begin{lemma}[Nested searches]\label{lem:steps}
Fix an integer $k\ge0$. Along any sequence of positive integer pairs with $n\to\infty$ and
\[
 \frac{m}{(\log n)^k}\to\infty,\qquad
 \frac{m}{(\log n)^{k+1}}\to0,
\]
we have
\[
 \boxed{\displaystyle
 \frac{S(n,m)}m\longrightarrow 2^{-k},\qquad
 \frac{U(n,m)}m,\ \frac{O(n,m)}m\longrightarrow 2^{-k-1}.}
\]
\end{lemma}
This gives leading constants for the actual values in these regimes. At $m$ comparable to a positive integral power of $\log n$ the lemma leaves the transition open. It concerns a shape $\log_n m$ tending to zero. It does not exchange this limit with the fixed-shape limit defining $b(a)$.

\subsubsection{Future entries at nested time scales}

Take any law on lists of length $L\le m$, and put $X_t=\bot$ for all $t>L$. Let $\mathcal F_t$ denote the history through entry $t$, with $\mathcal F_0$ trivial. For $1\le t\le m$ let $R_t$ be the event that $t\le L$ and all later entries through $L$ are strictly greater than $X_t$. Define $A_t$ with strictly smaller in place of greater. For this law the strict-side count is
\[
 C=\sum_{t=1}^m \mathbb E\min\big\{
   \Pr(R_t\mid\mathcal F_t),\Pr(A_t\mid\mathcal F_t)\big\}.
\]
Indeed each active prefix contributes the smaller of its two joint masses. The events can both occur at the last entry.

For any integer $B\ge2$, and $i=0,\ldots,k$, set
\[
 e_i(t)=B^i\big(\lfloor t/B^i\rfloor+1\big),\qquad
 Y_{i,t}=X_{e_i(t)} .
\]
The first witness is the next entry. The last is at most $B^k$ steps ahead. We define these variables also at $t=0$ for use with aligned time blocks. Repetitions among witness times are allowed.

Condition on $\mathcal F_t$. Let $P_t$ be the conditional joint law of the witnesses and $Q_t$ the product of its conditional marginals. Let $d_{\mathrm{TV},t}$ be their total variation distance, the maximum difference of probabilities of an event in absolute value. For $t\le L$, the events of interest imply that all witnesses are on the required strict side unless $L<t+B^k$. Here $\bot$ counts on neither side. At a fixed active prefix, let $r_i,l_i$ be the marginal probabilities that witness $i$ is strictly right and strictly left of $X_t$. Under $Q_t$ the smaller probability of the two unanimous events satisfies
\[
 \min\left\{\prod_{i=0}^k r_i,\prod_{i=0}^k l_i\right\}
 \le \prod_{i=0}^k\sqrt{r_i l_i}\le 2^{-(k+1)},
\]
since $r_i+l_i\le1$. Under $P_t$ each event probability increases by at most $d_{\mathrm{TV},t}$. For an inactive prefix both original event probabilities vanish. Each realization has at most $B^k$ active positions with $L<t+B^k$, giving
\begin{equation}
 C\le 2^{-k-1}m+B^k+\sum_{t=1}^m\mathbb E d_{\mathrm{TV},t}.\label{eq:S1}
\end{equation}

\subsubsection{Bounding the total dependence}

All entropies and mutual informations are for finite random variables. A history used as a random variable denotes its finite sequence of entries. Write $Y_{>i,t}=(Y_{i+1,t},\ldots,Y_{k,t})$. Expansion of the logarithm of the joint density relative to the product, followed by the entropy chain rule in reverse order, gives
\[
 \mathbb E\,\mathrm{KL}(P_t\Vert Q_t)
 =\sum_{i=0}^{k-1} I(Y_{i,t};Y_{>i,t}\mid\mathcal F_t).
\]
In detail, the left side is the sum of conditional marginal entropies minus the joint conditional entropy. Subtracting each chain-rule term $H(Y_{i,t}\mid Y_{>i,t},\mathcal F_t)$ gives the displayed mutual information. Conditional mutual information includes the expectation over the conditioning history.

Fix $i<k$. Partition nonnegative times into blocks $[a,a+B^{i+1})$ at multiples of $B^{i+1}$. In one such block, $W=Y_{>i,t}$ is the same random vector at every time $t$, because the next strictly later multiple of each $B^j$, $j\ge i+1$, is constant throughout the block. Within it partition further into intervals $[l,l+B^i)$ aligned at multiples of $B^i$. For each integer $t$ in this smaller interval,
\[
 \begin{aligned}
 I(Y_{i,t};W\mid\mathcal F_t)
 &\le I(\mathcal F_{l+B^i};W\mid\mathcal F_t)\\
 &= H(W\mid\mathcal F_t)-H(W\mid\mathcal F_{l+B^i})\\
 &\le H(W\mid\mathcal F_l)-H(W\mid\mathcal F_{l+B^i}).
 \end{aligned}
\]
Here $Y_{i,t}=X_{l+B^i}$ belongs to the later history and conditioning on more history cannot increase conditional entropy. These entropy inequalities follow from concavity of entropy under mixtures of conditional laws. Summing gives at most $B^i$ times a telescoping entropy drop on the larger block. Since $W$ has at most $(n+1)^{k-i}$ possible values, the resulting bound is $B^i(k-i)\log(n+1)$ per larger block. Extend the final partial block using the padded list, and include $t=0$ if necessary. Every extra mutual information is nonnegative. Thus
\[
 \sum_{t=1}^m\mathbb E\,\mathrm{KL}(P_t\Vert Q_t)\le
 H_*=\log(n+1)\sum_{i=0}^{k-1}
       (k-i)B^i\left\lceil\frac{m+1}{B^{i+1}}\right\rceil .
\]

For completeness, $2d_{\mathrm{TV},t}^2\le\mathrm{KL}(P_t\Vert Q_t)$ by grouping the two distributions according to an event attaining their total variation. The grouped divergence is no greater by convexity of $x\log x$. For binary probabilities $u,v$ the divergence as a function of $u$ vanishes with its first derivative at $v$, and its second derivative is $1/(u(1-u))\ge4$. This gives the inequality, with boundary cases by limits. Cauchy--Schwarz in \eqref{eq:S1} now proves the finite estimate
\begin{equation}
 U(n,m)\le 2^{-k-1}m+B^k+\sqrt{mH_*/2}.\label{eq:S2}
\end{equation}

For $k=0$, $H_*=0$ and $B^k=1$. For fixed $k\ge1$ and $m/(\log n)^k\to\infty$, choose $B$ to be the ceiling of the geometric mean of $\log(n+1)$ and $m^{1/k}$. Then $B^k=o(m)$, $\log(n+1)=o(B)$ and $H_*/m\to0$, since each $B^i\lceil(m+1)/B^{i+1}\rceil$ is at most $(m+1)/B+B^{k-1}$. This proves the upper limits for the two list counts. The finite comparison gives the upper limit for $S$.

\subsubsection{Nested searches attaining the limits}

Let $d=\lfloor m^{1/(k+1)}\rfloor$. Use $k+1$ ordered coordinates of size $2^d-1$ each, ordered lexicographically with the first coordinate most significant. For large $n$ this board fits since $(k+1)d\log2=o(\log n)$. A search in one coordinate makes $d$ visits. It visits the midpoint, selects a half, visits its midpoint and continues, staying inside successively selected halves. A nonfinal visit has all later visits on the side of the half selected immediately after it.

At each visit in a coordinate, perform a fresh complete search in the next coordinate before selecting the half for the continuation. At a visit in the last coordinate, output the full tuple. Thus there are $d^{k+1}\le m$ outputs and no repeated tuple. In particular the pointer can legally request each emitted cell whatever the erasure choices. At every output the local visit numbers $(j_1,\ldots,j_{k+1})\in\{1,\ldots,d\}^{k+1}$ are predetermined by chronology, and every such vector occurs once.

For a distinct list law, make all half choices by independent fair coins. Fix any output and a desired direction. At each coordinate where $j_i<d$, the half for continuation of this invocation is still to be chosen. Requiring the desired direction in each such coin suffices for the entire strict-side event. Indeed the first coordinate in which any later tuple differs uses a later visit of the same search. The coins are independent of the output prefix. Thus either direction has conditional probability at least $2^{-\#\{i:j_i<d\}}$. Summing the bound over the vectors of local visit numbers gives
\[
 O(n,m)\ge \left(1+\frac{d-1}{2}\right)^{k+1}.
\]

For SPR, use independent fair half choices in the first $k$ coordinates. In the last coordinate choose the safe side after seeing the current sign, right for plus and left for minus. Every sign is protected against the rest of its innermost search. Conditional on the history through that sign, its probability of surviving all later searches is at least $2^{-\#\{i\le k:j_i<d\}}$ by the same first-differing-coordinate argument. This works against every legal labeler because erasures from the safe side are forbidden. In particular it works against a deterministic optimal labeler, so its expected score is a lower bound for the perfect-information game value. Therefore
\[
 S(n,m)\ge d\left(1+\frac{d-1}{2}\right)^k.
\]
Finally $d\to\infty$ and $d^{k+1}/m\to1$. These bounds and \eqref{eq:S2} give all three claimed limits.

Together with the leading and second-order bounds of Appendix~\ref{sec:deficit}, Lemma~\ref{lem:steps} proves Theorem~\ref{thm:sparse}.

\subsection{Growing depth and the first transition}\label{sec:transition}

Use the notation of the staircase theorem in Appendix~\ref{sec:staircase}. Combining nested searches with the exact sparse limit gives a sharp constant as the number of search levels diverges. Natural logarithms are used except for binary entropy and board sizes in base two.

\subsubsection{A growing number of levels}

Suppose $n\to\infty$, $a=\log m/\log n\to0$ and $\log m/\log\log n\to\infty$. Set $L=\log(1/a)$ and $h=\log m/L$, so $h\to\infty$. Then for any $V\in\{S,U,O\}$
\begin{equation}
 \boxed{\displaystyle\log\frac{m}{V(n,m)}\sim h\log 2.}\label{eq:S3}
\end{equation}
Indeed $V\le S\le2U\le2 n^{b(a)}$ by the finite supremum formula in Section~\ref{sec:counts}. The exact sparse limit in Appendix~\ref{sec:deficit} gives
$\log(m/V)\ge(a-b(a))\log n-\log 2\sim h\log 2$.
The supremum formula applies at each finite pair. No uniform convergence of finite-board exponents is assumed.

For the converse take $r=\lceil h\rceil$ levels of distinct searches of length $d=\lfloor m^{1/r}\rfloor$. They fit, since the log board size needed is at most $rd\log 2\le(h+1)e^L\log 2=o(\log n)$, using $he^L=(\log n)/L$ and $h\to\infty$. Their list count is at least $((d+1)/2)^r\ge m2^{-r}$ by the explicit construction in the staircase proof in Appendix~\ref{sec:staircase}. This bounds $V$ below and proves \eqref{eq:S3}.

\subsubsection{On the boundary of a staircase step}

For any fixed positive integer $r$, the conclusion for $k=r-1$ still holds when
\[
 \frac m{(\log n)^{r-1}}\to\infty,\qquad
 \limsup\frac{r\,m^{1/r}}{\log_2 n}\le1 .
\]
Indeed the upper proof of the staircase result only needs the first condition. Use $d=\lfloor\min(m^{1/r},(\log_2 n)/r)\rfloor$ in the lower construction. Then $d^r/m\to1$ and the board fits. This includes part of each transition range.

For the first transition the condition for preserving asymptotically every sign is exact. For $m,n\to\infty$,
\begin{equation}
 \frac{S(n,m)}m\to1
 \quad\Longleftrightarrow\quad
 \frac{U(n,m)}m\to\frac12
 \quad\Longleftrightarrow\quad
 \frac{O(n,m)}m\to\frac12
 \quad\Longleftrightarrow\quad
 \limsup\frac{m}{\log_2 n}\le1.\label{eq:S4}
\end{equation}

Here is a quantitative necessity proof. Write
$h_2(x)=-x\log_2 x-(1-x)\log_2(1-x)$ with $0\log_2 0=0$.
For $n\ge2$ and $m\ge1$ we claim
\begin{equation}
 S(n,m)\le 1+m\left(1-h_2^{-1}\left((1-\log_2(n)/m)_+\right)\right),
\label{eq:S5}
\end{equation}
where the inverse is taken on $[0,1/2]$. Use an optimal deterministic pointer, full erasure, and fresh independent fair signs $Z_1,\ldots,Z_m$. Supply extra unused fair signs if play stops. Let $J\in[n]$ be the final requested cell, which exists since $S(n,m)\ge1$ for $m\ge1$. From the signs before time $t$ we know whether the request occurs, and if so its cell $j$. Predict plus when $J>j$ and minus when $J<j$, with a fixed prediction on equality or after stopping. Any surviving sign other than the final sign is predicted correctly, since all later requests are on its strict safe side. There are therefore at most $m-S(n,m)+1$ mistakes.

The vector of $m$ mistake indicators together with $J$ reconstructs every sign in order. Its binary entropy plus $\log_2 n$ is at least $m$. By subadditivity and concavity the vector entropy is at most $m h_2(\bar e)$ for $\bar e$ the expected fraction of mistakes. Hence $\bar e\ge h_2^{-1}((1-\log_2(n)/m)_+)$. Combining with the mistake bound proves \eqref{eq:S5}. In particular $S/m\to1$ forces the last condition of \eqref{eq:S4}.

For the list counts, $S\le2U-1$ and $U\le(m+1)/2$ show that $S/m\to1$ implies $U/m\to1/2$. The upper bound on $U$ follows because both directions can occur only at the last entry. For the converse we obtain a quantitative list bound too.

Use the padded histories $\mathcal F_t$ in the staircase proof. Let $J$ be the final entry or a fixed board cell for an empty list. For an active prefix set $q_t$ equal to the smaller of the conditional probabilities of the two strict-side events. Set it to zero at inactive prefixes. Let $d_t=\Pr(L=t\mid\mathcal F_t)$, and let $J^{\rm next}_t={\bf1}_{X_{t+1}>X_t}$ with value zero if either entry is absent. Similarly put $H_t={\bf1}_{J>X_t}$ at active prefixes and zero otherwise. At a nonfinal active position, either strict-side event implies $J^{\rm next}_t=H_t$, with the two events giving distinct bits. Hence the two conditional probabilities of $(J^{\rm next}_t,H_t)=(0,0)$ and $(J^{\rm next}_t,H_t)=(1,1)$ are each at least $q_t-d_t$, and
\[
 \Pr(J^{\rm next}_t\ne H_t\mid\mathcal F_t)\le 1-2q_t+2d_t.
\]
The two strict events restricted to $L>t$ are disjoint, so $q_t-d_t\le(1-d_t)/2\le1/2$. We extend $\psi(q)=0$ to every $q\le1/4$, including negative arguments. This preserves convexity and monotonicity.
For two bits whose probabilities of $00$ and $11$ are both at least $q$, their mutual information in bits is at least
\[
 \psi(q)=
 \begin{cases}0&q\le1/4,\\
 1-h_2(2q)&1/4<q\le1/2.
 \end{cases}
\]
To check this, in the second case write $a,b,c,d$ for the probabilities of $00,01,10,11$. Then $ad\ge bc$. Holding $a,d$ fixed and increasing $b$ at the expense of $c$, the derivative of mutual information is
$\log_2(b(a+c)(d+c)/(c(a+b)(d+b)))$. Its sign is that of $(b-c)(ad-bc)$, giving a minimum at $b=c$. Now impose $b=c=(1-a-d)/2$. Increasing $a$ with $d$ fixed gives derivative $\log_2(a(d+b)/(b(a+b)))\ge0$ by $ad\ge b^2$. The same holds for increasing $d$. Hence the minimum is at $a=d=q$ and equals the claimed value. Zero entries follow by limits.

Using this result on $(J^{\rm next}_t,H_t)$ at each prefix, the chain rule and Jensen's inequality for the nondecreasing convex function $\psi$ give, for a maximizing law,
\[
 m\psi((U-1)/m)
 \le\sum_t I(J^{\rm next}_t;H_t\mid\mathcal F_t)
 \le \sum_{t=1}^m I(X_{t+1};J\mid\mathcal F_t)\le\log_2 n .
\]
Indeed $\sum_t\mathbb E d_t\le1$, and $J^{\rm next}_t,H_t$ are functions of the respective single variables and the given prefix. The last sum telescopes in the conditional entropy of $J$. Consequently
\[
 U(n,m)\le1+\tfrac m2\left(1-h_2^{-1}((1-\log_2(n)/m)_+)\right).
\]
This implies the last condition of \eqref{eq:S4} when $U/m\to1/2$, and the same necessity follows for $O$ by $O\le U$. The sufficiency for all three counts follows from the nested searches of Appendix~\ref{sec:staircase} with $r=1$. These arguments leave the full interpolation at $m\sim c\log_2 n$ for $c>1$ open.

\clearpage
\section{Exact finite-horizon values and strict adaptive advantage}\label{sec:finite}

For binary outcomes, simultaneous moves, arbitrary private randomization and exact report equality, the following enclosures hold. They are rounded outwards.

\begin{center}\small\setlength{\tabcolsep}{4pt}\begin{tabular}{lrrrr}\toprule
$T$ & Lower $V_o$ & Upper $V_o$ & Lower $V_a$ & Upper $V_a$ \\
\midrule
3 & 0.9444444 & 0.9444445 & 0.9699386 & 1.0357143 \\
4 & 1.1657124 & 1.1657125 & 1.1902679 & 1.2770144 \\
5 & 1.3447309 & 1.3447310 & 1.3701721 & 1.4762714 \\
6 & 1.5071289 & 1.5071290 & 1.5291610 & 1.6594817 \\
7 & 1.6674624 & 1.6674625 & 1.6803848 & 1.8325857 \\
8 & 1.8134479 & 1.8134480 & 1.8270874 & 2.0027239 \\
\bottomrule\end{tabular}\end{center}

The oblivious bounds coincide \textbf{before} decimal rounding. Here are the exact values in increasing order of horizon.

\begin{center}\scriptsize\setlength{\tabcolsep}{3pt}
\begin{tabular}{rl}\toprule
$T$ & Numerator (first line) and denominator (second line) of $V_o(T)$\\\midrule
$3$ & 17 \\
 & 18 \\[2pt]
$4$ & 3665 \\
 & 3144 \\[2pt]
$5$ & 18807172994 \\
 & 13985825923 \\[2pt]
$6$ & 231371587947568223 \\
 & 153518105408887026 \\[2pt]
$7$ & 62325344088585936279956156303834328099331 \\
 & 37377359114203002417511304116188175479058 \\[2pt]
$8$ & 371665466132667813430371414730077144484440591153393285396661927843599186160644074227 \\
 & 204949617685330841867026453256252726462949606474710325869770556982783321032839073920 \\[2pt]
\bottomrule\end{tabular}\end{center}
Consequently \textbf{$V_a(T)>V_o(T)$ at every $3\le T\le8$}. These inequalities use the exact unmerged $\ell_1$ score. Both lower bounds cover arbitrary real reports. Both upper strategies announce a finite grid before play. These inequalities prove Theorem~\ref{thm:finite} once the four columns are certified. The witness for each horizon consists of a law of strings and a distribution of continuation trees. The finite-horizon dynamic-programming verifier checks the matching bounds before any decimal rounding.

\subsection{Adaptive lower bound}

Partition the report interval into $K=20$ equal cells, assigning each boundary point to one incident cell by a fixed convention. Let $x_i,y_i$ count zeros and ones following reports in cell $i$, $0\le i<K$. These integers start at zero. The exact score dominates
\[
 L=\frac1K\sum_i\max\{0,Ky_i-(i+1)(x_i+y_i),i(x_i+y_i)-Ky_i\}.
\]
Indeed, by the triangle inequality the contribution of a cell dominates the absolute value of its total residual. Its total report sum belongs to the interval with endpoints $i(x_i+y_i)/K$ and $(i+1)(x_i+y_i)/K$. The summand is the minimum possible absolute residual on that interval. This inequality holds on each path regardless of how many different reals the forecaster used.

Initialize $B$ at the last layer by $L$. For each earlier state, choose a probability $q$ of the next one. With $B_{i,0},B_{i,1}$ denoting the already computed continuations for the two possible updates in cell $i$, every quantity at most
\[
 \min_i\big((1-q)B_{i,0}+q B_{i,1}\big)
\]
is a valid lower bound. This follows by backward induction, since $q$ depends only on earlier reports and outcomes. The current report may be randomized. The verifier tries several dyadic $q$ values using bisection with the sign of the slope of a minimizing line. It takes the largest candidate after rounding down to a multiple of $1/(32768K)$. Optimality of this search is unnecessary.

The adaptive lower-bound recursion enumerates a state with $d$ completed dates as a sorted multiset $0\le a_1\le\cdots\le a_d<2K$ of indices $2i+b$ for cell $i$ and bit $b$. The zero-based index is $\sum_{j=1}^d\binom{a_j+j-1}{j}$. To see this, translate to the strictly increasing tuple $a_j+j-1$. In the order comparing the largest coordinate first, there are $\binom{a_d+d-1}{d}$ tuples ending in a smaller largest coordinate. Repeat for the shorter prefix. For a new element $x$ with $j$ old elements at most $x$, the first $j$ terms are unchanged, the inserted term is $\binom{x+j}{j+1}$ and each later old term changes from $\binom{a_k+k-1}{k}$ to $\binom{a_k+k}{k+1}$. The verifier maintains that sum while scanning the possible $x$.

On the final move all previously occupied cells are evaluated individually. For an empty cell $i$ the gains after zero and one are $i/K$ and $(K-1-i)/K$. Their expectation is affine in $i$, hence bounded below by the minimum of the two endpoint-cell expectations as if empty. The verifier includes both hypothetical endpoints even if already occupied. Adding extra options can only lower the certificate. The colexicographic indices and the products by $2^{16}$ for the choice of $q$ fit signed 64-bit arithmetic. Each stored lower value in units of $1/(32768K)$ is bounded by $8\cdot32768K$.

\subsection{Oblivious upper bound}

Put $Z=\operatorname{lcm}(1,\ldots,T)$. Reports in the files are integers divided by $Z$. The first index $a$ of \texttt{policy} denotes the first report numerator. For a first bit zero the next index $b$ denotes the second report numerator. For each possible second bit $u$, an entry lists pairs $(w,c)$, consisting of a positive integer and a deterministic remaining tree of depth $T-2$. Its root is at index 1, and children at $2j$ and $2j+1$, with the list enumerated starting at 1.

Define $w_{ab}$ as the sum of weights in the list for $u=0$, and $m_a=\sum_b w_{ab}$. Initially use probability $(m_a+m_{Z-a})/(2\sum_j m_j)$ for $a$. If the first bit is zero, select $b$ with probability $w_{ab}/m_a$. After observing $u$, select the corresponding remaining tree proportionally to its own weights, normalizing separately for each $u$. If the first bit is one, use the reflected procedure with first numerator $Z-a$, complementing outcome bits and reflecting the later reports. This strategy makes each move before seeing its own bit. By symmetry it suffices to test the strings starting with zero. The verifier computes the expected score on every such string by adding residuals in a dictionary keyed by the exact numerator, taking absolute values, and averaging using fractions. The maximum is an upper bound against every law of strings.

\subsection{Oblivious lower bound}

The list \texttt{law} supplies nonnegative integer masses for strings starting with zero, in lexicographic order. Give each complementary string the same mass and divide by twice the list sum. Conditional on its private random seed, the forecaster is a deterministic function of the bit prefix. At each such prefix with $r$ rounds left and residual vector $e$, the optimum for the remaining game against this fixed law can use an action of one of the following forms.

\par\smallskip\noindent\textbullet\enspace Reuse some report with nonzero current residual.
\par\smallskip\noindent\textbullet\enspace Choose a rational $j/k$ with $0\le j\le k\le r$, $k\ge1$.

Indeed, take any deterministic continuation choosing an action $p$ with zero residual. Considering its tree as indexed only by later bit prefixes, replace every future use of $p$ including this action by a common new value $v$. If this label were charged separately its cost would be a weighted sum of $|j-kv|$ with $1\le k\le r$ uses and $j$ ones on them along a path. A minimum occurs at one of the listed ratios, since this sum is piecewise affine with those breakpoints. On zero-mass subtrees choose any endpoint. Merging equal labels after replacement can only decrease the score. Apply the same argument in each child. The replacement requires a fixed law of strings.

The best-response recursion uses residuals scaled by $Z$. For a node $h$ let $M(h)$ be its integer mass. Write the state reduction after choosing $p$ and observing $u$ as $(s_{p,u},c_{p,u})$ where $c$ is an extracted additive cost. The exact recursion at $h$ is
\[
 F(h,s)=\min_p\sum_{u=0,1}\big(M(hu)c_{p,u}+F(hu,s_{p,u})\big).
\]
The leaf reduction extracts all remaining absolute values, so $F$ at a leaf is zero. At the root reflection allows evaluation of both bit branches using the first-bit-zero subproblem, reflecting the first report for the other branch. Dividing the result by $Z M(\varnothing)$ gives the lower certificate.

\subsubsection{Exact pruning at large denominators}

The rational weights in the certificates have large denominators. To avoid a full arbitrary-precision table the verifier computes an integer approximation first, \textbf{retains every action that could minimize} and recursively evaluates all retained actions using Python integers with the original weights.

For clarity, normalize the integer masses of the first-bit-zero strings to sum to $Q=10^9$, with the same masses on the complements. These scaled weights need not be integers. For the approximate DP use their floors. Each leaf weight changes by at most one unit. At a state reached after $d$ dates the terminal cost still to be charged, in units of $1/Z$, lies between zero and $TZ$ on every path. Indeed the sum of the current absolute residuals is at most $dZ$, a new outcome increases the sum by at most $Z$, and each reduction extracts exactly the decrease in this sum into an additive cost. There are $2^{T-d}$ leaves. Thus the cost of every fixed continuation from this state changes by at most $TZ2^{T-d}$, including any change of total mass. So does the minimum conditional on a fixed first action. The set of available actions at each state is the same for the two laws.

Retain each action whose approximate cost is within $2TZ2^{T-d}$ of the approximate minimum. Every exact minimizer is retained by the two error bounds just given. Computing the recursion over these actions gives the original value.

\subsection{State reduction and adaptive upper bound}

For clarity use unscaled residuals in this description. With $r$ dates remaining, a positive residual $e_p\ge rp$ stays nonnegative on every suffix. Each further use of this report contributes exactly $u-p$ to the change in score. Its excess over $rp$ can therefore be charged immediately, keeping $rp$ in the state. Among these permanent positive labels keep only the largest $p$. Charge all the other current absolute residuals in this class and set them to zero. Every intended reuse of a discarded positive label can be redirected to the largest, since $u-p$ decreases in $p$ and the largest label stays nonnegative even with all remaining uses. The symmetric reduction keeps the smallest $p$ among negative residuals with $-e_p\ge r(1-p)$. For $p=0$ in the positive class, or $p=1$ in the negative class, the charged residual may be reduced all the way to zero with exactly the same future increments. At $r=0$ charge everything.

For a fixed law this does not change the optimum. Any continuation in the original state can redirect discarded uses on its bit tree as just described. Conversely any continuation in the reduced state is feasible in the original state by running its virtual state. The extracted positive and negative excesses are exact offsets, and for any reused cleared label the triangle inequality bounds its real contribution by the charged amount plus its separate future contribution. This second direction also gives valid upper bounds against adaptive opponents, because it holds pathwise with the same actions and bit history. These two reductions compose by backward induction on $r$. Clearing a permanently signed label gives it zero residual in the reduced state, where the Farey fractions of order $r$ suffice for new labels. Redirection applies to arbitrary real-report continuation trees before restricting the actions.

For the adaptive upper column the action grid consists of all fractions with denominator at most $\min(T,4)$. The verifier includes every such action at every state. For each action form the two continuation costs $(A_i,B_i)$ including the extracted offset. Each pure action guarantees $\max(A_i,B_i)$. For two actions with $A_i-B_i=v>0$ and $B_j-A_j=u>0$, assigning probabilities $u/(u+v)$ and $v/(u+v)$ equalizes costs at $(uA_i+vA_j)/(u+v)$. Take the minimum over these feasible options, rounding up in units $1/(10^9 Z)$. Induction is valid for a simultaneous adaptive opponent because the realized current choice is private when the bit is chosen. This calculation requires no grid theorem for the adaptive lower direction.

The approximate DP scores and offsets on a path are bounded by $8\cdot840$, and the rounded mass sum by $2\cdot10^{9}$. Products fit 64-bit integers. The verifier uses arbitrary-precision integers and fractions for the full weights. The adaptive upper recursion adds at most one rounding unit per step, keeps the two costs within signed 64-bit range and uses signed 128-bit integers for products. The signed 16-bit entries of the residual state have absolute value at most $8\cdot840$.

\end{document}